\documentclass[11pt]{article}

\usepackage[margin=1in]{geometry}
\usepackage[T1]{fontenc}
\usepackage{lmodern}
\usepackage{microtype}
\DisableLigatures[-]{encoding = T1, family = tt*}%
\usepackage{placeins}

\usepackage{amsmath,amssymb,amsthm,mathtools}
\usepackage{booktabs}
\usepackage{array}
\usepackage{graphicx}
\usepackage{xcolor}
\usepackage{tikz}
\usetikzlibrary{arrows.meta,decorations.pathreplacing,chains,patterns}
\usepackage{pgfplots}\pgfplotsset{compat=1.18}\usepgfplotslibrary{groupplots}
\usepackage[numbers,sort&compress]{natbib}
\usepackage[colorlinks=true,linkcolor=blue!60!black,citecolor=blue!60!black,urlcolor=blue!60!black]{hyperref}
\usepackage[capitalise]{cleveref}
\newcommand*{\doi}[1]{\href{https://doi.org/#1}{doi:\nolinkurl{#1}}}

\newtheorem{definition}{Definition}

\newenvironment{hypothesis}[1][]{\par\medskip\noindent\textbf{Hypothesis #1.}\ \itshape\ignorespaces}{\par\medskip}%
\newtheorem{proposition}{Proposition}
\newtheorem{remark}{Remark}

\newcommand{\hyp}[1]{\textsf{#1}}%
\newcommand{\Z}{\mathbb{Z}}
\newcommand{\UT}{\mathrm{UT}}

\newcommand{\Nstar}{N^{*}}
\newcommand{\dm}{\mathsf{d}}%
\newcommand{\nh}{\mathsf{h}}%
\newcommand{\nlay}{\mathsf{n}_{\mathsf{L}}}%
\newcommand{\rs}{\mathsf{s}}%
\newcommand{\ps}{\mathsf{c}}%
\newcommand{\nref}{\mathsf{r}}%
\newcommand{\codeurl}{\url{https://github.com/masahitoyamazaki/compressibility-learnability}}%

\title{\vspace*{-4em}\hfill{\normalsize RIKEN-iTHEMS-Report-26}\\[2.5em]
Is Human Mathematics Learnable Because It Is Compressible?}

\author{
  Masahito Yamazaki$^{1,2,3,4,5}$\\[0.8em]
  \small $^{1}$Department of Physics, University of Tokyo, Tokyo 113-0033, Japan\\
  \small $^{2}$Kavli Institute for Physics and Mathematics of the Universe (Kavli IPMU),\\
  \small UTIAS, University of Tokyo, Chiba 277-8583, Japan\\
  \small $^{3}$Center for Data-Driven Discovery (CD3), Kavli IPMU, UTIAS,\\
  \small University of Tokyo, Kashiwa, Chiba 277-8583, Japan\\
  \small $^{4}$Trans-Scale Quantum Science Institute, University of Tokyo,\\
  \small Tokyo 113-0033, Japan\\
  \small $^{5}$Center for Interdisciplinary Theoretical and Mathematical Sciences (iTHEMS),\\
  \small RIKEN, Saitama 351-0198, Japan
}
\date{}

\begin{document}
\maketitle

\begin{abstract}
Human mathematics uses definitions and lemmas to state long formal
deductions concisely. We ask whether this compressibility helps neural
networks learn mathematics, training about 12{,}000 networks, mostly small
transformers, on synthetic tasks.
(1)~At fixed entropy, excess loss on flat controls is up to $34$ times
that on hierarchical corpora for small training sets.
(2)~In group word problems, growth degree and the number of possible
answers predict sample complexity poorly; among nilpotent groups, higher
nilpotency class generally requires more data in models with $0.8$M to
$85$M parameters.
(3)~In $\UT_4$, a model trained to predict the lower-weight coordinates
learns the highest-weight coordinate more reliably, even when it predicts
that coordinate first; given them as input instead, it needs eight
times as many examples at $L=8$.
(4)~In a synthetic corpus calibrated on Mathlib's dependency graph,
training on intermediate statements lowers the negative log-likelihood of
novel compositions by up to $36\%$; at $25$M parameters the gain is less consistent.
Stating reusable intermediate results in training data may therefore help
models learn mathematics.
\end{abstract}

\section{Introduction}
\label{sec:intro}

The number of valid formal deductions grows exponentially with length, yet the
mathematics that humans discover, value and teach is a tiny subset of these deductions.
\citet{aksenov2026compression} argue that the distinguishing feature of this
subset is \emph{compressibility}: definitions, lemmas and theorems act as
macros, and their hierarchical nesting allows exponentially long primitive
deductions to be written as short strings. In the Lean library Mathlib \citep{mathlib2020}, they measure a
declaration's \emph{depth} by the length of its longest chain of references
to primitives. Its \emph{unwrapped length} counts the primitive symbols
left after all references have been expanded recursively (\cref{sec:macros}).
The base-2 logarithm of this length increases by about 1 bit per level of
depth and, across declarations, by about 0.26 bits per token of
\emph{wrapped length} (the number of tokens as written). Median wrapped
length ranges from about 13 to 65 tokens up to depth 200 and from 35 to
100 tokens at greater depths. The authors report a similar gain of
$1.1$--$1.2$ bits per level in large AI-assisted Lean developments,
including formalizations of Fermat's Last Theorem and a proof of the
Riemann Hypothesis \citep[\S5.2]{aksenov2026compression}. A roughly
constant gain per level may therefore extend beyond human-written libraries.

In their model, macros added to the free \emph{abelian} monoid can
shorten typical elements exponentially even when they are sparse, whereas in the free \emph{non-abelian}
monoid polynomially many macros give only linear compression. They argue that the relevant property is \emph{growth} (how fast the
number of elements of length at most $r$ increases with $r$) rather than
commutativity, since free nilpotent monoids such as the nonnegative Heisenberg
monoid have polynomial growth and behave like the abelian case
\citep[\S4.3]{aksenov2026compression}.
\citet{barkeshli2026structure} propose more broadly that AI may reveal the
global structure of formal mathematics, and note that hierarchical,
compositional structure is generally thought to let learning evade the curse
of dimensionality.

These studies describe the structure of human mathematics but do not address how it affects the amount of data a neural network needs to learn mathematics, which is also relevant to large language models (LLMs).
We ask which structural properties of a formal system (compressibility,
growth rate, algebraic complexity) determine how efficiently a transformer
learns it.
We vary structural properties in synthetic systems for which we know
the ground truth. In corpora generated from explicit macro libraries,
we vary compressibility while holding entropy fixed. In group word
problems, we train models to map a string of generators to the group
element it represents. Classical results of Gromov, Bass--Guivarc'h and
Varopoulos give the growth and the return probabilities of random walks for the groups we study. For nilpotent groups, the lower central series
also measures how deeply nontrivial commutators can nest (\cref{sec:growth}).
\begin{figure}[!htbp]
\centering
\begin{tikzpicture}[
  font=\footnotesize, >=Stealth,
  bed/.style={draw, rounded corners=3pt, fill=gray!8, text width=4.35cm, align=left, inner sep=4pt, minimum height=2.45cm},
  find/.style={draw=blue!60!black, rounded corners=3pt, fill=blue!7, text width=4.35cm, align=left, inner sep=4pt, minimum height=1.95cm},
  hyp/.style={draw=orange!70!black, rounded corners=3pt, fill=orange!10, text width=14.4cm, align=center, inner sep=5pt},
  hd/.style={font=\footnotesize\bfseries, anchor=south west, inner sep=1pt}]
  \node[bed] (e1) at (0,0) {\textbf{Macro corpora (E1)}\\[1pt]
    strings generated from a library of reused parts, against flat controls\\[2pt]
    \emph{varied:} description length, at fixed exact entropy};
  \node[bed] (e2) at (5.0,0) {\textbf{Group word problems (E2)}\\[1pt]
    map a word to the group element it represents\\[2pt]
    \emph{varied:} growth degree, nilpotency class, what the model must output};
  \node[bed] (ch) at (10.0,0) {\textbf{Mathlib-like chain source}\\[1pt]
    a macro library with reuse patterns inspired by Mathlib\\[2pt]
    \emph{varied:} whether the corpus includes lemmas};
  \node[find] (f1) at (0,-3.0) {\textbf{1.} Reuse helps mainly when data are scarce; it shifts the learning curve left without changing its endpoint (\S\ref{sec:e1results}).};
  \node[find] (f2) at (5.0,-3.0) {\textbf{2.} Among the groups compared, difficulty increases with nilpotency class (depth of commutator nesting); growth degree and the number of answers do not predict it (\S\ref{sec:groups}).};
  \node[find] (f3) at (10.0,-3.0) {\textbf{3.} Lower-layer targets improve top-coordinate prediction in $\UT_4$. Intermediate statements improve prediction of novel compositions (\S\ref{sec:scaffold}, \S\ref{sec:mathlib}).};
  \node[hyp] (h) at (5.0,-5.35) {\textbf{Refined hypothesis.} Mathematics is learnable both because it is compressible (it has a short description by reusable parts) and because its corpora state the intermediate definitions and lemmas.};
  \node[hd] at (e1.north west) {testbed};
  \node[hd] at (f1.north west) {finding};
  \draw[->, thick, gray!70!black] (e1) -- (f1);
  \draw[->, thick, gray!70!black] (e2) -- (f2);
  \draw[->, thick, gray!70!black] (e2.south east) ++(-0.3,0) -- (f3.north west);
  \draw[->, thick, gray!70!black] (ch) -- (f3);
  \draw[->, thick, orange!70!black] (f1.south) -- (f1.south |- h.north);
  \draw[->, thick, orange!70!black] (f2.south) -- (f2.south |- h.north);
  \draw[->, thick, orange!70!black] (f3.south) -- (f3.south |- h.north);
\end{tikzpicture}
\caption{Overview of the testbeds and findings. We know the ground truth for each system and train all models from scratch. Most are small transformers (\cref{fig:arch}).
Three controlled testbeds (top) lead to three findings (middle), which
together refine the hypothesis that mathematics is learnable because it is
compressible (bottom; \cref{sec:discussion}).}
\label{fig:overview}
\end{figure}
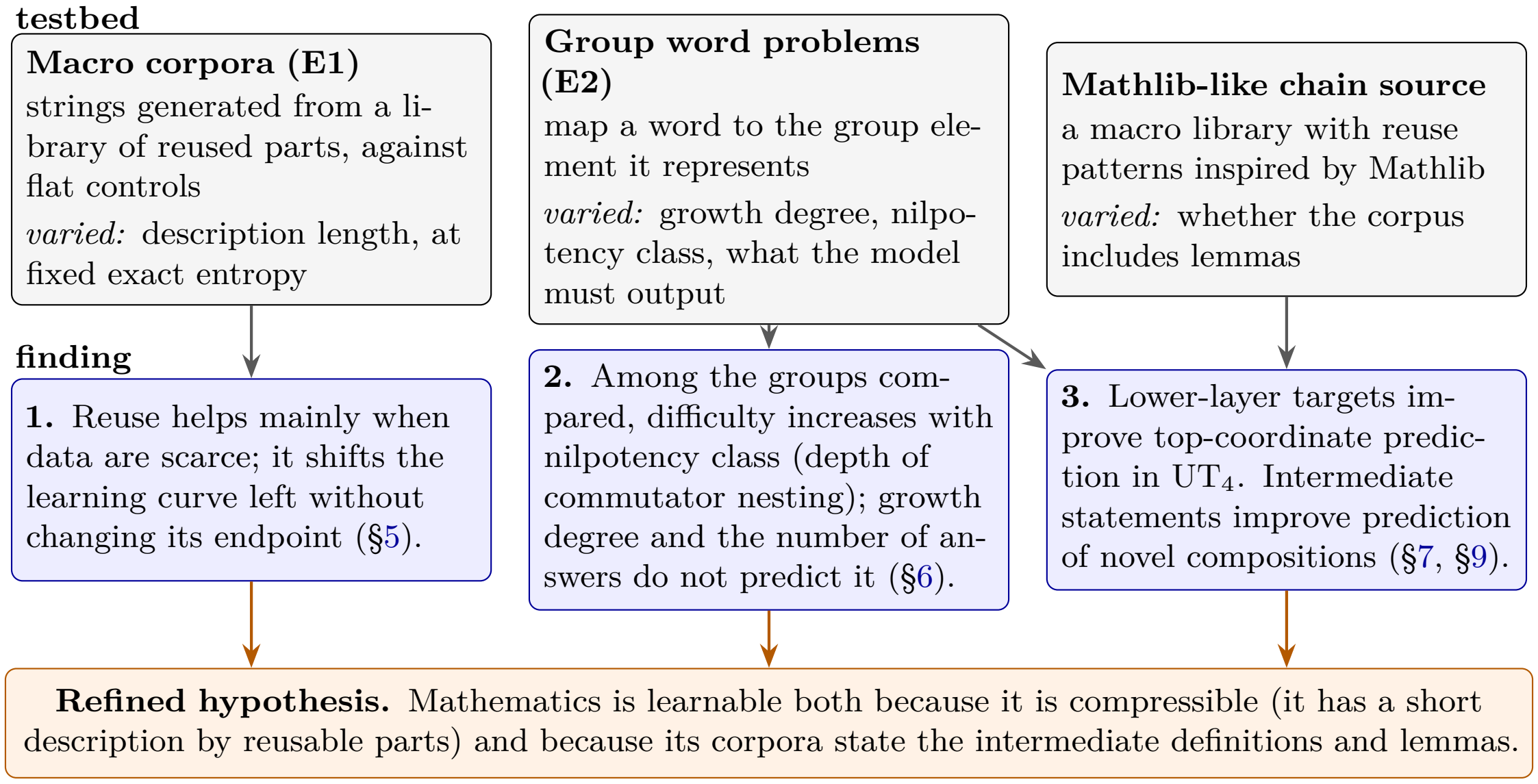

\paragraph{Findings.}
The main findings (\cref{fig:overview}) are as follows.

\emph{1.~Compressibility helps mainly when data are scarce.}
We match hierarchical corpora and flat controls on entropy, codeword
lengths and codeword frequencies. Reusing parts in hierarchical codewords
shortens the description and changes local statistics. For small training sets of size $N$, excess loss (cross-entropy minus true entropy) is up to $34$
times as high on flat controls as on hierarchical corpora. The gap widens
with depth. As $N$ grows, cross-entropy approaches the source entropy in both conditions,
so reuse helps at small $N$ but does not change the limit
(\cref{sec:e1results}). The data requirement grows only sublinearly with
description length, so the transformer need not identify the whole macro library before it predicts well.

\emph{2.~Among the groups we compare, difficulty increases with nilpotency
class and is not predicted by growth or by the number of answers.} Using the random-walk return probability, we prove
a lower bound of order $L^{d/2}$ on the number of examples needed by a learner
that only memorizes answers for words of length $L$ in a group of growth degree $d$. The transformers do not follow this bound (\cref{sec:groups}). Abelian groups of degree $2$ to $6$ need almost the same
amount of data for long words, and for the nilpotent groups we compare the data requirement
increases with the nilpotency class (the depth to which commutators nest before becoming trivial), not with the degree. Along $\UT_n$ the
class changes together with the number of generators and of output
coordinates, so the result is an ordering among these groups and does not establish a general dependence on class.
In each nilpotent group we test, the coordinate with the highest \emph{commutator weight} is the hardest to learn.

\emph{3.~Supervising the lower layers makes the top coordinate of $\UT_4$ reliably learnable.}
In $\UT_4(\Z)$ ($4\times4$ unitriangular integer matrices) the layers by
commutator weight are the three superdiagonals. In experiments that keep the input word fixed and vary only what the model must output or is given as input
(\cref{sec:scaffold}), the top coordinate (the corner entry) is learned reliably with fewer examples when the model is also trained to predict the lower layers; predicting only the abelian
(weight-1) layer before the top coordinate recovers the full benefit at $L=16$ and part of it
at $L=8$.
The benefit persists when the model predicts the top coordinate first,
before it can use its own lower-layer predictions. Providing the lower
layers as \emph{input} helps less. With the top coordinate as the only
target, only some runs succeed. In those runs, linear probes partially
recover the weight-2 layer from the activations. We do not test whether
the model uses this layer to compute the top coordinate.

A related result holds in a synthetic source calibrated on the Mathlib dependency graph
(\cref{sec:mathlib}): training on intermediate statements has little benefit for fitting the original library. It often improves prediction
of new statements composed of familiar parts. In the default model, the
gain is greatest when each use of a part carries a random renaming,
analogous to applying a lemma to new arguments.

\paragraph{A refined hypothesis.}
We separate two properties: that a short description exists, and that the training data state reusable intermediate results. The first property
helps most when data are scarce. In our experiments, the second improves
learning of high-weight coordinates and prediction of new combinations of
known parts (\cref{sec:discussion}). \Cref{tab:claims} summarizes the evidence.
We train all models from scratch. Most have at most $5$M parameters.
We also test models with $25$M and $85$M parameters on word problems
(C6) and a model with $25$M parameters on the chain source.
We use words of length $L\le32$ and corpus samples of at most $253$ primitive tokens.

\begin{table}[!htbp]
\centering\small
\begin{tabular}{>{\raggedright\arraybackslash}p{0.30\textwidth}>{\raggedright\arraybackslash}p{0.29\textwidth}>{\raggedright\arraybackslash}p{0.33\textwidth}}
\toprule
Claim & Evidence & Status\\
\midrule
C1. Compressibility lowers the data needed, mostly at small $N$. &
Hierarchical vs.\ entropy-matched flat corpora, 14 source pairs
(\cref{sec:e1results}, \cref{fig:e1}). & Established.\\
\midrule
C2. Growth degree and the number of answers do not predict difficulty;
among the groups compared, sample complexity ($\Nstar$, \cref{sec:measures}) increases with nilpotency class. & Word problems in 10 groups, two training protocols; finite-length
coverage baselines (\cref{sec:groups}, \cref{fig:nstar,tab:coverage}). &
Established as an ordering for the default model and budget, and at
$L=8,16$ for models with $25$M and $85$M parameters (C6); class
covaries with generator and coordinate counts along $\UT_n$; exponents
depend on the fitted range of $L$ and on capacity.\\
\midrule
C3. In $\UT_4$, predicting the lower layers makes learning the top coordinate
more reliable. With only the top target, success varies by seed. Probes
partly recover weight-2 values in successful runs. Their causal role is untested. &
Greedy top-coordinate accuracy for $H_3$, $\UT_4$ and $\UT_5$, including
layer subsets for $\UT_5$, and linear probes (\cref{sec:scaffold}, \cref{fig:scaffold}). &
Observed for $\UT_4$ at $L=8,16$ (3 seeds, 6 for top-only), even with the top
coordinate first, and at $L=16$ with $25$M and $85$M parameters (C6).
For $\UT_5$, no variant reaches $90\%$ at $L=16$. We tested top-first only in $\UT_4$.\\
\midrule
C4. Direct equality classification usually needs more data than predicting a single word's normal form. & T-eq with abelianization-matched
negatives (\cref{sec:teq}). & Exceptions include $H_3$, $F_2$ and $\Z_2\wr\Z$ at $L=4$ and $BS(1,2)$
at $L=4,8$. On matched test pairs, comparing generated normal forms requires
fewer examples in all 8 settings. The first word alone partly predicts the
label for $F_2$ (up to $0.63$ accuracy at $L=8$, $0.58$ at $L=12$)
and the lamplighter group ($0.57$ at $L=8$).\\
\midrule
C5. Intermediate statements improve prediction of novel compositions,
with little benefit on held-out top-level statements from the original library. & Mathlib-calibrated chain source (\cref{sec:mathlib}). &
Observed in three random libraries, all much shallower than Mathlib.
With renaming at $25$M parameters (2 seeds), NLL falls by $18$--$25\%$
at $N=2^{10}$ but shows no consistent gain at $N=2^{12}$--$2^{14}$
(\cref{app:scale}).\\
\midrule
C6. The ordering $\Z^6<H_3<\UT_4<\UT_5$ and the benefit of outputting the
lower layers in $\UT_4$ persist in larger models. & T-nf at $L=8,16$ and
$\UT_4$ output variants at $L=16$, with $25$M and $85$M parameters, 3 seeds
(\cref{app:scale}, \cref{tab:scale}). & Observed for every seed at $25$M and $85$M and also at $0.8$M
(early-stopping protocol for $\Z^6$). At $L=16$, the $\UT_5$ to $\UT_4$ sample
complexity ratio is $9.4$, $2.1$ and $2.3$ at $0.8$M, $25$M and $85$M,
respectively. Word problems only. We tuned learning rates on $H_3$ and $\UT_4$.\\
\bottomrule
\end{tabular}
\caption{Claims of this paper and their status.}
\label{tab:claims}
\end{table}

\paragraph{Contributions.}
(i)~Two families of controlled testbeds: macro corpora with exact entropy and
entropy-matched flat controls (\cref{sec:e1}), and group word problems that
support comparisons across growth degrees, Hirsch lengths, nilpotency
classes and circuit classes (\cref{sec:e2}). (ii)~A proven lower bound
for learners that memorize answers, empirical estimates of finite-length
coverage, and evidence that these baselines do not explain the observed
sample complexities (\cref{sec:theory,sec:groups,sec:scaffold}). (iii)~A measurement of the shape of the
Mathlib dependency hierarchy and a generator calibrated on it
(\cref{sec:mathlib}). (iv)~A calibration of training protocols that finds $\Nstar$ can be
$2$--$2.5$ times as high under the early-stopping protocol (epoch-based) as under the fixed-step protocol (a fixed number of steps) for some
large-$N$ configurations (\cref{sec:protocol}). (v)~Code and run results at \codeurl. The training,
validation and test sets of every run will also be released as reusable files
(\cref{app:datafiles}).

\paragraph{Organization.}
\Cref{sec:setup,sec:theory,sec:design} set up the systems, predictions and
experiments. \Cref{sec:e1results,sec:groups,sec:scaffold,sec:teq,sec:mathlib}
present the results, \cref{sec:related} reviews related work, and \cref{sec:discussion} discusses them.
The appendices give further background, proofs and supplementary results,
describe the pilots, protocol calibration and capacity check, give complete
procedures for data generation, training and evaluation, and provide an index of runs.

\section{Background and setup}
\label{sec:setup}

 \Cref{sec:macros} formalizes compression by macros,
\cref{sec:growth} recalls the group theory behind our word problems, and
\cref{sec:measures} defines how we measure learnability. Worked examples,
further background and secondary figures are in \cref{app:background}
(\cref{fig:library,fig:cayley}).

\subsection{Compression by macros}
\label{sec:macros}

For a finite alphabet $A$ we write $A^*$ for the set of finite strings over
$A$, $|s|$ for the length of a string $s$, and $st$ for the concatenation of
$s$ and $t$.

\begin{definition}[Macro library]
\label{def:library}
Let $\Sigma_0$ be a finite alphabet of \emph{primitive symbols}. A
\emph{macro library} of depth $D$ consists of pairwise disjoint finite sets
$M_1,\dots,M_D$ of new symbols, called \emph{macros of level}
$1,\dots,D$, together with a \emph{definition} $\delta(\mu)$ for every macro
$\mu\in M_\ell$. Here a definition is a nonempty string over the symbols of
lower level, $\delta(\mu)\in(\Sigma_0\cup M_1\cup\dots\cup M_{\ell-1})^*$, that
contains at least one symbol of level $\ell-1$, where the primitives have
level $0$ ($M_0=\Sigma_0$). We write $\Sigma=\Sigma_0\cup M_1\cup\dots\cup M_D$.
\end{definition}

A macro is thus a named abbreviation for a string of lower-level symbols,
as a definition or lemma in mathematics is a named abbreviation for an
expression built from earlier ones. In our E1 corpora (\cref{sec:e1}) every
definition uses symbols of level exactly $\ell-1$; in Mathlib and in our
Mathlib-like source (\cref{sec:mathlib}) a definition can also refer to much
lower levels (\cref{fig:library} in \cref{app:background}).

\begin{definition}[Unwrapping map]
\label{def:unwrap}
The \emph{unwrapping map} $u:\Sigma^*\to\Sigma_0^*$ is defined recursively by
\begin{gather*}
  u(\sigma)=\sigma\quad(\sigma\in\Sigma_0),\qquad
  u(\mu)=u\bigl(\delta(\mu)\bigr)\quad(\mu\in M_1\cup\dots\cup M_D),\\
  u(s_1s_2\cdots s_n)=u(s_1)\,u(s_2)\cdots u(s_n).
\end{gather*}
\end{definition}

In words, $u$ replaces every macro by its definition and repeats this until
only primitive symbols remain; the recursion terminates because a
definition contains only symbols of strictly lower level.

\begin{definition}[Wrapped length, unwrapped length, depth]
\label{def:lengths}
For a string $s\in\Sigma^*$, the \emph{wrapped length} is $|s|$, the number
of symbols as written, and the \emph{unwrapped length} is $|u(s)|$, the number
of primitive symbols it stands for. The \emph{depth} of a macro is the largest $t$
for which there is a chain $\mu=\mu_0,\mu_1,\dots,\mu_t$ in which each $\mu_{i+1}$
occurs in $\delta(\mu_i)$ and $\mu_t$ is primitive. Since each definition contains a symbol from the level directly below it,
the depth of $\mu\in M_\ell$ is $\ell$.
\end{definition}

If every definition has length $m$ and uses only the level below, a macro of
level $\ell$ has unwrapped length $m^\ell$, so the unwrapped length grows
exponentially with depth even though each definition stays $m$ symbols long.
\citet{aksenov2026compression} observe this pattern in Mathlib. A worked
example and the correspondence with Mathlib are in \cref{app:background}.

\paragraph{Description length.}
The \emph{description length} of a library is the number of bits needed to
write down all definitions $\delta(\mu)$. Writing one symbol drawn from an
alphabet of size $a$ costs $\log_2 a$ bits, so a library whose macros are
reused across many definitions is cheaper to describe than a list of the
same strings written out in primitives. In this sense a library \emph{compresses} its unwrapped strings. Description length is the quantity we
vary in E1 at fixed entropy (\cref{sec:e1}).

\subsection{Groups, growth and the lower central series}
\label{sec:growth}

\paragraph{Words and the word problem.}
Let $G$ be a group generated by a finite set $S$, and let
$A=S\cup S^{-1}$ be the alphabet of the $2|S|$ formal letters $s$ and
$s^{-1}$ ($s\in S$); for an involution such as the lamp generator $a$ of
$\Z_2\wr\Z$, the letters $a$ and $a^{-1}$ are distinct but represent the
same element. A \emph{word} is a string $w=a_1a_2\cdots a_L\in A^*$; it
\emph{represents} the group element $\bar w=a_1a_2\cdots a_L\in G$. Different
words can represent the same element. In $\Z^2$ with generators $x,y$, the
words $xy$ and $yx$ represent the same element, and in every group $aa^{-1}$
represents the identity $e$. We study two versions of the \emph{word problem} (\cref{sec:e2}).
T-nf asks for the \emph{normal form}, a canonical representation of the
element denoted by a word (\cref{app:tnf}). T-eq asks whether two
words represent the same element. The \emph{word length} $|g|_S$ of $g\in G$ is the length of the
shortest word representing $g$, and the \emph{ball of radius $r$} is
$B(r)=\{g\in G:|g|_S\le r\}$.
For positive functions we write $f\asymp g$ if $c\le f(r)/g(r)\le C$ for
constants $0<c\le C$ and all large $r$, and $f=\exp(-\Theta(r^{1/3}))$
if $c\,r^{1/3}\le-\log f(r)\le C\,r^{1/3}$ for such constants.

\paragraph{The groups studied in this paper.}
\begin{itemize}
  \item $\Z^d$, the free abelian group of rank $d$, with the $d$ unit
  vectors as generators; its elements are integer vectors.
  \item The \emph{unitriangular group} $\UT_n(\Z)$: all $n\times n$ upper
  triangular integer matrices with $1$ on the diagonal. It is generated by
  the $n-1$ matrices $E_{i,i+1}=I+e_{i,i+1}$ ($1\le i\le n-1$), where
  $e_{i,j}$ is the matrix unit. The Heisenberg group is
  $H_3=\UT_3(\Z)$; we write its elements as
  \[
    (x,y,z)=\begin{pmatrix}1&x&z\\0&1&y\\0&0&1\end{pmatrix},\qquad
    (x,y,z)\cdot(x',y',z')=(x+x',\,y+y',\,z+z'+xy').
  \]
  \item The Baumslag--Solitar group
  $BS(1,2)=\langle a,t\mid tat^{-1}=a^2\rangle$, whose elements are affine maps of the real line,
  written $g=(k,q)$ with $k$ the exponent of the scaling by $2$ and $q$ a
  dyadic rational in $\Z[1/2]$; computing $q$ requires exact
  arithmetic on numbers whose binary expansion grows with $L$.
  \item The lamplighter group $\Z_2\wr\Z$: a cursor $t$ moves along a row of
  lamps and $a$ toggles the lamp at the cursor. Its word problem is solved by
  a left-to-right scan, but which lamp a letter $a$ toggles depends on all
  the letters $t^{\pm1}$ before it.
  \item The free group $F_2$ on $a,b$, whose elements are the freely reduced
  words; a random word of length $L$ typically has a normal form of
  about $L/2$ letters, much longer than the normal forms of the other groups.
\end{itemize}
$BS(1,2)$, $\Z_2\wr\Z$ and $F_2$ are described in detail, with their normal
forms, in \cref{app:background} (see \eqref{eq:bs}).

\paragraph{Growth.}
The \emph{growth function} of $G$ is $r\mapsto|B(r)|$ (examples in \cref{fig:cayley}, in \cref{app:background}). The group has \emph{polynomial
growth of degree $d$} if $|B(r)|\asymp r^d$, and \emph{exponential growth} if
$|B(r)|\ge C^r$ for some $C>1$ and all $r$. Up to these equivalences, the growth type
does not depend on the choice of finite generating set. $\Z^d$ has
polynomial growth of degree $d$, whereas $BS(1,2)$, $\Z_2\wr\Z$ and $F_2$ have
exponential growth.

\paragraph{Commutators and the lower central series.}
The \emph{commutator} of $g,h\in G$ is $[g,h]=ghg^{-1}h^{-1}$. It equals $e$
exactly when $g$ and $h$ commute, so commutators measure the failure of
commutativity. For subgroups $H,K\le G$, let $[H,K]$ be the subgroup
generated by all $[h,k]$ with $h\in H$ and $k\in K$.

\begin{definition}[Lower central series, nilpotency class]
\label{def:lcs}
The \emph{lower central series} of $G$ is the descending chain of subgroups
\[
  G=\gamma_1G\;\supseteq\;\gamma_2G\;\supseteq\;\gamma_3G\;\supseteq\cdots,
  \qquad \gamma_{k+1}G=[G,\gamma_kG].
\]
$G$ is \emph{nilpotent} if $\gamma_{c+1}G=\{e\}$ for some $c$, and the
smallest such $c$ is its \emph{nilpotency class}.
\end{definition}

The subgroup $\gamma_kG$ is generated by the iterated commutators
$[g_1,[g_2,[\dots,[g_{k-1},g_k]\dots]]]$ of $k$ elements. We say that elements of
$\gamma_kG$ have \emph{commutator weight} at least $k$. Each quotient
$\gamma_kG/\gamma_{k+1}G$ is abelian, and we call it the \emph{weight-$k$
layer}. Abelian groups have class $1$. In the Heisenberg group,
$\gamma_2H_3=\{(0,0,z)\}$ is the center and $\gamma_3H_3=\{e\}$, so $H_3$ has
class $2$: the commutator $[E_{12},E_{23}]=(0,0,1)$ is non-trivial, but
any commutator with it is trivial. The first quotient
$G^{\mathrm{ab}}=G/\gamma_2G$ is the \emph{abelianization}, the largest
abelian quotient of $G$. For $H_3$ the map $G\to G^{\mathrm{ab}}$ is
$(x,y,z)\mapsto(x,y)$.

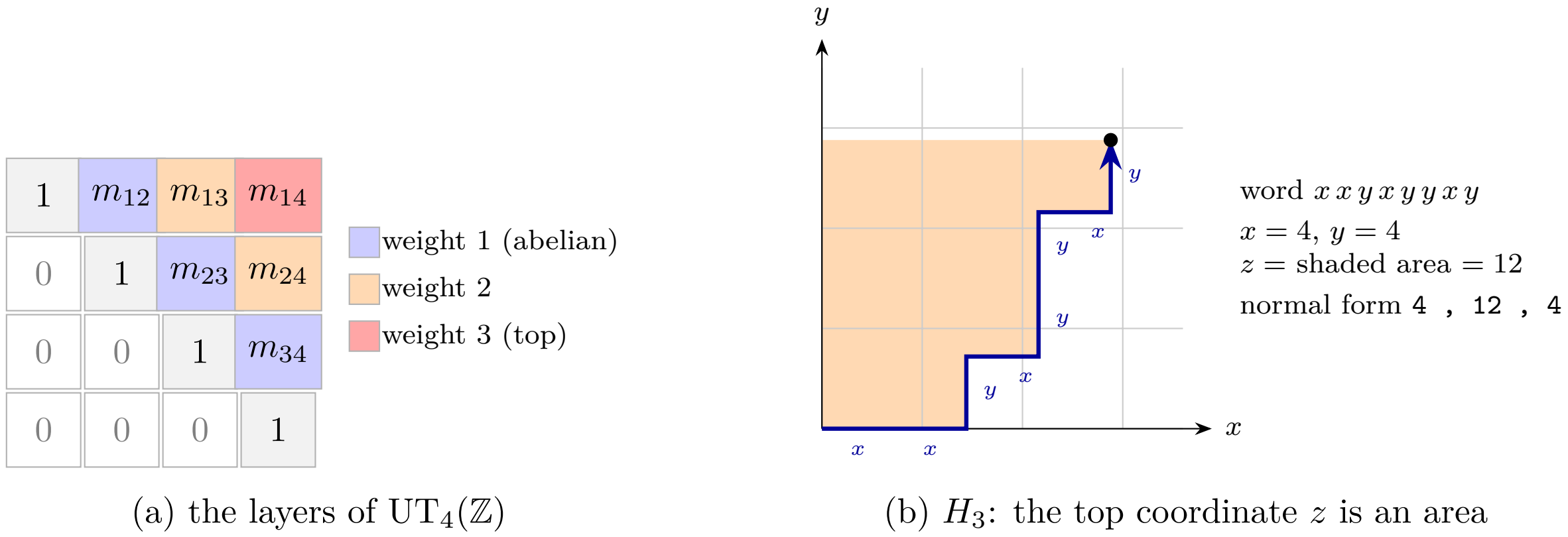
\begin{figure}[!htbp]
\centering
\begin{minipage}[b]{0.43\linewidth}\centering
\begin{tikzpicture}[x=0.78cm, y=0.78cm,
  c/.style={minimum size=0.74cm, draw=gray!60, font=\small},
  w1/.style={c, fill=blue!20}, w2/.style={c, fill=orange!30}, w3/.style={c, fill=red!35}]
  \foreach \i in {1,...,4} \foreach \j in {1,...,4} {
    \ifnum\j<\i \node[c, fill=white, text=gray] at (\j,-\i) {$0$};\fi
    \ifnum\j=\i \node[c, fill=gray!10] at (\j,-\i) {$1$};\fi }
  \node[w1] at (2,-1) {$m_{12}$}; \node[w1] at (3,-2) {$m_{23}$}; \node[w1] at (4,-3) {$m_{34}$};
  \node[w2] at (3,-1) {$m_{13}$}; \node[w2] at (4,-2) {$m_{24}$};
  \node[w3] at (4,-1) {$m_{14}$};
  \begin{scope}[font=\scriptsize, anchor=west]
    \node[w1, minimum size=0.3cm] at (4.9,-1.6) {}; \node at (5.15,-1.6) {weight 1 (abelian)};
    \node[w2, minimum size=0.3cm] at (4.9,-2.2) {}; \node at (5.15,-2.2) {weight 2};
    \node[w3, minimum size=0.3cm] at (4.9,-2.8) {}; \node at (5.15,-2.8) {weight 3 (top)};
  \end{scope}
\end{tikzpicture}\\[2pt]
{\small (a) the layers of $\UT_4(\Z)$}
\end{minipage}\hfill
\begin{minipage}[b]{0.52\linewidth}\centering
\begin{tikzpicture}[x=0.72cm, y=0.72cm, >=Stealth]
  \fill[orange!30] (0,0) -- (2,0) -- (2,1) -- (3,1) -- (3,3) -- (4,3) -- (4,4) -- (0,4) -- cycle;
  \draw[gray!40] (0,0) grid (5,5);
  \draw[->] (0,0) -- (5.4,0) node[right, font=\scriptsize] {$x$};
  \draw[->] (0,0) -- (0,5.4) node[above, font=\scriptsize] {$y$};
  \draw[very thick, blue!60!black, ->] (0,0) -- (2,0) -- (2,1) -- (3,1) -- (3,3) -- (4,3) -- (4,4);
  \foreach \p/\l/\a in {{(0.5,0)}/x/below, {(1.5,0)}/x/below, {(2,0.5)}/y/right, {(2.5,1)}/x/below right,
                        {(3,1.5)}/y/right, {(3,2.5)}/y/right, {(3.5,3)}/x/below right, {(4,3.5)}/y/right}
    \node[font=\tiny, \a=1pt, text=blue!60!black] at \p {$\l$};
  \fill (4,4) circle (2pt);
  \node[font=\scriptsize, align=left, anchor=west] at (5.6,2.5)
    {word $x\,x\,y\,x\,y\,y\,x\,y$\\[2pt] $x=4$, $y=4$\\ $z=$ shaded area $=12$\\[2pt] normal form \texttt{4 , 12 , 4}};
\end{tikzpicture}\\[2pt]
{\small (b) $H_3$: the top coordinate $z$ is an area}
\end{minipage}
\caption{Layers by commutator weight. (a)~An element of $\UT_4(\Z)$ is
determined by its six entries above the diagonal. The $k$-th superdiagonal
is the weight-$k$ layer (\cref{def:lcs}); the weight-1 entries form the
abelianization, and the corner $m_{14}$ is the single top-weight
coordinate, which is the hardest to learn in our experiments (\cref{sec:groups,sec:scaffold}).
(b)~In $H_3$ a word draws a lattice path whose steps are the letters
($x^{\pm1}$ horizontal, $y^{\pm1}$ vertical). The weight-1 coordinates $x,y$
give the endpoint of the path, i.e.\ the net letter counts. The weight-2 coordinate
$z$ adds the current $x$ at
every $y$-step, so it is the signed area between the path and the
$y$-axis, which depends on the order of the letters and not only on their
counts.}
\label{fig:layers}
\end{figure}

\paragraph{Layers of $\UT_n$.}
For $\UT_n(\Z)$ the lower central series is explicit: $\gamma_k\UT_n(\Z)$
consists of the matrices whose first $k-1$ superdiagonals vanish. The entries
on the $k$-th superdiagonal, $(i,i+k)$ for $1\le i\le n-k$, give an
isomorphism $\gamma_k/\gamma_{k+1}\cong\Z^{n-k}$, and we call these
entries the \emph{weight-$k$ coordinates}.
$\UT_n(\Z)$ has class $c=n-1$, and its single top-weight coordinate, which we
call the \emph{top coordinate}, is the corner entry $(1,n)$. Multiplying on the right by $E_{j,j+1}^{\pm1}$ adds
$\pm$ column $j$ to column $j+1$. Hence, for a word $a_1\cdots a_L$,
\begin{equation}
  \text{entry }(i,i+k)\;=\sum_{p_1<p_2<\dots<p_k}
  \varepsilon^{(i)}_{p_1}\,\varepsilon^{(i+1)}_{p_2}\cdots
  \varepsilon^{(i+k-1)}_{p_k},
  \label{eq:iterated}
\end{equation}
where $\varepsilon^{(j)}_p=\pm1$ if $a_p=E_{j,j+1}^{\pm1}$ and $0$ otherwise.
A weight-$k$ coordinate is thus an iterated sum of degree $k$ over the
positions of the word, and hence a polynomial of degree $k$ in the input. For
$H_3$, $x$ and $y$ are the net counts of the letters $E_{12}^{\pm1}$ and $E_{23}^{\pm1}$,
and $z=\sum_{p<q}\varepsilon^{(1)}_p\varepsilon^{(2)}_q$ is a signed count of
pairs, the discrete analogue of the signed area between the path $(x,y)$ and the $y$-axis (\cref{fig:layers}).
For a random word of length $L$, a weight-$k$ coordinate has typical size
$L^{k/2}$ (derivation in \cref{app:walks}).

\paragraph{Growth degree and Hirsch length.}
By Gromov's theorem \citep{gromov1981polynomial}, a finitely generated group
has polynomial growth exactly when it is \emph{virtually nilpotent}, i.e.\
it has a nilpotent subgroup of finite index. For a finitely generated
nilpotent group the growth degree $d$ is given by the Bass--Guivarc'h formula
\citep{bass1972degree,guivarch1973croissance}:
\begin{equation}
  d \;=\; \sum_{k\ge 1} k\,\operatorname{rank}\!\left(\gamma_k G/\gamma_{k+1} G\right),
  \label{eq:bass}
\end{equation}
where the rank of a finitely generated abelian group is the number of $\Z$
factors in it. The \emph{Hirsch length} is the unweighted sum,
\begin{equation}
  h \;=\; \sum_{k\ge 1} \operatorname{rank}\!\left(\gamma_k G/\gamma_{k+1} G\right),
  \label{eq:hirsch}
\end{equation}
i.e.\ the number of integer coordinates needed to describe an element. For $\UT_n(\Z)$ the
weight-$k$ layer has rank $n-k$, so
\[
  d=\sum_{k=1}^{n-1}k(n-k)=\frac{n^3-n}{6},\qquad h=\frac{n(n-1)}{2},\qquad c=n-1.
\]
For example, $H_3$ has two generators, $d=4$, $h=3$ and $c=2$, whereas
$\Z^4$ has $d=h=4$ and $c=1$. The three invariants $d$, $h$ and $c$ are
different measures of the complexity of a nilpotent group: $d$ measures how fast
the number of elements within distance $r$ grows, $h$ counts coordinates, and $c$ counts how
deeply commutators nest.

\paragraph{Return probabilities and complexity.}
A random word of length $L$ has letters drawn independently and uniformly
from $A=S\cup S^{-1}$; the element it represents is the position of the
\emph{simple random walk} on $G$ after $L$ steps. The
\emph{return probability} $p_{2L}(e)$ is the probability that a random word
of length $2L$ represents the identity. It decays polynomially, like
$L^{-d/2}$, for polynomial growth of degree $d$, like
$\exp(-\Theta(L^{1/3}))$ for $BS(1,2)$ and $\Z_2\wr\Z$, and exponentially for
$F_2$ (references and heuristics in \cref{app:walks}). Some
hypotheses also refer to the circuit complexity of the word problem
($\mathrm{TC}^0$ versus $\mathrm{NC}^1$); the classes and the known results for our groups are recalled in \cref{app:circuits}.

\subsection{Learnability measures}
\label{sec:measures}

In E1, $N$ counts independently sampled strings. In T-nf, it counts
independently sampled words, each paired with its normal form. In T-eq,
$N$ counts word pairs drawn from a pool, alternating positive and negative
examples (\cref{app:teq}). We train separate models at each size on a
power-of-two grid, typically from $2^8$ to $2^{17}$ or $2^{19}$, with
multiple run seeds. For the chain source (\cref{sec:mathlib}), $N$ measures
the primitive-token budget in units of one top-level statement, and the
grid includes smaller budgets.

\paragraph{Excess loss.}
For language modeling we report the \emph{excess loss}: the cross-entropy
of the model on test samples, in bits per sample, minus the exact entropy of
the source per sample. In expectation this is the Kullback--Leibler divergence
$D_{\mathrm{KL}}(P_{\mathrm{source}}\,\|\,P_{\mathrm{model}})$. The expectation is nonnegative and vanishes exactly when the
model reproduces the source distribution. $N_2$ denotes the training-set size
at which the excess loss falls to $2$ bits per sample.

\paragraph{Sample complexity.}
For word problems, a model output counts as correct only if every token of
the answer is correct (\emph{exact match}). The \emph{sample complexity} at
word length $L$ is
\begin{equation}
  \Nstar(L) \;=\; \min\bigl\{N : \bigl(\text{exact-match accuracy on test words of length } L\bigr) \ge 0.9\bigr\}.
\end{equation}
In practice we average the accuracy over seeds at each $N$ (the
\emph{seed-mean curve}; some tables and figures use the pointwise median over seeds,
the \emph{median-seed curve}, instead, as stated in their captions) and find where this curve first crosses $0.9$,
interpolating linearly in $\log N$ between adjacent grid points (details in \cref{app:aggregation}). If the
curve never reaches $0.9$, $\Nstar$ is \emph{censored} and reported as a
lower bound ``$>N_{\max}$''. If it already reaches $0.9$ at the smallest
$N$, the value is at the \emph{grid floor} and reported as ``$\le256$''. We
summarize how $\Nstar$ grows with $L$ by an exponent $\kappa$, defined as the
least-squares slope of $\log\Nstar$ against $\log L$, so that
$\Nstar\propto L^{\kappa}$ over the fitted range.

A data-scaling exponent at fixed $L$ describes how error changes with
training-set size. We focus on $\Nstar(L)$ because it measures how many
examples are needed to maintain a specified accuracy as words grow longer
and the range of possible endpoints expands.

\section{Hypotheses and a coverage theory}
\label{sec:theory}

\hyp{H1}, tested in E1, concerns compressibility at fixed entropy.
\hyp{H2a}--\hyp{H2d}, tested in E2, are competing predictions for how the
amount of data needed to solve a word problem grows with the word length
$L$; the first two are derived from a simple counting model, the
\emph{coverage learner}. \hyp{H3} concerns which group invariant
predicts learnability. \Cref{tab:hypotheses} summarizes the evidence for each hypothesis.

\begin{hypothesis}[\hyp{H1} (compressibility helps)]
\label{hyp:h1}
At fixed entropy, transformers need fewer samples to reach a given
excess loss on a hierarchical macro source (short description) than on
a flat source (long description).
\end{hypothesis}

We next introduce the coverage learner and derive from it a lower bound on
the amount of data needed, which leads to \hyp{H2a} and \hyp{H2b}.
Consider an idealized learner that can tell which element a word
represents (its \emph{endpoint}, the end of the random walk spelled by the
word) but can output the normal form of that element only if it has seen
this normal form as a target in training. We call it a \emph{coverage
learner} because it answers a test word correctly exactly when the training set
\emph{covers} its endpoint. Let $q$ be the distribution of the
endpoints of training words (in our experiments the training lengths are
uniform in $\{1,\dots,L\}$) and $p=p_L$ that of test words (length exactly
$L$). With $N$ independent training examples, the expected test accuracy of
the coverage learner is
\begin{equation}
  \mathrm{acc}_{\mathrm{cov}}(N)\;=\;\sum_{g\in G}p(g)\,\bigl[1-(1-q(g))^N\bigr].
  \label{eq:covacc}
\end{equation}
We write $\Nstar_{\mathrm{cov}}(L)$ for the smallest $N$ at which this
reaches $0.9$. Using the collision identity of \cref{prop:renyi}, we bound it
from below in terms of the return probability (the identity and the proofs are in \cref{app:coverage}).

\begin{proposition}[Coverage lower bound]
\label{prop:covlb}
Let the step distribution $\phi$ of the random walk be symmetric, $\phi(s)=\phi(s^{-1})$ (as for the simple random walk, where $\phi$ is uniform on $A$), and let $p_n=\phi^{*n}$ be the distribution of its position after $n$ steps. Then $\max_gp_{2m}(g)=p_{2m}(e)$ and
$\max_gp_{2m+1}(g)\le p_{2m}(e)$ for all $m\ge0$. Consequently, for
\emph{any} training distribution $q$, a coverage learner trained on $N$
examples has test accuracy at most $N\,p_{2\lfloor L/2\rfloor}(e)$, and
\[
  \Nstar_{\mathrm{cov}}(L)\;\ge\;\frac{0.9}{p_{2\lfloor L/2\rfloor}(e)} .
\]
\end{proposition}

With the return probabilities of \cref{sec:growth}, the coverage learner
needs at least of order $L^{d/2}$ examples for a group of polynomial growth
of degree $d$, at least $\exp(\Theta(L^{1/3}))$ for $BS(1,2)$ and $\Z_2\wr\Z$,
and a number exponential in $L$ for $F_2$. Since \cref{prop:covlb} is only a
lower bound, we compare mainly with $\Nstar_{\mathrm{cov}}$ computed for the training and test distributions we use
(\cref{sec:groups}, \cref{tab:coverage}), not with these asymptotic exponents.

\begin{hypothesis}[\hyp{H2a} (joint coverage)]
\label{hyp:h2a}
Transformers learn word problems like a coverage learner: their $\Nstar(L)$
tracks $\Nstar_{\mathrm{cov}}(L)$, and therefore grows at least like
$L^{d/2}$ for a group of polynomial growth of degree $d$, and
super-polynomially for $BS(1,2)$, $\Z_2\wr\Z$ and $F_2$.
\end{hypothesis}

Our normal forms are coordinate vectors serialized as tokens rather than
opaque labels, so a learner may instead cover each output coordinate
separately, answering correctly whenever each coordinate value of the
answer has occurred somewhere in training, even if never in this
combination. For $\UT_n$, the top coordinate has the largest typical scale,
of order $L^{c/2}$ for nilpotency class $c$; for $\Z^d$ ($c=1$) every coordinate
has scale $L^{1/2}$. We use this scale as a
heuristic for the number of likely values (\cref{app:coverage}).

\begin{hypothesis}[\hyp{H2b} (coordinate-wise coverage)]
\label{hyp:h2b}
If the learner covers coordinates separately, then
$\Nstar(L)\propto L^{c/2}$. This gives exponent $1/2$ for every $\Z^d$, $1$ for
$H_3$, $3/2$ for $\UT_4$, and $2$ for $\UT_5$.
\end{hypothesis}

\hyp{H2a} and \hyp{H2b} make different predictions for $\Z^4$ and $H_3$,
which both have $d=4$ but have $c=1$ and $c=2$, respectively. The pair $\Z^6$ ($d=6$, $c=1$)
and $\UT_4$ ($d=10$, $c=3$) gives a second test.

\begin{hypothesis}[\hyp{H2c} (Hirsch length)]
\label{hyp:h2c}
Alternatively, the relevant dimension is the Hirsch length $h$, the number
of integer coordinates of an element (\cref{sec:growth}). (Equivalently, $h$
is the dimension of the nilpotent Lie group in which $G$ sits as a lattice,
its Mal'cev completion.) This is the analogue of the dimension of the data
manifold in the scaling theory of \citet{sharma2020scaling}, and the prediction is
$\Nstar(L)\propto L^{h/2}$. In our panel the predictions based on $d$ and $h$ differ for $H_3$, $\UT_4$ and $\UT_5$: $(d,h)$ is
$(3,3)$ for $\Z^3$, $(4,3)$ for $H_3$, $(4,4)$ for $\Z^4$, $(6,6)$ for $\Z^6$,
$(10,6)$ for $\UT_4$ and $(20,10)$ for $\UT_5$.
\end{hypothesis}

\begin{hypothesis}[\hyp{H2d} (algorithmic regime)]
\label{hyp:h2d}
A learner that acquires the group law itself, i.e.\ a finite algorithm that
computes the answer for every word, needs no coverage of the answers. Its
$\Nstar(L)$ grows slowly in $L$ and independently of $d$, and is governed by
the description length of the algorithm and by whether the architecture can
express it (the circuit classes recalled in \cref{app:circuits}). Word problems of
non-solvable finite groups such as $A_5$ are
$\mathrm{NC}^1$-complete \citep{barrington1989bounded}, and $F_2$ is $\mathrm{NC}^1$-hard
\citep{robinson1993parallel,bartholdi2019alogtime}. By contrast, the word
problems of nilpotent groups \citep{robinson1993parallel,myasnikov2017tc0},
of $BS(1,2)$ \citep{diekert2014baumslag} and of the lamplighter group
(\cref{app:circuits}) are in $\mathrm{TC}^0$, and fixed-depth
transformers with logarithmic-precision arithmetic can be simulated in uniform $\mathrm{TC}^0$
\citep{merrill2023parallelism,merrill2024illusion}.
\end{hypothesis}

The transition from coverage to the algorithmic regime as the amount of data grows may be abrupt,
as in \emph{grokking}, where a network first memorizes its training set and only much later generalizes \citep{power2022grokking}. Compressibility could make this regime reachable with less data.

\begin{hypothesis}[\hyp{H3} (which invariant predicts learnability)]
\label{hyp:h3}
Comparisons within the panel can distinguish some predictions based on
growth degree $d$, Hirsch length $h$, nilpotency class $c$, and circuit class. The pair
$\{BS(1,2),\Z_2\wr\Z\}$ ($\mathrm{TC}^0$) versus $F_2$ ($\mathrm{NC}^1$-hard) separates growth
from expressivity at exponential growth.
\end{hypothesis}

\begin{table}[!htbp]
\centering\small
\begin{tabular}{p{0.21\linewidth}p{0.54\linewidth}l}
\toprule
Hypothesis & Outcome & Where\\
\midrule
\hyp{H1} (compressibility helps) & Supported, mainly at small $N$. The
hierarchical source needs less data, and both sources eventually reach
the entropy. & \cref{sec:e1results}\\
\addlinespace
\hyp{H2a} (joint coverage) & Rejected. The abelian groups of degree $2$ to
$6$ need almost the same data, and the measured $\Nstar$ is far below joint
coverage for $\Z^6$, $H_3$ and $F_2$ but above it for $BS(1,2)$ and the
lamplighter. & \cref{sec:groups}\\
\addlinespace
\hyp{H2b} (coordinate-wise coverage) & The ordering by class agrees with the prediction, but the
exponents do not ($\Z^2$ and $H_3$ have nearly the same exponent), and the
transformers need $4$ to $59$ times as much data as this baseline. &
\cref{sec:groups}\\
\addlinespace
\hyp{H2c} (Hirsch length) & Rejected: it predicts the wrong order for $\Z^4$
and $H_3$. & \cref{sec:groups}\\
\addlinespace
\hyp{H2d} (algorithmic regime) & Consistent for the abelian groups, whose
$\Nstar$ grows with $L$ in the same way for every $d$ \eqref{eq:additive};
the cost rises with nilpotency class. The predicted transition from coverage
was not examined. & \cref{sec:groups}\\
\addlinespace
\hyp{H3} (which invariant) & Among the groups compared, nilpotency class
orders difficulty, while growth degree and Hirsch length do not; the class is
not isolated as a cause. Circuit class does not account for the differences
among the exponential-growth groups. & \cref{sec:groups,sec:controls}\\
\bottomrule
\end{tabular}
\caption{Outcome of the hypotheses of \cref{sec:theory}.}
\label{tab:hypotheses}
\end{table}

\section{Experimental design}
\label{sec:design}

This section summarizes each experiment; \cref{app:generators,app:training,app:evaluation}
give every step of data generation, training and evaluation needed to
reproduce the results.

\subsection{E1: Hierarchical macro corpora}
\label{sec:e1}

E1 corpora are generated from a random macro library in the sense of
\cref{def:library}. Level $0$ has $k$ primitives, levels $1,\dots,D-1$ each
contain $K$ macros, and the top level $D$ contains $K_{\mathrm{top}}$
macros, each defined as a string of exactly $m$ symbols of the level
directly below (distinct within a level). By \cref{def:lengths}, every
top-level macro $\mu$ unwraps to a primitive string $u(\mu)$ of length $m^D$, its
\emph{codeword}, and different top-level macros have different codewords.
We size the top level separately because
$K_{\mathrm{top}}$ is the number of distinct codewords, while each macro of
level $D-1$ occurs on average $K_{\mathrm{top}}m/K$ times in the top-level
definitions, so the ratio $K_{\mathrm{top}}/K$ sets the amount of reuse. A
\emph{sample} concatenates the codewords of $n$ top-level macros drawn
independently from a Zipf law over their ranks, $p_r\propto r^{-s}$ for
$r=1,\dots,K_{\mathrm{top}}$. We use a Zipf law because usage frequencies in
natural and mathematical corpora are heavy-tailed; in Mathlib, for example, a
few lemmas are reused very often and most are reused rarely (\cref{sec:mathlib}). The model sees only these primitive strings,
never a macro symbol, the library, or the boundaries between codewords. In
the runs reported here $k=8$, $m=3$ and $K=16$; $D$, $K_{\mathrm{top}}$, the number $n$ of
top-level macros per sample, and $s$ vary (\cref{app:e1}). Because the codewords are distinct and of equal
length, a sample determines the sequence of drawn macros and vice versa, so
its entropy is exactly $nH(p)$, with $H(p)=-\sum_rp_r\log_2p_r$, which allows
us to report the excess loss.

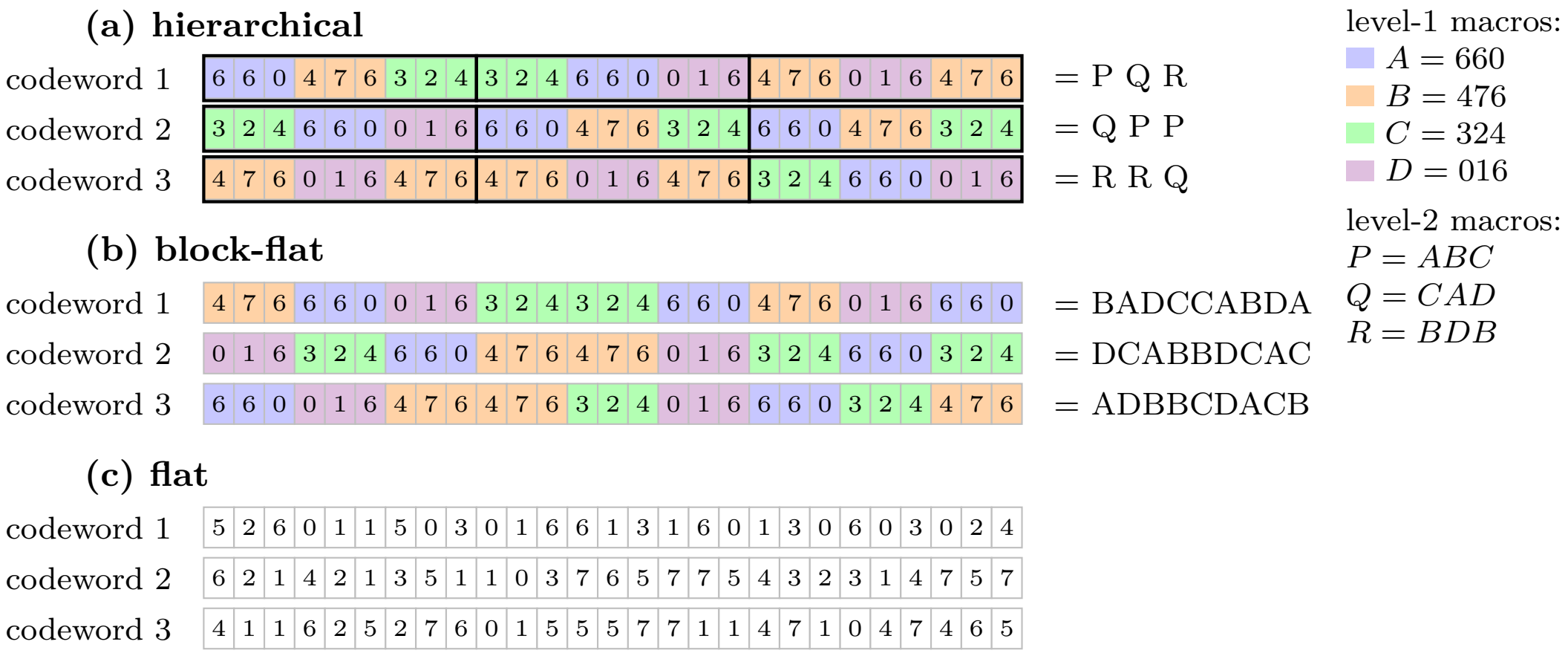
\begin{figure}[!htbp]
\centering
\begin{tikzpicture}[cell/.style={minimum width=0.27cm, minimum height=0.36cm, inner sep=0pt, draw=gray!50, font=\tiny}]
\node[anchor=west, font=\footnotesize\bfseries] at (-1.2,0.45) {(a) hierarchical};
\node[anchor=east, font=\scriptsize] at (-0.15,0.00) {codeword 1};
\node[cell, fill=blue!22] at (0.135,0.00) {6};
\node[cell, fill=blue!22] at (0.405,0.00) {6};
\node[cell, fill=blue!22] at (0.675,0.00) {0};
\node[cell, fill=orange!35] at (0.945,0.00) {4};
\node[cell, fill=orange!35] at (1.215,0.00) {7};
\node[cell, fill=orange!35] at (1.485,0.00) {6};
\node[cell, fill=green!30] at (1.755,0.00) {3};
\node[cell, fill=green!30] at (2.025,0.00) {2};
\node[cell, fill=green!30] at (2.295,0.00) {4};
\node[cell, fill=green!30] at (2.565,0.00) {3};
\node[cell, fill=green!30] at (2.835,0.00) {2};
\node[cell, fill=green!30] at (3.105,0.00) {4};
\node[cell, fill=blue!22] at (3.375,0.00) {6};
\node[cell, fill=blue!22] at (3.645,0.00) {6};
\node[cell, fill=blue!22] at (3.915,0.00) {0};
\node[cell, fill=violet!25] at (4.185,0.00) {0};
\node[cell, fill=violet!25] at (4.455,0.00) {1};
\node[cell, fill=violet!25] at (4.725,0.00) {6};
\node[cell, fill=orange!35] at (4.995,0.00) {4};
\node[cell, fill=orange!35] at (5.265,0.00) {7};
\node[cell, fill=orange!35] at (5.535,0.00) {6};
\node[cell, fill=violet!25] at (5.805,0.00) {0};
\node[cell, fill=violet!25] at (6.075,0.00) {1};
\node[cell, fill=violet!25] at (6.345,0.00) {6};
\node[cell, fill=orange!35] at (6.615,0.00) {4};
\node[cell, fill=orange!35] at (6.885,0.00) {7};
\node[cell, fill=orange!35] at (7.155,0.00) {6};
\draw[black, thick] (0.000,-0.20) rectangle (2.430,0.20);
\draw[black, thick] (2.430,-0.20) rectangle (4.860,0.20);
\draw[black, thick] (4.860,-0.20) rectangle (7.290,0.20);
\node[anchor=west, font=\scriptsize] at (7.440,0.00) {$=$ P Q R};
\node[anchor=east, font=\scriptsize] at (-0.15,-0.45) {codeword 2};
\node[cell, fill=green!30] at (0.135,-0.45) {3};
\node[cell, fill=green!30] at (0.405,-0.45) {2};
\node[cell, fill=green!30] at (0.675,-0.45) {4};
\node[cell, fill=blue!22] at (0.945,-0.45) {6};
\node[cell, fill=blue!22] at (1.215,-0.45) {6};
\node[cell, fill=blue!22] at (1.485,-0.45) {0};
\node[cell, fill=violet!25] at (1.755,-0.45) {0};
\node[cell, fill=violet!25] at (2.025,-0.45) {1};
\node[cell, fill=violet!25] at (2.295,-0.45) {6};
\node[cell, fill=blue!22] at (2.565,-0.45) {6};
\node[cell, fill=blue!22] at (2.835,-0.45) {6};
\node[cell, fill=blue!22] at (3.105,-0.45) {0};
\node[cell, fill=orange!35] at (3.375,-0.45) {4};
\node[cell, fill=orange!35] at (3.645,-0.45) {7};
\node[cell, fill=orange!35] at (3.915,-0.45) {6};
\node[cell, fill=green!30] at (4.185,-0.45) {3};
\node[cell, fill=green!30] at (4.455,-0.45) {2};
\node[cell, fill=green!30] at (4.725,-0.45) {4};
\node[cell, fill=blue!22] at (4.995,-0.45) {6};
\node[cell, fill=blue!22] at (5.265,-0.45) {6};
\node[cell, fill=blue!22] at (5.535,-0.45) {0};
\node[cell, fill=orange!35] at (5.805,-0.45) {4};
\node[cell, fill=orange!35] at (6.075,-0.45) {7};
\node[cell, fill=orange!35] at (6.345,-0.45) {6};
\node[cell, fill=green!30] at (6.615,-0.45) {3};
\node[cell, fill=green!30] at (6.885,-0.45) {2};
\node[cell, fill=green!30] at (7.155,-0.45) {4};
\draw[black, thick] (0.000,-0.65) rectangle (2.430,-0.25);
\draw[black, thick] (2.430,-0.65) rectangle (4.860,-0.25);
\draw[black, thick] (4.860,-0.65) rectangle (7.290,-0.25);
\node[anchor=west, font=\scriptsize] at (7.440,-0.45) {$=$ Q P P};
\node[anchor=east, font=\scriptsize] at (-0.15,-0.90) {codeword 3};
\node[cell, fill=orange!35] at (0.135,-0.90) {4};
\node[cell, fill=orange!35] at (0.405,-0.90) {7};
\node[cell, fill=orange!35] at (0.675,-0.90) {6};
\node[cell, fill=violet!25] at (0.945,-0.90) {0};
\node[cell, fill=violet!25] at (1.215,-0.90) {1};
\node[cell, fill=violet!25] at (1.485,-0.90) {6};
\node[cell, fill=orange!35] at (1.755,-0.90) {4};
\node[cell, fill=orange!35] at (2.025,-0.90) {7};
\node[cell, fill=orange!35] at (2.295,-0.90) {6};
\node[cell, fill=orange!35] at (2.565,-0.90) {4};
\node[cell, fill=orange!35] at (2.835,-0.90) {7};
\node[cell, fill=orange!35] at (3.105,-0.90) {6};
\node[cell, fill=violet!25] at (3.375,-0.90) {0};
\node[cell, fill=violet!25] at (3.645,-0.90) {1};
\node[cell, fill=violet!25] at (3.915,-0.90) {6};
\node[cell, fill=orange!35] at (4.185,-0.90) {4};
\node[cell, fill=orange!35] at (4.455,-0.90) {7};
\node[cell, fill=orange!35] at (4.725,-0.90) {6};
\node[cell, fill=green!30] at (4.995,-0.90) {3};
\node[cell, fill=green!30] at (5.265,-0.90) {2};
\node[cell, fill=green!30] at (5.535,-0.90) {4};
\node[cell, fill=blue!22] at (5.805,-0.90) {6};
\node[cell, fill=blue!22] at (6.075,-0.90) {6};
\node[cell, fill=blue!22] at (6.345,-0.90) {0};
\node[cell, fill=violet!25] at (6.615,-0.90) {0};
\node[cell, fill=violet!25] at (6.885,-0.90) {1};
\node[cell, fill=violet!25] at (7.155,-0.90) {6};
\draw[black, thick] (0.000,-1.10) rectangle (2.430,-0.70);
\draw[black, thick] (2.430,-1.10) rectangle (4.860,-0.70);
\draw[black, thick] (4.860,-1.10) rectangle (7.290,-0.70);
\node[anchor=west, font=\scriptsize] at (7.440,-0.90) {$=$ R R Q};
\node[anchor=west, font=\footnotesize\bfseries] at (-1.2,-1.55) {(b) block-flat};
\node[anchor=east, font=\scriptsize] at (-0.15,-2.00) {codeword 1};
\node[cell, fill=orange!35] at (0.135,-2.00) {4};
\node[cell, fill=orange!35] at (0.405,-2.00) {7};
\node[cell, fill=orange!35] at (0.675,-2.00) {6};
\node[cell, fill=blue!22] at (0.945,-2.00) {6};
\node[cell, fill=blue!22] at (1.215,-2.00) {6};
\node[cell, fill=blue!22] at (1.485,-2.00) {0};
\node[cell, fill=violet!25] at (1.755,-2.00) {0};
\node[cell, fill=violet!25] at (2.025,-2.00) {1};
\node[cell, fill=violet!25] at (2.295,-2.00) {6};
\node[cell, fill=green!30] at (2.565,-2.00) {3};
\node[cell, fill=green!30] at (2.835,-2.00) {2};
\node[cell, fill=green!30] at (3.105,-2.00) {4};
\node[cell, fill=green!30] at (3.375,-2.00) {3};
\node[cell, fill=green!30] at (3.645,-2.00) {2};
\node[cell, fill=green!30] at (3.915,-2.00) {4};
\node[cell, fill=blue!22] at (4.185,-2.00) {6};
\node[cell, fill=blue!22] at (4.455,-2.00) {6};
\node[cell, fill=blue!22] at (4.725,-2.00) {0};
\node[cell, fill=orange!35] at (4.995,-2.00) {4};
\node[cell, fill=orange!35] at (5.265,-2.00) {7};
\node[cell, fill=orange!35] at (5.535,-2.00) {6};
\node[cell, fill=violet!25] at (5.805,-2.00) {0};
\node[cell, fill=violet!25] at (6.075,-2.00) {1};
\node[cell, fill=violet!25] at (6.345,-2.00) {6};
\node[cell, fill=blue!22] at (6.615,-2.00) {6};
\node[cell, fill=blue!22] at (6.885,-2.00) {6};
\node[cell, fill=blue!22] at (7.155,-2.00) {0};
\node[anchor=west, font=\scriptsize] at (7.440,-2.00) {$=$ BADCCABDA};
\node[anchor=east, font=\scriptsize] at (-0.15,-2.45) {codeword 2};
\node[cell, fill=violet!25] at (0.135,-2.45) {0};
\node[cell, fill=violet!25] at (0.405,-2.45) {1};
\node[cell, fill=violet!25] at (0.675,-2.45) {6};
\node[cell, fill=green!30] at (0.945,-2.45) {3};
\node[cell, fill=green!30] at (1.215,-2.45) {2};
\node[cell, fill=green!30] at (1.485,-2.45) {4};
\node[cell, fill=blue!22] at (1.755,-2.45) {6};
\node[cell, fill=blue!22] at (2.025,-2.45) {6};
\node[cell, fill=blue!22] at (2.295,-2.45) {0};
\node[cell, fill=orange!35] at (2.565,-2.45) {4};
\node[cell, fill=orange!35] at (2.835,-2.45) {7};
\node[cell, fill=orange!35] at (3.105,-2.45) {6};
\node[cell, fill=orange!35] at (3.375,-2.45) {4};
\node[cell, fill=orange!35] at (3.645,-2.45) {7};
\node[cell, fill=orange!35] at (3.915,-2.45) {6};
\node[cell, fill=violet!25] at (4.185,-2.45) {0};
\node[cell, fill=violet!25] at (4.455,-2.45) {1};
\node[cell, fill=violet!25] at (4.725,-2.45) {6};
\node[cell, fill=green!30] at (4.995,-2.45) {3};
\node[cell, fill=green!30] at (5.265,-2.45) {2};
\node[cell, fill=green!30] at (5.535,-2.45) {4};
\node[cell, fill=blue!22] at (5.805,-2.45) {6};
\node[cell, fill=blue!22] at (6.075,-2.45) {6};
\node[cell, fill=blue!22] at (6.345,-2.45) {0};
\node[cell, fill=green!30] at (6.615,-2.45) {3};
\node[cell, fill=green!30] at (6.885,-2.45) {2};
\node[cell, fill=green!30] at (7.155,-2.45) {4};
\node[anchor=west, font=\scriptsize] at (7.440,-2.45) {$=$ DCABBDCAC};
\node[anchor=east, font=\scriptsize] at (-0.15,-2.90) {codeword 3};
\node[cell, fill=blue!22] at (0.135,-2.90) {6};
\node[cell, fill=blue!22] at (0.405,-2.90) {6};
\node[cell, fill=blue!22] at (0.675,-2.90) {0};
\node[cell, fill=violet!25] at (0.945,-2.90) {0};
\node[cell, fill=violet!25] at (1.215,-2.90) {1};
\node[cell, fill=violet!25] at (1.485,-2.90) {6};
\node[cell, fill=orange!35] at (1.755,-2.90) {4};
\node[cell, fill=orange!35] at (2.025,-2.90) {7};
\node[cell, fill=orange!35] at (2.295,-2.90) {6};
\node[cell, fill=orange!35] at (2.565,-2.90) {4};
\node[cell, fill=orange!35] at (2.835,-2.90) {7};
\node[cell, fill=orange!35] at (3.105,-2.90) {6};
\node[cell, fill=green!30] at (3.375,-2.90) {3};
\node[cell, fill=green!30] at (3.645,-2.90) {2};
\node[cell, fill=green!30] at (3.915,-2.90) {4};
\node[cell, fill=violet!25] at (4.185,-2.90) {0};
\node[cell, fill=violet!25] at (4.455,-2.90) {1};
\node[cell, fill=violet!25] at (4.725,-2.90) {6};
\node[cell, fill=blue!22] at (4.995,-2.90) {6};
\node[cell, fill=blue!22] at (5.265,-2.90) {6};
\node[cell, fill=blue!22] at (5.535,-2.90) {0};
\node[cell, fill=green!30] at (5.805,-2.90) {3};
\node[cell, fill=green!30] at (6.075,-2.90) {2};
\node[cell, fill=green!30] at (6.345,-2.90) {4};
\node[cell, fill=orange!35] at (6.615,-2.90) {4};
\node[cell, fill=orange!35] at (6.885,-2.90) {7};
\node[cell, fill=orange!35] at (7.155,-2.90) {6};
\node[anchor=west, font=\scriptsize] at (7.440,-2.90) {$=$ ADBBCDACB};
\node[anchor=west, font=\footnotesize\bfseries] at (-1.2,-3.55) {(c) flat};
\node[anchor=east, font=\scriptsize] at (-0.15,-4.00) {codeword 1};
\node[cell, fill=white] at (0.135,-4.00) {5};
\node[cell, fill=white] at (0.405,-4.00) {2};
\node[cell, fill=white] at (0.675,-4.00) {6};
\node[cell, fill=white] at (0.945,-4.00) {0};
\node[cell, fill=white] at (1.215,-4.00) {1};
\node[cell, fill=white] at (1.485,-4.00) {1};
\node[cell, fill=white] at (1.755,-4.00) {5};
\node[cell, fill=white] at (2.025,-4.00) {0};
\node[cell, fill=white] at (2.295,-4.00) {3};
\node[cell, fill=white] at (2.565,-4.00) {0};
\node[cell, fill=white] at (2.835,-4.00) {1};
\node[cell, fill=white] at (3.105,-4.00) {6};
\node[cell, fill=white] at (3.375,-4.00) {6};
\node[cell, fill=white] at (3.645,-4.00) {1};
\node[cell, fill=white] at (3.915,-4.00) {3};
\node[cell, fill=white] at (4.185,-4.00) {1};
\node[cell, fill=white] at (4.455,-4.00) {6};
\node[cell, fill=white] at (4.725,-4.00) {0};
\node[cell, fill=white] at (4.995,-4.00) {1};
\node[cell, fill=white] at (5.265,-4.00) {3};
\node[cell, fill=white] at (5.535,-4.00) {0};
\node[cell, fill=white] at (5.805,-4.00) {6};
\node[cell, fill=white] at (6.075,-4.00) {0};
\node[cell, fill=white] at (6.345,-4.00) {3};
\node[cell, fill=white] at (6.615,-4.00) {0};
\node[cell, fill=white] at (6.885,-4.00) {2};
\node[cell, fill=white] at (7.155,-4.00) {4};
\node[anchor=east, font=\scriptsize] at (-0.15,-4.45) {codeword 2};
\node[cell, fill=white] at (0.135,-4.45) {6};
\node[cell, fill=white] at (0.405,-4.45) {2};
\node[cell, fill=white] at (0.675,-4.45) {1};
\node[cell, fill=white] at (0.945,-4.45) {4};
\node[cell, fill=white] at (1.215,-4.45) {2};
\node[cell, fill=white] at (1.485,-4.45) {1};
\node[cell, fill=white] at (1.755,-4.45) {3};
\node[cell, fill=white] at (2.025,-4.45) {5};
\node[cell, fill=white] at (2.295,-4.45) {1};
\node[cell, fill=white] at (2.565,-4.45) {1};
\node[cell, fill=white] at (2.835,-4.45) {0};
\node[cell, fill=white] at (3.105,-4.45) {3};
\node[cell, fill=white] at (3.375,-4.45) {7};
\node[cell, fill=white] at (3.645,-4.45) {6};
\node[cell, fill=white] at (3.915,-4.45) {5};
\node[cell, fill=white] at (4.185,-4.45) {7};
\node[cell, fill=white] at (4.455,-4.45) {7};
\node[cell, fill=white] at (4.725,-4.45) {5};
\node[cell, fill=white] at (4.995,-4.45) {4};
\node[cell, fill=white] at (5.265,-4.45) {3};
\node[cell, fill=white] at (5.535,-4.45) {2};
\node[cell, fill=white] at (5.805,-4.45) {3};
\node[cell, fill=white] at (6.075,-4.45) {1};
\node[cell, fill=white] at (6.345,-4.45) {4};
\node[cell, fill=white] at (6.615,-4.45) {7};
\node[cell, fill=white] at (6.885,-4.45) {5};
\node[cell, fill=white] at (7.155,-4.45) {7};
\node[anchor=east, font=\scriptsize] at (-0.15,-4.90) {codeword 3};
\node[cell, fill=white] at (0.135,-4.90) {4};
\node[cell, fill=white] at (0.405,-4.90) {1};
\node[cell, fill=white] at (0.675,-4.90) {1};
\node[cell, fill=white] at (0.945,-4.90) {6};
\node[cell, fill=white] at (1.215,-4.90) {2};
\node[cell, fill=white] at (1.485,-4.90) {5};
\node[cell, fill=white] at (1.755,-4.90) {2};
\node[cell, fill=white] at (2.025,-4.90) {7};
\node[cell, fill=white] at (2.295,-4.90) {6};
\node[cell, fill=white] at (2.565,-4.90) {0};
\node[cell, fill=white] at (2.835,-4.90) {1};
\node[cell, fill=white] at (3.105,-4.90) {5};
\node[cell, fill=white] at (3.375,-4.90) {5};
\node[cell, fill=white] at (3.645,-4.90) {5};
\node[cell, fill=white] at (3.915,-4.90) {7};
\node[cell, fill=white] at (4.185,-4.90) {7};
\node[cell, fill=white] at (4.455,-4.90) {1};
\node[cell, fill=white] at (4.725,-4.90) {1};
\node[cell, fill=white] at (4.995,-4.90) {4};
\node[cell, fill=white] at (5.265,-4.90) {7};
\node[cell, fill=white] at (5.535,-4.90) {1};
\node[cell, fill=white] at (5.805,-4.90) {0};
\node[cell, fill=white] at (6.075,-4.90) {4};
\node[cell, fill=white] at (6.345,-4.90) {7};
\node[cell, fill=white] at (6.615,-4.90) {4};
\node[cell, fill=white] at (6.885,-4.90) {6};
\node[cell, fill=white] at (7.155,-4.90) {5};
\node[anchor=north west, font=\scriptsize, align=left] at (10.04,0.75) {level-1 macros:\\\textcolor{blue!22}{\rule{0.25cm}{0.18cm}} $A=660$\\\textcolor{orange!35}{\rule{0.25cm}{0.18cm}} $B=476$\\\textcolor{green!30}{\rule{0.25cm}{0.18cm}} $C=324$\\\textcolor{violet!25}{\rule{0.25cm}{0.18cm}} $D=016$\\[3pt] level-2 macros:\\$P=A B C$\\$Q=C A D$\\$R=B D B$};
\end{tikzpicture}
\caption{The E1 source and its controls, drawn for a depth-3 library with
$k=8$ primitives, $m=3$ and four level-1 macros (colors). All three
codebooks have the same number of codewords of the same length ($m^3=27$
primitives) and are sampled with the same frequencies, so the exact entropy
of a sample is the same. (a)~Hierarchical: every codeword is three level-2
macros (boxes), each made of three level-1 macros; parts recur across
codewords at both levels. (b)~Block-flat: the same level-1 macros, but each
codeword is a random sequence of nine of them, with no shared higher-level definitions. (c)~Flat: random primitive strings with no shared macro definitions. Writing down the library therefore takes the fewest bits in
(a) and the most in (c) (for the main configuration of the runs, $K=16$,
$D=3$, $K_{\mathrm{top}}=256$: $3408$, $9360$ and $20736$ bits).}
\label{fig:e1codes}
\end{figure}

\paragraph{Control ladder.}
We attribute a result to compression only if it differs from each of the following null models. (a)~\emph{Flat codebook} (\cref{fig:e1codes}c), with
the same number of codewords, the same lengths and the same $p$, and hence
identical entropy, but with each codeword an independent random primitive
string with no shared sub-structure. The two sources thus differ in whether
codewords share parts, and hence in description length (\cref{sec:macros};
formulas for the bit counts are in \cref{app:design}); this difference also changes
local statistics, which we measure in \cref{sec:e1results}. (b)~\emph{Quanta
null}: the quanta model \citep{michaud2023quantization,hutter2021learning}
treats the data as a collection of discrete pieces of knowledge used with
Zipf frequencies $\propto r^{-(\alpha+1)}$ and predicts a learning curve
$\propto N^{-\alpha/(\alpha+1)}$, which depends only on the frequency law that
the two sources share. A third source, \emph{block-flat}
(\cref{fig:e1codes}b), separates reuse from local statistics and is
introduced in \cref{sec:e1results}. Generator variants not used in this paper and the
relation to the Random Hierarchy Model are discussed in \cref{app:design}.

\subsection{E2: Group word problems}
\label{sec:e2}

\paragraph{Tasks.}
\emph{T-nf} (normal form): map a word to the normal form of the element it
represents (for $\UT_n$ the integer entries above the diagonal, for $F_2$
the freely reduced word; \cref{app:tnf}). Training words have lengths
uniform in $\{1,\dots,L\}$ and letters uniform over $S\cup S^{-1}$, so each word is a path of the simple random walk (\cref{sec:growth}).

\emph{T-eq} (equality): given two words $u,v$ of length exactly
$L$, output a single token \texttt{yes} or \texttt{no} according to whether
they represent the same element, written $u=_Gv$. Half of the examples are
positive, drawn uniformly from the \emph{colliding pairs} of a large pool of
random words, that is, pairs of distinct words that represent the same element. Negatives are \emph{hard}: $u\ne_G v$
but $u$ and $v$ have the same image in the abelianization $G^{\mathrm{ab}}$
(\cref{sec:growth}), so they cannot be told apart by counting letters. The
negatives are weighted to match the one-word marginal of positive pairs
drawn from all colliding pairs, but the rejection and restriction steps of the
construction change both marginals, so the one-word marginals of the two classes
are not exactly equal; a one-word control (\cref{sec:teq}) measures how
much this leaks the label (construction in \cref{app:design} and
\cref{fig:teq}; exact procedure in \cref{app:teq}). For abelian $G$, where equal abelianizations mean equal elements and hard
negatives therefore do not exist, the sampler allows negatives with
different abelianizations (\cref{app:teq}). Because the answer
is a single token, exact match does not depend on the length of a normal
form, a dependence that penalizes groups with long normal forms in T-nf.
T-eq is not, however, a control that changes only the output length, since
compared with T-nf it also changes the input (two words instead of one), the
distribution of the words and the supervision signal.

\paragraph{Group panel.}
\Cref{tab:groups} lists the groups, all of whose normal forms are computed
exactly and checked by unit tests (\cref{app:generators}).

\begin{table}[!htbp]
\centering
\small
\begin{tabular}{lccccl}
\toprule
Group & \#gens & $d$ & $h$ & $c$ & Word problem \\
\midrule
$\Z^2,\Z^3,\Z^4,\Z^6$ & 2,3,4,6 & 2,3,4,6 & $=d$ & 1 & $\mathrm{TC}^0$ \\
$H_3=\UT_3(\Z)$ & 2 & 4 & 3 & 2 & $\mathrm{TC}^0$ \\
$\UT_4(\Z)$ & 3 & 10 & 6 & 3 & $\mathrm{TC}^0$ \\
$\UT_5(\Z)$ & 4 & 20 & 10 & 4 & $\mathrm{TC}^0$ \\
$BS(1,2)$ & 2 & exp & -- & -- & $\mathrm{TC}^0$ \\
$\Z_2\wr\Z$ (lamplighter) & 2 & exp & -- & -- & $\mathrm{TC}^0$ \\
$F_2$ & 2 & exp & -- & -- & $\mathrm{NC}^1$-hard \\
\bottomrule
\end{tabular}
\caption{Group panel for E2. $d$: growth degree \eqref{eq:bass}; $h$: Hirsch
length \eqref{eq:hirsch}; $c$: nilpotency class. Circuit classes of the word problem:
finitely generated nilpotent groups, uniform $\mathrm{TC}^0$
\citep{robinson1993parallel,myasnikov2017tc0}; $BS(1,2)$, $\mathrm{TC}^0$
\citep{robinson1993parallel}, uniform $\mathrm{TC}^0$-complete
\citep{diekert2014baumslag}; $\Z_2\wr\Z$, uniform $\mathrm{TC}^0$ by an elementary
counting argument (\cref{app:circuits}); $F_2$, $\mathrm{NC}^1$-hard
\citep{robinson1993parallel} and in $\mathrm{LSPACE}$ \citep{lipton1977logspace}.}
\label{tab:groups}
\end{table}

\paragraph{Groups rather than monoids.}
\citet[\S4.2]{aksenov2026compression} model mathematics with monoids rather
than groups: in a group, any element can be written as $mm'$ with two long macros $m,m'$ that nearly cancel, even when macros are an arbitrarily small fraction of all words, and this ``cancellation trick'' trivializes the
question of how much macros shorten elements. The trick concerns the length
of descriptions in terms of macros. E2 uses no macros; it asks how much data
a model needs to compute the normal form of a word, which is well defined for
groups. Our experiments on compression, E1 and the chain source
(\cref{sec:mathlib}), are free-monoid systems: samples are concatenations of
primitive symbols, and references expand without inverses. In the main E2 experiments, cancellation is possible because letters are drawn from $S\cup S^{-1}$. For $H_3$ the
analogue without inverses is the nonnegative Heisenberg monoid, the example
of a non-abelian monoid of polynomial growth in
\citet[\S4.3]{aksenov2026compression}; like $H_3$, it has growth degree $4$. A separate batch of runs (package~12, \cref{app:runs}) repeats the T-nf experiments for
$\Z^4$, $H_3$, $\UT_4$ and $\UT_5$ at $L=8,16$ on the positive monoids,
with words over $S$ only (\cref{app:positive}). The ordering by class is the
same as for the groups, and at $L=16$ the monoids need between $0.64$ and
$1.21$ times as many samples.

\paragraph{Evaluation and confounds.}
With lengths uniform in $\{1,\dots,L\}$, short words recur, and in our pilot
27--61\% of test inputs also appeared in training. We therefore report three
test views: the in-distribution test set; the \emph{novel} subset of test
inputs never seen in training; and a \emph{fixed-length} set of words of
length exactly $L$. Reported values of $\Nstar$ use the novel or
fixed-length views; model selection uses a separate validation split
(\cref{app:evaluation}). Normal-form length differs across groups, so we record it, and T-eq
provides a comparison with single-token outputs. Models may settle on the abelianization or another quotient \citep{zhang2026cosets}, so for $H_3$ we report
accuracy separately on the abelian coordinates and on the central
coordinate. Generator counts cannot be fully matched, since $\Z^d$ needs $d$
generators; we report results by generator count, and a dummy-generator
control is left for future work. We train on lengths up to $L$ and test at exactly $L$; we do not test transfer to longer words \citep{ebrahimi2026induction}.

\subsection{Models and training}

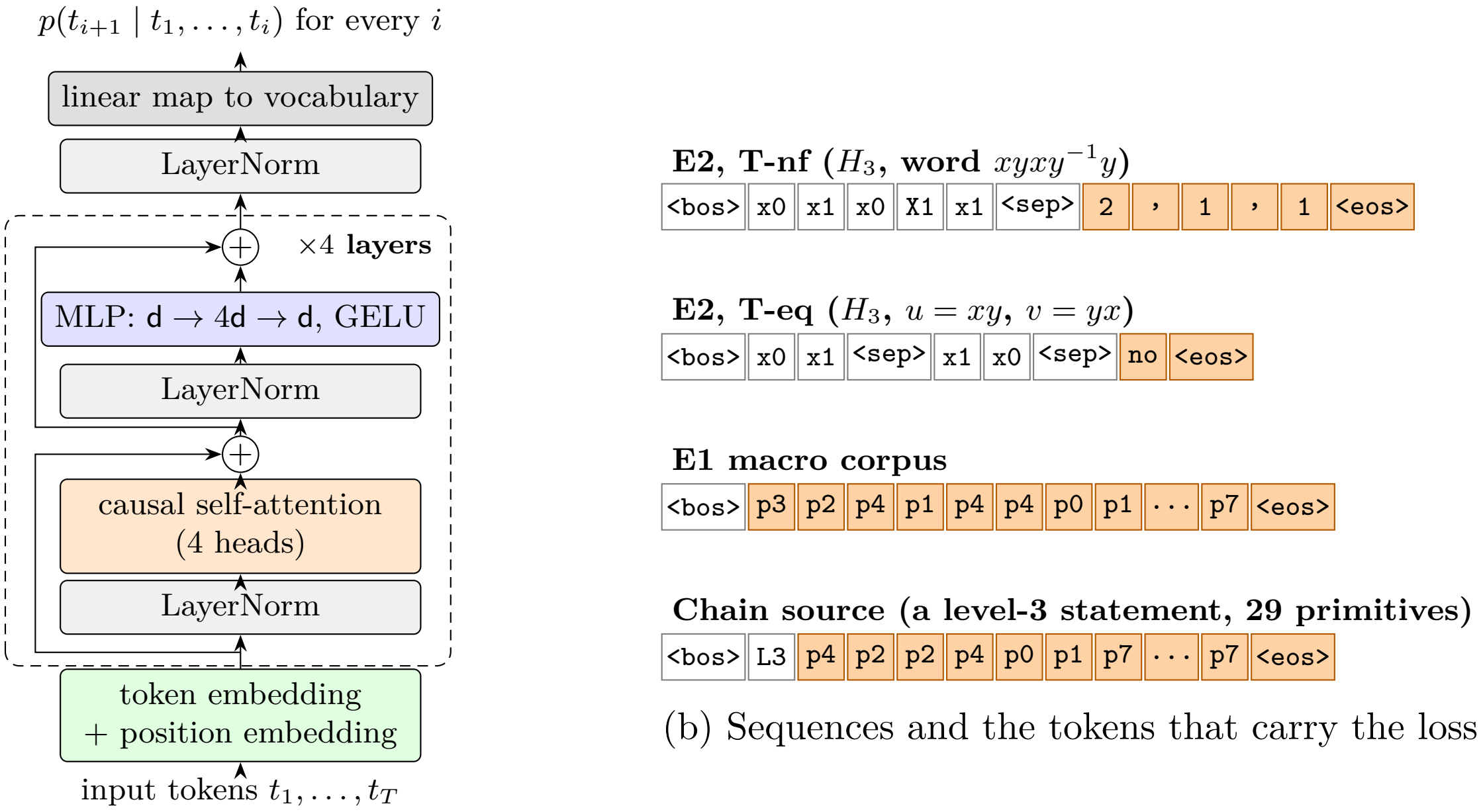
\begin{figure}[!htbp]
\centering
\begin{minipage}[c]{0.38\linewidth}
\centering
\begin{tikzpicture}[yscale=0.9,
  >=Stealth, font=\footnotesize,
  blk/.style={draw, rounded corners=2pt, minimum width=3.6cm, minimum height=0.5cm, align=center},
  ln/.style={blk, fill=gray!12},
  att/.style={blk, fill=orange!20},
  mlp/.style={blk, fill=blue!12},
  emb/.style={blk, fill=green!12},
  add/.style={circle, draw, inner sep=0pt, minimum size=3.6mm}]
  \node (in)  at (0,0)    {input tokens $t_1,\dots,t_T$};
  \node[emb] (emb) at (0,0.85) {token embedding\\ $+$ position embedding};
  \node[ln]  (ln1) at (0,2.05) {LayerNorm};
  \node[att] (att) at (0,2.95) {causal self-attention\\ (4 heads)};
  \node[add] (a1)  at (0,3.75) {$+$};
  \node[ln]  (ln2) at (0,4.45) {LayerNorm};
  \node[mlp] (mlp) at (0,5.25) {MLP: $\dm\to4\dm\to\dm$, GELU};
  \node[add] (a2)  at (0,6.05) {$+$};
  \node[ln]  (lnf) at (0,6.95) {LayerNorm};
  \node[blk, fill=gray!25] (head) at (0,7.7) {linear map to vocabulary};
  \node (out) at (0,8.55) {$p(t_{i+1}\mid t_1,\dots,t_i)$ for every $i$};
  \draw[->] (in) -- (emb);
  \draw[->] (emb) -- (ln1);
  \draw[->] (ln1) -- (att);
  \draw[->] (att) -- (a1);
  \draw[->] (a1) -- (ln2);
  \draw[->] (ln2) -- (mlp);
  \draw[->] (mlp) -- (a2);
  \draw[->] (a2) -- (lnf);
  \draw[->] (lnf) -- (head);
  \draw[->] (head) -- (out);
  \draw[->] (0,1.55) -- (-2.05,1.55) |- (a1);
  \draw[->] (0,4.05) -- (-2.05,4.05) |- (a2);
  \draw[densely dashed, rounded corners=4pt] (-2.35,1.4) rectangle (2.1,6.4);
  \node[anchor=north east, font=\scriptsize\bfseries] at (2.05,6.35) {$\times4$ layers};
\end{tikzpicture}

\smallskip
(a) The network
\end{minipage}\hfill
\begin{minipage}[c]{0.6\linewidth}
\centering
\begin{tikzpicture}[
  font=\scriptsize,
  tok/.style={draw=black!50, minimum height=4.6mm, minimum width=4.6mm, inner sep=1.2pt, font=\scriptsize\ttfamily},
  tok0/.style={tok, fill=white},
  tok1/.style={tok, fill=orange!35, draw=orange!70!black},
  rowlab/.style={anchor=west, font=\footnotesize\bfseries}]
  \newcommand{\tokrow}[3]{%
    \node[rowlab] at (0,#1+0.45) {#2};
    \begin{scope}[start chain=going right, node distance=0.6pt]
      \node[on chain, minimum width=0pt, inner sep=0pt] at (0,#1) {};
      \foreach \t/\s in {#3} { \node[tok\s, on chain] {\t}; }
    \end{scope}}
  \tokrow{4.5}{E2, T-nf ($H_3$, word $xyxy^{-1}y$)}
    {<bos>/0, x0/0, x1/0, x0/0, X1/0, x1/0, <sep>/0, 2/1, {,}/1, 1/1, {,}/1, 1/1, <eos>/1}
  \tokrow{3.0}{E2, T-eq ($H_3$, $u=xy$, $v=yx$)}
    {<bos>/0, x0/0, x1/0, <sep>/0, x1/0, x0/0, <sep>/0, no/1, <eos>/1}
  \tokrow{1.5}{E1 macro corpus}
    {<bos>/0, p3/1, p2/1, p4/1, p1/1, p4/1, p4/1, p0/1, p1/1, \dots/1, p7/1, <eos>/1}
  \tokrow{0}{Chain source (a level-3 statement, 29 primitives)}
    {<bos>/0, L3/0, p4/1, p2/1, p2/1, p4/1, p0/1, p1/1, p7/1, \dots/1, p7/1, <eos>/1}
\end{tikzpicture}

\smallskip
(b) Sequences and the tokens that carry the loss
\end{minipage}
\caption{Model and data format.
(a)~The default $128\times4$ pre-LN decoder-only transformer ($0.8$M
parameters), with residual connections.
(b)~Each task as one token sequence. White tokens are input; orange tokens
are predicted and enter the loss and the evaluation. The T-nf target
$2,1,1$ gives the entries $(x,z,y)$ of the matrix in $H_3$; the T-eq pair is
a hard negative ($xy\ne yx$ in $H_3$, with equal abelianizations).}
\label{fig:arch}
\end{figure}

Except for the LSTM baseline, we train decoder-only transformers from
scratch with layer normalization before each sublayer (pre-LN)
(\cref{fig:arch}a; details in \cref{app:model}). The default model has hidden width
$\dm=128$ and 4 layers ($0.8$M parameters), written $128\times4$; the
capacity check uses width $256$, 6 layers and 8 attention heads ($4.8$M
parameters), written $256\times6$; the scale check uses $512\times8$ (8 heads,
$25$M parameters) and $768\times12$ (12 heads, $85$M parameters). (We set model and implementation
quantities, such as the width $\dm$, the number of heads $\nh$ and the run
seed $\rs$, in sans-serif to keep them apart from the growth degree $d$, the
Hirsch length $h$ and other mathematical symbols.) A \emph{configuration} is
a choice of task, group or source, $L$ and $N$. Unless stated otherwise, we
train three models per configuration with different random seeds (two for
E1, the chain source and the protocol calibration). We group the runs into thirteen batches, called \emph{packages} 1--13 (\cref{app:runs}). Training uses AdamW with learning rate $\eta$ ($10^{-3}$ unless stated
otherwise), 200 warmup steps, cosine decay and batch size 128 (\cref{app:training}); the loss is the
next-token cross-entropy on the answer tokens (E2), on all tokens (E1), or on all tokens after the level token (chain source),
as marked in \cref{fig:arch}b. Exact match is computed with teacher forcing,
which coincides with exact match under greedy decoding (\cref{app:metrics}).

\Cref{fig:arch}b shows how each task is written as a single token
sequence. Causal attention lets position $i$ see only the tokens
$t_1,\dots,t_i$, so the output at position $i$ is a probability distribution
for the next token $t_{i+1}$. In T-nf the input is the word (\texttt{x0},
\texttt{X0} for a generator and its inverse) and the target is the normal
form; in T-eq the target is a single token. In E1 every token is predicted,
since the corpus itself is the object to be modeled; in the chain source a
leading token gives the level of the statement and is not predicted.

We use two training protocols.
\begin{itemize}
  \item \emph{Early-stopping protocol} (packages 1--2): 100 epochs, clipped to between
  $S_{\min}$ and $S_{\max}$ steps (typically $5$k and $20$k;
  \cref{app:optim}), with early stopping on validation exact match.
  \item \emph{Fixed-step protocol} (package 3 onwards): a fixed number of steps
  (20k or 40k) for every $N$, with no early stopping.
\end{itemize}
For both protocols, we report results for the checkpoint with the highest
validation exact match for word problems or the lowest validation negative
log-likelihood (NLL) for E1 and the chain source. \Cref{sec:protocol} shows
that the early-stopping protocol overestimates $\Nstar$ when $\Nstar$ is large. For a final sweep we recommend the fixed-step protocol with $\eta\in\{10^{-3},3\times10^{-3}\}$ and at least five seeds. Two controls use the fixed-step protocol at $\eta=10^{-3}$
for 20k steps: a \emph{recurrent baseline} (a 2-layer long short-term memory (LSTM) network with the same
tokenization and loss; \cref{app:model}; results in \cref{sec:controls}) and a \emph{scratchpad} variant of
T-nf, which, before the answer, outputs the normal forms of the prefixes of
length $\lfloor j|w|/4\rfloor$ ($j=1,2,3$, where $|w|$ is the length of the
input word $w$), separated by a marker (results in \cref{app:scaffoldsupp}). In every experiment the trained
network alone produces the answer, by predicting one token at a time; the
group-theoretic code of \cref{app:generators} is used only to generate the
targets and to grade the outputs.

\section{Compressibility at fixed entropy}
\label{sec:e1results}

At fixed entropy, models need fewer training examples to learn a source
that reuses parts. The advantage is greatest at small $N$ and increases
with depth and with the gap in description length. Most of the advantage
disappears when only the lowest level shares parts.

We train on hierarchical sources and their entropy-matched flat controls for
$(D,K_{\mathrm{top}})\in\{(2,16),(2,256),(3,256),(3,1024)\}$, three Zipf
exponents, and two depth-4 source pairs (560 models, fixed-step protocol, 2 seeds,
$N=2^8$--$2^{17}$). Since the flat control differs from the hierarchical
source only in having no shared parts (\cref{sec:e1}), any difference
between the two is due to the reuse of parts, either
through the shorter description or through the local statistics that reuse
creates (see below).
\Cref{tab:e1,fig:e1} show the excess loss (\cref{sec:measures}) as a
function of $N$.

\begin{table}[!htbp]
\centering
\small
\begin{tabular}{lcccccc}
\toprule
$(D,K_{\mathrm{top}})$ & desc.\ bits & $N{=}2^8$ & $N{=}2^{10}$ & $N{=}2^{11}$ & $N{=}2^{12}$ & $N_{2}$ \\
\midrule
$(2,16)$ & 336 / 432 & 51.0 / 51.9 & 23.4 / 25.0 & 1.2 / 1.2 & 0.2 / 0.2 & 1.8k / 1.8k \\
$(2,256)$ & 3216 / 6912 & 67.7 / 123 & 30.3 / 35.9 & 10.5 / 12.2 & 1.4 / 1.4 & 3.6k / 3.6k \\
$(3,256)$ & 3408 / 20736 & 68.6 / 342 & 27.5 / 44.4 & 5.2 / 5.6 & 1.3 / 2.6 & 3.3k / 5.2k \\
$(3,1024)$ & 12624 / 82944 & 85.8 / 648 & 40.7 / 215 & 9.2 / 53.8 & 3.0 / 12.2 & 6.0k / 11.5k \\
\bottomrule
\end{tabular}
\caption{E1: hierarchical / flat. Description length of the source, excess
loss (bits per sample, median of 2 seeds) and $N_2$, the training-set size at
which the excess falls to 2 bits per sample. $K=16$, $m=3$, $k=8$, Zipf
exponent 1.}
\label{tab:e1}
\end{table}

\begin{figure}[!htbp]
\centering
\includegraphics[width=0.8\linewidth]{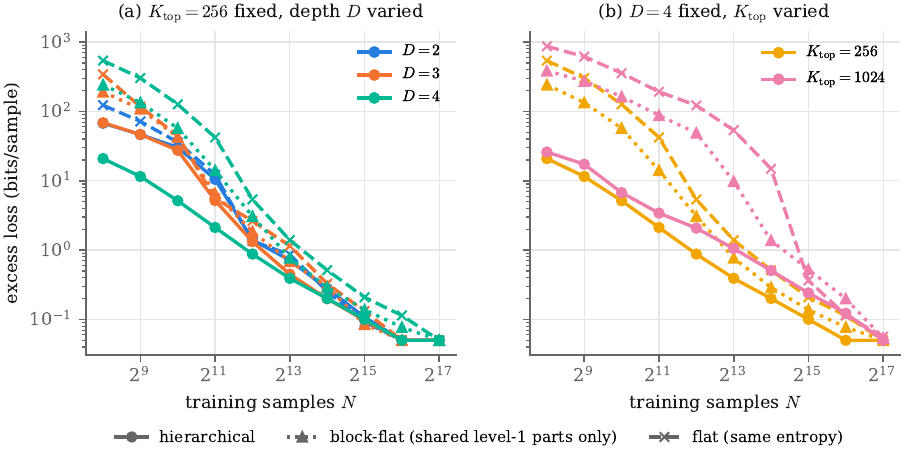}
\caption{E1 learning curves: excess loss above the exact entropy for
hierarchical (solid), block-flat (dotted; package~9, $D=3,4$, same level-1
macros as the hierarchical source) and entropy-matched flat (dashed) sources
(best-NLL checkpoint, median of 2 seeds; values below $0.05$ bits are drawn
at $0.05$). (a)~At fixed $K_{\mathrm{top}}=256$ the gap grows with the depth
$D$. (b)~At fixed $D=4$ it grows with the number of top-level macros
$K_{\mathrm{top}}$. In both cases it closes once both sources are learned. The block-flat curves lie mostly between the two.}
\label{fig:e1}
\end{figure}

\paragraph{The size of the effect.}
The advantage of the hierarchical source grows with the ratio of
description lengths. At $N=2^8$ the excess loss is lower by
factors of $1.0$, $1.8$, $5.0$ and $7.6$ for description-length ratios of
$1.3$, $2.1$, $6.1$ and $6.6$. At depth $4$ ($K_{\mathrm{top}}=1024$,
description-length ratio $19$) the factor reaches $34$ ($26$ versus
$870$ bits), and $N_2$ drops from $23.8$k to $4.3$k.

\paragraph{Learning curves approach the same entropy.}
Both sources converge to the entropy (\cref{fig:e1}), but the flat source
starts higher and, although it falls faster, needs more samples to get there.
In terms of a learning curve $\mathrm{excess}(N)\approx A N^{-\alpha}$, the
hierarchical advantage lies in the prefactor $A$ rather than in the exponent
$\alpha$; the fitted exponents are even slightly smaller for the
hierarchical source (\cref{app:e1supp}).
A more concentrated frequency law over top symbols widens the gap at intermediate $N$; a flatter one leaves it large at $N=2^8$ but narrows it in $N_2$ (\cref{app:e1supp}).

\paragraph{Codeword frequencies.}
The quanta model \citep{michaud2023quantization} (control (b) of
\cref{sec:e1}) predicts data-scaling exponents from the frequency law of
the top symbols alone, which is identical for the two sources, so it
predicts no difference.
The advantage of the hierarchical source therefore reflects a property the
frequency law does not capture, such as the construction of its codewords from a
small set of reused parts. A comparison with the correlation- and entropy-based theory of
\citet{cagnetta2026deriving} remains open (\cref{app:e1supp}).

\paragraph{Reuse versus local statistics.}
Because there are few distinct parts, the same short substrings recur, which
makes the next token easier to predict from the previous ones: for
$(D,K_{\mathrm{top}})=(3,1024)$ the conditional entropy of a token given the
previous two is $1.25$ bits for the hierarchical source and $2.77$ bits for
the flat one. Part of the hierarchical advantage may therefore come from
local regularities that an $n$-gram model could exploit without identifying
the library. To separate the two, a third, \emph{block-flat} source (\cref{fig:e1codes}b) shares
the level-1 macros of the hierarchical one but makes each top codeword a
random string of level-1 macros. Its local statistics are close to those of the hierarchical source
($1.63$ bits), while its description is three times longer. The block-flat
control falls between the hierarchical and the flat source in every
configuration at $N=2^8$ and in $N_2$ (with other generator seeds it is
occasionally slightly worse than the flat source at intermediate $N$), and on a log scale it is mostly closer to the flat one. For
$(4,1024)$, $N_2$ is $4.3$k, $14.4$k and $23.8$k samples for the
hierarchical, block-flat and flat sources, and at depth $D=4$ the block-flat source has
$12$--$15$ times the excess loss of the hierarchical one at $N=2^8$. Sharing
the level-1 macros thus closes only part of the gap. Since the block-flat source keeps part of the difference
in local statistics, the remaining gap mixes deeper reuse with that
residual, although the size of this gap at $D=4$ points to reuse above level~1. Full
numbers and the robustness to the choice of library are in \cref{app:e1supp}.

\paragraph{Dependence on description length.}
Across all 28 hierarchical and flat sources, the data needed to learn a source with a description
of $B$ bits grow as $N_2\propto B^{0.35}$. We also
integrate the learning curve, $C=\int_0^{2^{17}}\mathrm{excess}(N)\,dN$
(trapezoidal rule on the grid of $N$, with the excess at $N=2^8$ extended down to $N=0$), which
approximates the \emph{prequential} excess code length, that is, the extra
bits paid when the samples are encoded one after another, each with a model
trained on the samples before it. For an ideal Bayesian learner this total is about $B$,
the cost of learning the library once, so $C/B$ measures how far the
transformer is from that ideal. For the transformer $C\propto B^{0.48}$, so
$C/B$ falls with $B$: it is about $90$--$230$ for the smallest sources
($B\le432$ bits) and about $5$--$17$ for the largest ($B>5\times10^4$ bits).
The transformer thus has a large overhead relative to the ideal, but its total cost grows more slowly than the description length.

\paragraph{Interpretation.}
One possible explanation for the small-$N$ advantage is that each
observed codeword carries information about parts that recur in unseen
codewords. With enough observations to learn individual codewords, both
sources approach their common entropy.

\section{What makes a word problem hard}
\label{sec:groups}
\label{sec:results}

The number of distinct answers poorly predicts how many examples a
model needs to solve a word problem. Among the nilpotent groups we
compare, sample complexity increases with nilpotency class. Within each
group with multiple layers, the model learns the coordinate of highest
commutator weight last.

\begin{figure}[!htbp]
\centering
\includegraphics[width=0.72\linewidth]{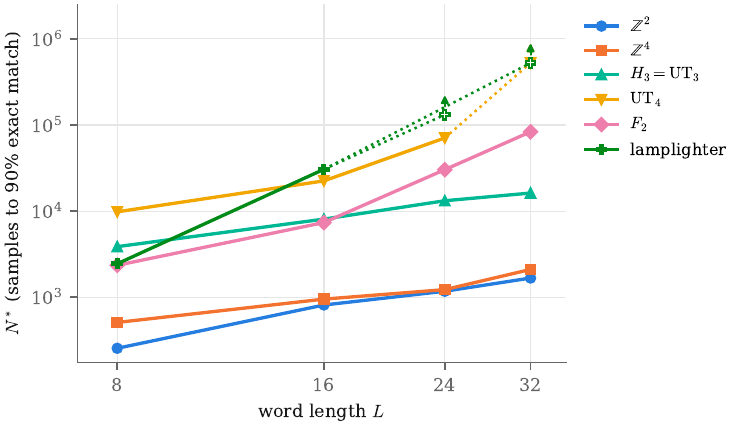}
\caption{Sample complexity $\Nstar$ (training samples needed for $90\%$
exact match on T-nf) versus word length $L$, fixed-step protocol (20k steps, $\eta=10^{-3}$, median over seeds). The abelian groups lie lowest; $H_3$ and $\UT_4$ are ordered by nilpotency class; for long words,
$\UT_4$ and the lamplighter grow fastest, followed by $F_2$. Open markers with arrows are lower bounds
(not reached within the largest sample size): the lamplighter at $L=24$
($84\%$ at $2^{17}$) and $L=32$ ($80\%$ at $2^{19}$), and $\UT_4$ at $L=32$
($90\%$ is just missed at $2^{19}$). These values, including the bounds, hold for 20k training
steps: with 40k steps (\cref{tab:protocol}) $\UT_4$ at $L=24$ needs $46$k
samples instead of $71$k and the lamplighter at $L=24$ needs $90$k, so the
long-$L$ values are partly limited by the number of updates. The $\Z^2$
point at $L=8$ is at the grid floor ($N=2^8$).}
\label{fig:nstar}
\end{figure}

We measure $\Nstar(L)$, the number of training examples needed for $90\%$
exact match on T-nf for test words of length exactly $L$
(\cref{sec:measures}), for ten groups, seven lengths
$L\in\{4,6,8,12,16,24,32\}$ and three seeds (2100 models, \cref{tab:p1}), and
repeat the experiments for selected groups under the
fixed-step protocol, calibrated in \cref{sec:protocol} (\cref{fig:nstar}). Unless otherwise stated, values of $\Nstar$ refer to our
default model ($128\times4$, $0.8$M parameters) and training budget
(\cref{sec:measures,sec:protocol}); for long words they depend on this budget
(\cref{fig:nstar}). The counting predictions of
\cref{sec:theory} serve as null hypotheses. They predict growth at least like
$L^{d/2}$ if the model must see each likely answer (\hyp{H2a},
\cref{prop:covlb}), like $L^{h/2}$ if the Hirsch length matters (\hyp{H2c}), and
like $L^{c/2}$ if the model covers each coordinate separately (\hyp{H2b}). Because
these exponents are asymptotic, and \cref{prop:covlb} is only a lower bound,
we also compare with coverage baselines estimated by sampling from our
training and test distributions (\cref{tab:coverage}).

\begin{table}[!htbp]
\centering
\small
\begin{tabular}{lccccccccc}
\toprule
Group & $d$ & $h$ & $c$ & $L{=}4$ & $L{=}8$ & $L{=}16$ & $L{=}32$ & $\kappa$ & $c/2$ \\
\midrule
$\Z^2$ & 2 & 2 & 1 & $\le256$ & 413 & 820 & 1548 & 1.01 & 0.5 \\
$\Z^3$ & 3 & 3 & 1 & 334 & 514 & 977 & 1705 & 0.81 & 0.5 \\
$\Z^4$ & 4 & 4 & 1 & 637 & 713 & 985 & 1843 & 0.53 & 0.5 \\
$\Z^6$ & 6 & 6 & 1 & 1251 & 1009 & 1341 & 1995 & 0.29 & 0.5 \\
$H_3$ & 4 & 3 & 2 & 819 & 3726 & 6612 & 15049 & 1.31 & 1 \\
$\UT_4$ & 10 & 6 & 3 & 2294 & 9173 & 20928 & $>2^{17}$ & $1.87^{\ast}$ & 1.5 \\
$\UT_5$ & 20 & 10 & 4 & 3561 & 21209 & $>2^{17}$ & $>2^{17}$ & $2.34^{\ast}$ & 2 \\
$F_2$ & exp & & & 377 & 3430 & 11245 & 85764 & 2.38 & \\
$BS(1,2)$ & exp & & & 1000 & 16155 & $>2^{17}$ & $>2^{17}$ & $3.40^{\ast}$ & \\
$\Z_2\wr\Z$ & exp & & & 321 & 3330 & 35089 & $>2^{17}$ & $3.32^{\ast}$ & \\
\bottomrule
\end{tabular}
\caption{$\Nstar(L)$ (90\% fixed-length exact match; early-stopping protocol, package~1;
seed-mean curve, 3 seeds). $\kappa$ is the least-squares slope of $\log\Nstar$ versus $\log L$
over all seven lengths, excluding lengths at the grid floor ($\Nstar\le256$;
for $\Z^2$, $L=4,6$); columns $L{=}6,12,24$ are omitted from the table.
$^\ast$Fit restricted to uncensored lengths.}
\label{tab:p1}
\end{table}

\paragraph{Joint coverage and the abelian groups.}
Under \hyp{H2a} the data needed would grow at least like $L^{d/2}$
(\cref{prop:covlb}), and the finite-length joint-coverage baseline needs
$232$k samples for $\Z^6$ against $511$ for $\Z^2$ at $L=8$
(\cref{tab:coverage}). Instead,
at $L=32$ the four abelian groups need almost the same $\Nstar$
($1.5$k--$2.0$k), and the fitted exponent decreases with $d$. The
abelian data are described by an additive model,
\begin{equation}
\Nstar(L)\approx a_d+b\,L^{\gamma},\qquad
b\approx22,\quad\gamma\approx1.2,
\label{eq:additive}
\end{equation}
in which only the constant depends on the group and which fits as well as
four independent power laws (details in \cref{app:groupsupp}). The growth with $L$ is thus consistent with a common rate for all $d$, and the group-specific part is a fixed cost that
grows somewhat faster than the number of generators, plausibly the cost of
learning one counter per coordinate. A single power law fitted to data that follow
\eqref{eq:additive} gives a smaller exponent when the constant is larger,
which explains why $\kappa$ falls with $d$. 

\paragraph{Ordering by nilpotency class.}
$\Z^4$ and $H_3$ have the same growth degree ($d=4$), but $H_3$ needs
$5$ to $9$ times as much data at $L=8$--$32$. Along $H_3$, $\UT_4$, $\UT_5$
(class $2,3,4$) the data needed grow steeply. For the default model, results at $L\ge8$ are consistent with
$\UT_5>\UT_4>H_3>\Z^d$ under both protocols. Some of the longest-length
comparisons are censored. The larger model also gives $\UT_5>\UT_4$ where
both thresholds can be compared (\cref{app:capacity}), and the LSTM gives
$\Z^d<H_3<\UT_4$ in the comparisons in \cref{sec:controls}. With $25$M and $85$M
parameters, $\Z^6<H_3<\UT_4<\UT_5$ holds at $L=8$ and $16$ in every seed
(\cref{app:scale}). At $L=4$ the order of $\Z^6$ and $H_3$ is reversed: $\Z^6$ needs
$1.25$k samples and $H_3$ only $0.82$k. The Hirsch
length predicts the wrong order for $\Z^4$ and $H_3$ ($h=4$ versus $3$).
The data do not support the literal exponents of \hyp{H2b} ($\kappa=c/2$):
over $L\ge8$, $\Z^2$ and $H_3$ have nearly the same exponent ($1.01$ and $1.05$
with early stopping; $1.04$ and $1.03$ with fixed steps, \cref{tab:lstm},
where the $\Z^2$ value is fitted over $L=16$--$32$),
so at class $\le2$ the class acts through the prefactor. The ordering by class nevertheless holds across both protocols and fit ranges.

\begin{figure}[!htbp]
\centering
\includegraphics[width=\linewidth]{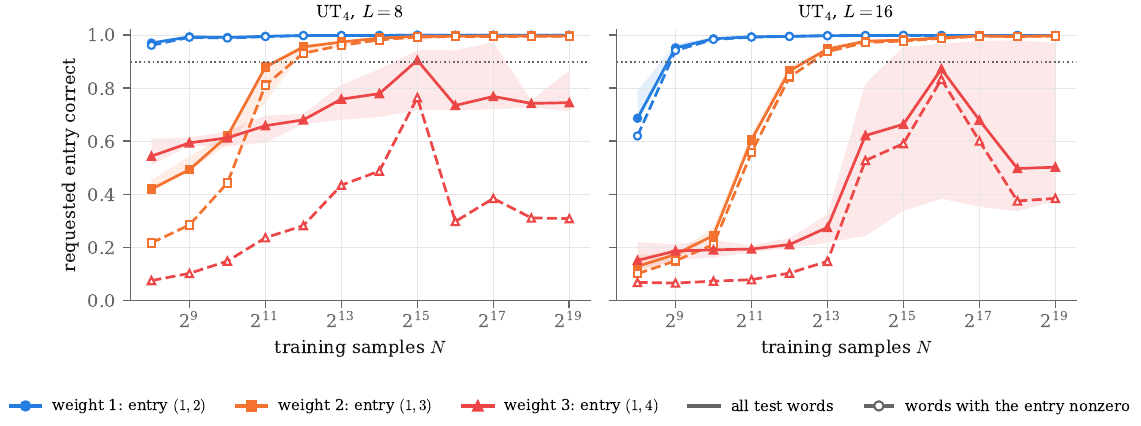}
\caption{$\UT_4$ models whose whole output is one entry of the matrix
(weight-1 and weight-2 entries: package~9, median of 3 seeds; weight-3
corner: packages~8 and~10, median of 6 seeds; bands span the seeds for the
all-word curves; fixed-step protocol, 20k steps). Solid: exact match on all test
words of length exactly $L$. Dashed, open markers: only words whose
requested entry is nonzero. The weight-2 entry needs about ten times as much
data as the weight-1 entry to reach $90\%$ (dotted line). The weight-3
corner crosses $90\%$ only at $L=8$, at a still larger $N$, and its curve is
not monotone in $N$; on nonzero words it does not reach $90\%$ at either
length by $2^{19}$.}
\label{fig:coord}
\end{figure}

This ordering does not isolate the class as a cause, because along
$H_3$, $\UT_4$, $\UT_5$ the class rises together with the number of generators
($2,3,4$), the number of output coordinates ($3,6,10$) and the spread of the
coordinate values. Two comparisons control for some of these factors. First,
$\Z^6$ has more generators and more output coordinates than $H_3$ ($6$ of
each, versus $2$ and $3$). At $L\ge8$, however, $H_3$ requires several times
as many examples as $\Z^6$. Generator and coordinate counts alone therefore
cannot explain the gap. Second, within one group the
amount of data needed rises steeply with the weight of the coordinate even
when the input and the output format are the same. We
trained $\UT_4$ models whose whole output is a single integer, one entry of
the matrix (fixed-step protocol; the weight-1 and weight-2 entries in package~9,
3 seeds; the weight-3 corner in packages~8 and~10, 6 seeds). Measured by exact match on
words of length exactly $L$, the weight-1 entry $(1,2)$ needs at most $256$ and
$446$ samples at $L=8$ and $16$, and the weight-2 entry $(1,3)$ needs $2.5$k
and $5.5$k, about ten times as many examples. The weight-3 corner entry $(1,4)$ is not learned reliably: at $L=8$ the median
of 6 seeds first crosses $90\%$ at $31.7$k samples but falls below it again at
larger $N$, and at $L=16$ it stays below $90\%$ (at most $87\%$) up to
$2^{19}$ (\cref{fig:coord}; see also the top-only row of \cref{tab:scaffold}). The
value distributions do not explain this ordering: at $L=8$ the hardest
entry has the smallest spread (details, including words with a nonzero
entry, in \cref{app:groupsupp}). Within $\UT_4$,
the commutator weight of the requested entry therefore orders the cost. The class of the group may thus act through the weight of its top coordinate, although the comparison across groups still varies several
things at once.

\paragraph{Finite-length coverage baselines.}
We estimate both coverage curves at the lengths used in the experiments.
Training lengths are uniform in $\{1,\dots,L\}$, and test words have
length exactly $L$. \Cref{tab:coverage,fig:coverage} summarize the estimates
from three seeds (\cref{app:auxiliary}). A \emph{joint-coverage} learner
(\hyp{H2a}) answers a fixed-length test word correctly only if the same normal
form occurred among its training targets. A \emph{coordinate-wise} learner
(\hyp{H2b}) answers correctly if every coordinate of the answer occurred with
that value somewhere in training. For $\Z^d$, $H_3$ and $\UT_n$ we make three observations. First, the measured $\Nstar$ lies between the two baselines wherever all
three thresholds are observed. Only $\Z^2$ comes
close to joint coverage. Joint coverage requires about $2\times10^3$ times as many
samples as the transformer for $\Z^6$ at $L=16$ and about ten times as
many for $H_3$ at $L=32$. The transformers thus generalize to unseen answers.
Second, joint coverage orders the groups by growth degree and puts $\Z^6$
far above $H_3$, the opposite of what we measure. Third, coordinate-wise
coverage does order the groups by class, but it needs far fewer samples than
the transformers, and the gap grows with class: the measured $\Nstar$ is
$4$--$10$ times the coordinate-wise value for the abelian groups and $59$
times for $\UT_5$ at $L=8$. Counting
answers, jointly or coordinate by coordinate, therefore does not explain the
cost of the class. The cost appears to lie in computing the high-weight coordinates rather than in observing their values (\cref{sec:scaffold}).

For the groups of exponential growth, joint coverage misses in both
directions. $F_2$ needs far fewer samples than joint coverage
($3.4$k against $146$k at $L=8$). For $BS(1,2)$ and the lamplighter group the
transformer needs more data than joint coverage: by a factor of
about $2$--$4$ in the three cells at $L=8$ and $16$ where both thresholds are
reached, and by at least about $3.7$ for $BS(1,2)$ at $L=16$, where the
transformer does not reach $90\%$ within $2^{17}$ samples. Their answers are concentrated on few values, so
a learner that could identify the endpoint would only have to memorize them,
whereas the transformer has difficulty computing the endpoint (a dyadic
rational, or a set of lit lamps). An LSTM, which tracks such a state
directly, needs fewer samples than joint coverage for the lamplighter at
$L=16$ (\cref{sec:controls}). The number of possible answers therefore predicts difficulty poorly throughout our panel.

\begin{table}[!htbp]
\centering\footnotesize
\setlength{\tabcolsep}{3.5pt}
\begin{tabular}{l rrr rrr rrr}
\toprule
& \multicolumn{3}{c}{$L=8$} & \multicolumn{3}{c}{$L=16$} & \multicolumn{3}{c}{$L=32$}\\
\cmidrule(lr){2-4}\cmidrule(lr){5-7}\cmidrule(lr){8-10}
Group & meas. & coord. & joint & meas. & coord. & joint & meas. & coord. & joint\\
\midrule
$\Z^2$ & 413 & 102 & 511 & 820 & 111 & 956 & 1.5k & 205 & 2.6k\\
$\Z^3$ & 514 & 108 & 3.2k & 977 & 194 & 10k & 1.7k & 178 & 32k\\
$\Z^4$ & 713 & 154 & 16k & 985 & 116 & 78k & 1.8k & 323 & 357k\\
$\Z^6$ & 1.0k & 140 & 232k & 1.3k & 251 & 2.6M & 2.0k & 374 & $>$(0.83)\\
$H_3$ & 3.7k & 202 & 8.1k & 6.6k & 360 & 38k & 15k & 591 & 157k\\
$\UT_4$ & 9.2k & 272 & 551k & 21k & 699 & $>$(0.81) & $>$ & 1.6k & $>$(0.41)\\
$\UT_5$ & 21k & 362 & 5.1M & $>$ & 1.2k & $>$(0.43) & $>$ & 2.9k & $>$(0.03)\\
$F_2$ & 3.4k & -- & 146k & 11k & -- & $>$(0.79) & 86k & -- & $>$(0.17)\\
$BS(1,2)$ & 16k & -- & 4.5k & $>$ & -- & 35k & $>$ & -- & 461k\\
$\Z_2\wr\Z$ & 3.3k & -- & 1.5k & 35k & -- & 11k & $>$ & -- & 155k\\
\bottomrule
\end{tabular}
\caption{Measured $\Nstar$ (\cref{tab:p1}) against two coverage baselines
computed for the same training distribution (word lengths uniform in
$\{1,\dots,L\}$; test words of length exactly $L$; baselines are medians of 3
seeds). meas.: measured, from \cref{tab:p1}. coord.: every coordinate value of the answer seen in training
(\hyp{H2b}). joint: the whole answer seen in training (\hyp{H2a}). ``$>$'' means not
reached within $2^{17}$ samples (measured) or $2^{23}$ training words
(baselines, coverage at $2^{23}$ in parentheses). Coordinate-wise coverage is defined only for $\Z^d$, $H_3$ and
$\UT_n$. Both baselines assume that the learner identifies the endpoint of
the word and only lacks its answer, so they are not lower bounds for
learners that cannot compute the endpoint, as the last two groups show.}
\label{tab:coverage}
\end{table}

\paragraph{Per-coordinate accuracy.}
The measured per-coordinate accuracy (T-nf panel, package~1, seed mean)
decreases with commutator weight. At
$L=32$ and $N=2^{14}$, for $\UT_5$ it is about $0.99$ at weight~1,
$0.86$--$0.92$ at weight~2, $0.52$--$0.68$ at weight~3 and $0.41$ at
weight~4; for $\UT_4$, $0.995$, $0.90$--$0.91$ and $0.62$; for $H_3$ only the
central coordinate falls below $0.99$. A weight-$k$ coordinate is a polynomial of degree $k$ in the input
\eqref{eq:iterated}, of typical size $L^{k/2}$ (\cref{sec:growth}), and the
observed difficulty increases with this degree.

\paragraph{Capacity and exponential growth.}
$BS(1,2)$ and the lamplighter group are among the hardest groups in the
small-model panel. For the lamplighter group this is partly a matter of capacity and of matching the algorithm to the
architecture: with a larger model ($256\times6$) the lamplighter group,
whose word problem has a simple state (a cursor and a finite set of lit
lamps), becomes the easiest of $\UT_4$, $\UT_5$, $BS(1,2)$ and
$\Z_2\wr\Z$ (\cref{app:capacity}). For $BS(1,2)$, in contrast, the larger
model needs more samples at $L=12$ and $16$ and still does not reach $90\%$
at $L\ge24$ (\cref{tab:cap}). The apparent advantage of $F_2$ over
$BS(1,2)$ in the panel disappears in T-eq, whose answer is one token
(\cref{sec:teq}). The long normal forms of $F_2$ are a likely reason, but
T-eq does not isolate output length (\cref{sec:e2}).

\subsection{Architecture control}
\label{sec:controls}

A two-layer LSTM (\cref{tab:lstm} in \cref{app:groupsupp}) keeps the ordering by
nilpotency class ($\Z^d<H_3<\UT_4$), so this ordering is not specific to attention. The LSTM is less sample-efficient than the transformer on the
abelian and nilpotent groups (except $H_3$ at $L=8$, where the two are nearly equal), and its $\Nstar$ grows faster with $L$
($\kappa\approx1.3$--$1.5$ versus $1.0$). On the lamplighter the order reverses at every length, and on $F_2$ at
$L=8$ and $32$ but not at $L=16$. At $L=32$ the LSTM needs $30.2$k samples on
$F_2$ against $83.3$k for the fixed-step transformer, and at $L=16$ it needs $5.0$k on
the lamplighter (below joint coverage, $11$k) against $30.6$k. Both word
problems are naturally solved by a left-to-right scan with a small state (a
stack for free reduction, a lamp configuration and a cursor), which a
recurrent network implements directly. Since the lamplighter is in $\mathrm{TC}^0$
(\cref{app:circuits}), the reversal more plausibly reflects the fit between the natural
sequential algorithm and the architecture than the circuit class of the problem.

\paragraph{Interpretation.}
The counting picture treats the answers as unrelated labels, so that the
data needed scale with their number, whereas the transformer generalizes to
answers it has never seen (\cref{tab:coverage}). One possibility is that its cost is set by the degree of
the polynomial that defines the hardest coordinate \eqref{eq:iterated},
which equals the nilpotency class for the unitriangular groups studied here (subject to the
confounds noted above). For example, at every length in \cref{tab:coverage},
$H_3$ has far fewer distinct answers than $\Z^6$ but requires several
times as many training examples. If this carries over to mathematics, the polynomial-versus-exponential growth of a library, emphasized by \citet{aksenov2026compression}, may matter less for learning than the nesting depth of its non-commuting constructions.

\section{Supervising the lower layers}
\label{sec:scaffold}

For $\UT_4$, a transformer learns the top coordinate reliably and from fewer examples when it is also trained to predict the lower layers. The benefit persists when the top coordinate is generated first, so it does not depend on the model reading the lower layers back during generation.

\begin{figure}[!htbp]
\centering
\begin{tikzpicture}[
  base/.style={minimum height=0.45cm, minimum width=0.48cm, inner sep=1pt, font=\scriptsize},
  inp/.style={base, draw=gray!60},
  outp/.style={base, draw=black, line width=0.9pt},
  w1/.style={base, fill=blue!20}, w2/.style={base, fill=orange!30}, w3/.style={base, fill=red!35},
  sepc/.style={base, fill=white}]
\node[anchor=west, font=\footnotesize] at (0,-0.00) {nf};
\node[anchor=west, font=\scriptsize, text=gray!70!black] at (1.75,-0.00) {full normal form};
\node[inp, minimum width=0.7cm] at (5.60,-0.00) {$w$};
\node[inp, font=\tiny\ttfamily, minimum width=0.62cm] at (6.22,-0.00) {<sep>};
\draw[gray, densely dotted] (6.58,-0.30) -- (6.58,0.30);
\node[w1, outp] at (6.82,-0.00) {$-2$};
\node[w2, outp] at (7.34,-0.00) {$2$};
\node[w3, outp] at (7.86,-0.00) {$4$};
\node[w1, outp] at (8.38,-0.00) {$-1$};
\node[w2, outp] at (8.90,-0.00) {$-2$};
\node[w1, outp] at (9.42,-0.00) {$2$};
\node[anchor=west, font=\footnotesize] at (0,-0.62) {top};
\node[anchor=west, font=\scriptsize, text=gray!70!black] at (1.75,-0.62) {top coordinate only};
\node[inp, minimum width=0.7cm] at (5.60,-0.62) {$w$};
\node[inp, font=\tiny\ttfamily, minimum width=0.62cm] at (6.22,-0.62) {<sep>};
\draw[gray, densely dotted] (6.58,-0.92) -- (6.58,-0.32);
\node[w3, outp] at (6.82,-0.62) {$4$};
\node[anchor=west, font=\footnotesize] at (0,-1.24) {ab$\to$top};
\node[anchor=west, font=\scriptsize, text=gray!70!black] at (1.75,-1.24) {abelian layer, then top};
\node[inp, minimum width=0.7cm] at (5.60,-1.24) {$w$};
\node[inp, font=\tiny\ttfamily, minimum width=0.62cm] at (6.22,-1.24) {<sep>};
\draw[gray, densely dotted] (6.58,-1.54) -- (6.58,-0.94);
\node[w1, outp] at (6.82,-1.24) {$-2$};
\node[w1, outp] at (7.34,-1.24) {$-1$};
\node[w1, outp] at (7.86,-1.24) {$2$};
\node[sepc, outp] at (8.38,-1.24) {|};
\node[w3, outp] at (8.90,-1.24) {$4$};
\node[anchor=west, font=\footnotesize] at (0,-1.86) {byweight};
\node[anchor=west, font=\scriptsize, text=gray!70!black] at (1.75,-1.86) {all layers by weight};
\node[inp, minimum width=0.7cm] at (5.60,-1.86) {$w$};
\node[inp, font=\tiny\ttfamily, minimum width=0.62cm] at (6.22,-1.86) {<sep>};
\draw[gray, densely dotted] (6.58,-2.16) -- (6.58,-1.56);
\node[w1, outp] at (6.82,-1.86) {$-2$};
\node[w1, outp] at (7.34,-1.86) {$-1$};
\node[w1, outp] at (7.86,-1.86) {$2$};
\node[sepc, outp] at (8.38,-1.86) {|};
\node[w2, outp] at (8.90,-1.86) {$2$};
\node[w2, outp] at (9.42,-1.86) {$-2$};
\node[sepc, outp] at (9.94,-1.86) {|};
\node[w3, outp] at (10.46,-1.86) {$4$};
\node[anchor=west, font=\footnotesize] at (0,-2.48) {w2$\to$top};
\node[anchor=west, font=\scriptsize, text=gray!70!black] at (1.75,-2.48) {weight-2 layer, then top};
\node[inp, minimum width=0.7cm] at (5.60,-2.48) {$w$};
\node[inp, font=\tiny\ttfamily, minimum width=0.62cm] at (6.22,-2.48) {<sep>};
\draw[gray, densely dotted] (6.58,-2.78) -- (6.58,-2.18);
\node[w2, outp] at (6.82,-2.48) {$2$};
\node[w2, outp] at (7.34,-2.48) {$-2$};
\node[sepc, outp] at (7.86,-2.48) {|};
\node[w3, outp] at (8.38,-2.48) {$4$};
\node[anchor=west, font=\footnotesize] at (0,-3.10) {top+hint};
\node[anchor=west, font=\scriptsize, text=gray!70!black] at (1.75,-3.10) {abelian layer given};
\node[inp, minimum width=0.7cm] at (5.60,-3.10) {$w$};
\node[inp, font=\tiny\ttfamily, minimum width=0.62cm] at (6.22,-3.10) {<sep>};
\node[w1, inp] at (6.82,-3.10) {$-2$};
\node[w1, inp] at (7.34,-3.10) {$-1$};
\node[w1, inp] at (7.86,-3.10) {$2$};
\node[sepc, inp] at (8.38,-3.10) {|};
\draw[gray, densely dotted] (8.66,-3.40) -- (8.66,-2.80);
\node[w3, outp] at (8.90,-3.10) {$4$};
\node[anchor=west, font=\footnotesize] at (0,-3.72) {hint-all};
\node[anchor=west, font=\scriptsize, text=gray!70!black] at (1.75,-3.72) {all lower layers given};
\node[inp, minimum width=0.7cm] at (5.60,-3.72) {$w$};
\node[inp, font=\tiny\ttfamily, minimum width=0.62cm] at (6.22,-3.72) {<sep>};
\node[w1, inp] at (6.82,-3.72) {$-2$};
\node[w2, inp] at (7.34,-3.72) {$2$};
\node[w1, inp] at (7.86,-3.72) {$-1$};
\node[w2, inp] at (8.38,-3.72) {$-2$};
\node[w1, inp] at (8.90,-3.72) {$2$};
\node[sepc, inp] at (9.42,-3.72) {|};
\draw[gray, densely dotted] (9.70,-4.02) -- (9.70,-3.42);
\node[w3, outp] at (9.94,-3.72) {$4$};
\node[anchor=south, font=\scriptsize\bfseries] at (5.6,0.35) {input};
\node[anchor=south west, font=\scriptsize\bfseries] at (7.3,0.35) {extra input / output};
\end{tikzpicture}
\caption{The output variants of \cref{sec:scaffold}, for one $\UT_4$ word
$w=E_{34}E_{12}^{-1}E_{12}^{-1}E_{34}^{-1}E_{23}^{-1}E_{34}E_{34}$
(tokens \texttt{x2 X0 X0 X2 X1 x2 x2}), whose entries are
$m_{12}=-2$, $m_{13}=2$, $m_{14}=4$, $m_{23}=-1$, $m_{24}=-2$,
$m_{34}=2$. Colors give the commutator weight as in \cref{fig:layers}
(blue 1, orange 2, red 3). Thin boxes are input, thick boxes are outputs
that the model is trained to produce; \texttt{|} separates layers, and the
commas between integers are omitted. The input word is the same in every
row, and only what the model must output or is given changes. The top
coordinate ($4$) is evaluated in every variant.}
\label{fig:variants}
\end{figure}
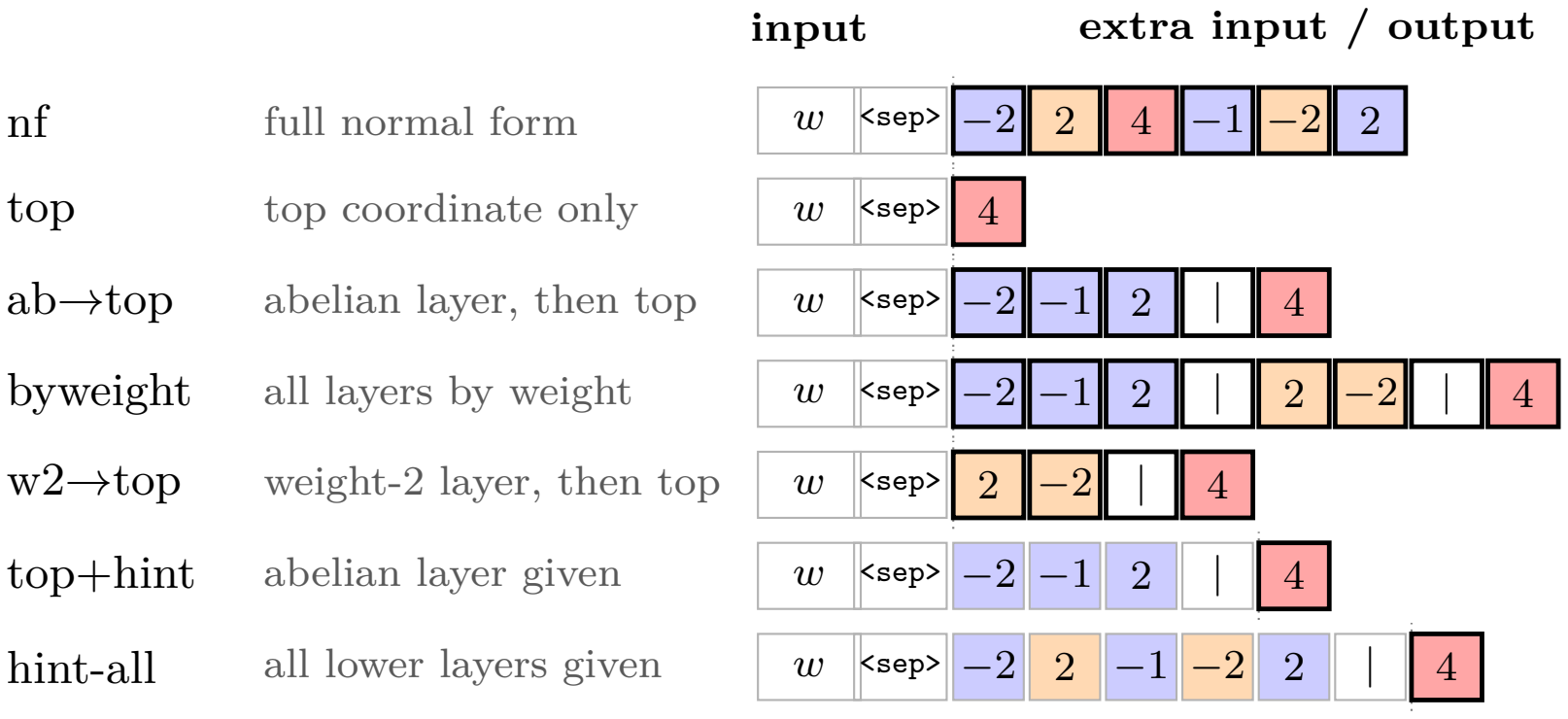

\begin{figure}[!htbp]
\centering
\includegraphics[width=\linewidth]{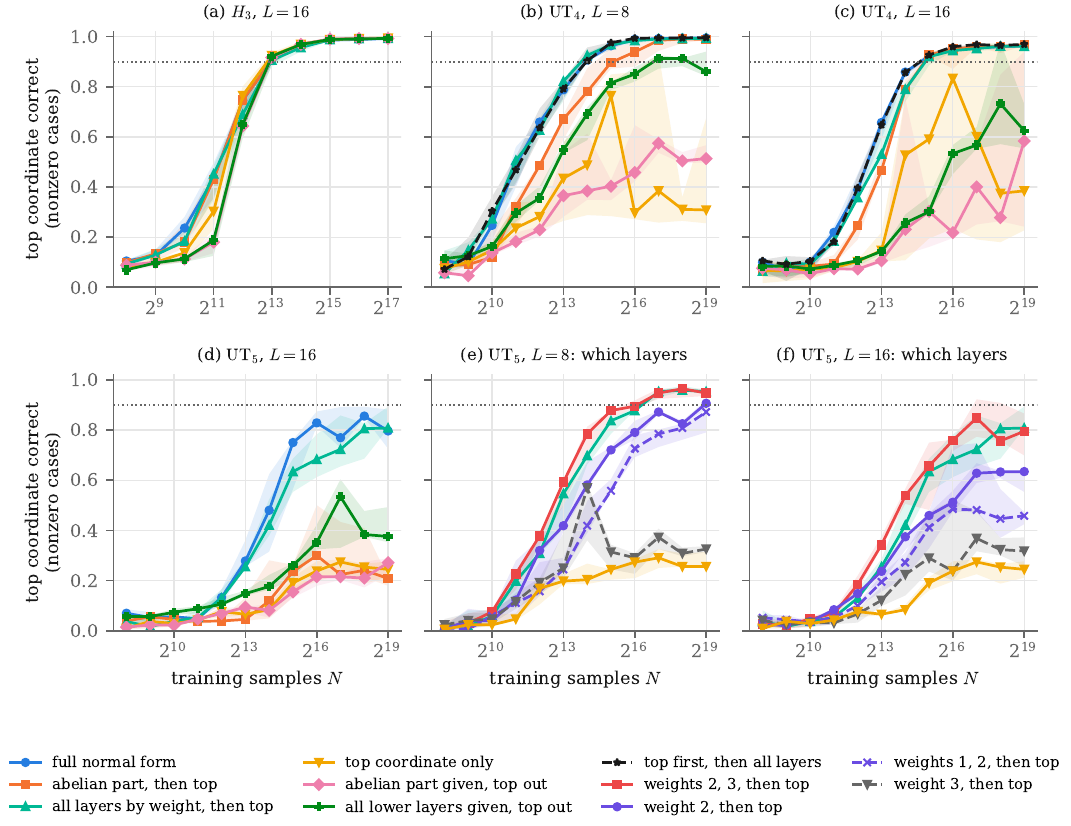}
\caption{Accuracy of the top coordinate under greedy generation, on test
words whose top coordinate is nonzero (median of 3 seeds, 6 for the
top-only variant in (b,~c); bands span the seeds; fixed-step protocol, 20k steps). (a)~For $H_3$ every variant is learned at
the same $N$. (b,~c)~For $\UT_4$ the variants that output the weight-2
layer reach $90\%$ (dotted line) at $2^{14}$--$2^{15}$ samples. Outputting
only the top coordinate gives curves that are not monotone in $N$ and vary
widely between seeds; giving lower layers as input helps only partly.
(d)~For $\UT_5$ at $L=16$ no variant reaches $90\%$; only those that output
the weight-2 and weight-3 layers come close. (e,~f)~Outputting subsets of the intermediate layers of
$\UT_5$ shows that the weight-2 layer is necessary, the weight-3 layer helps only
together with it, and the weight-3 layer alone is only slightly better than the
top-only variant. In (b,~c) the dashed black curve (top-first,
package~9) outputs the top coordinate before all lower layers and is learned
like the full normal form. The variants are defined only for $\UT_n$, whose
coordinates are graded by commutator weight.}
\label{fig:scaffold}
\end{figure}

\Cref{sec:groups} located the difficulty in the highest-weight coordinate. To test the effect of intermediate supervision, we keep the word fixed
and vary which coordinates the model receives or must predict. Recall from \cref{sec:growth} that the entries on the
$k$-th superdiagonal of $\UT_n$ form the weight-$k$ layer and that the single
top-weight coordinate is the corner entry. For $H_3$ the layers are $(x,y)$
(weight 1, the abelian coordinates) and $z$ (weight 2, the top); for $\UT_4$
they are three entries of weight 1, two of weight 2 and the corner of weight
3. By \eqref{eq:iterated} each weight-$(k+1)$ entry is obtained by summing
products of weight-$k$ prefix values with letters, so the lower layers are
natural intermediate results for computing the top. We compare the following
variants (fixed-step protocol, 3 seeds, 6 for the top-only variant of $\UT_4$; \cref{fig:variants,tab:scaffold,fig:scaffold}):
\emph{nf}, the full normal form; \emph{top}, only the top-weight coordinate;
\emph{top+hint}, only the top coordinate, with the abelian coordinates given
as input; \emph{ab$\to$top}, the abelian coordinates followed by the top coordinate;
\emph{byweight}, all coordinates ordered by weight; and \emph{hint-all}, only
the top coordinate, with \emph{all} lower coordinates given as input. For $\UT_4$, the \emph{top-first} variant predicts the top coordinate
before all lower layers. For
$\UT_5$ we also train variants that output subsets of the intermediate layers before the top coordinate (w2$\to$top
outputs the weight-2 layer, and w2,w3$\to$top, w1,w2$\to$top and w3$\to$top are named analogously). We compare all variants
on a single metric, the accuracy of the top coordinate when the model
generates its whole output greedily from its own previous tokens (so that
errors in the intermediate outputs propagate), on test words whose top
coordinate is nonzero.

\begin{table}[!htbp]
\centering
\small
\begin{tabular}{lccccc}
\toprule
Output & $H_3$, 16 & $\UT_4$, 8 & $\UT_4$, 16 & $\UT_5$, 8 & $\UT_5$, 16 \\
\midrule
nf & 8.2k & 16k & 33k & 131k & $>$ (.80)\\
byweight & 8.2k & 16k & 33k & 131k & $>$ (.81)\\
top-first & -- & 16k & 33k & -- & -- \\
ab$\to$top & 8.2k & 66k & 33k & $>$ (.40) & $>$ (.21)\\
top & 8.2k & $>$ (.31)$^{\ast}$ & $>$ (.38)$^{\ast}$ & $>$ (.26) & $>$ (.24)\\
top+hint & 8.2k & $>$ (.51) & $>$ (.58) & $>$ (.41) & $>$ (.27)\\
hint-all & 8.2k & 131k & $>$ (.62) & $>$ (.78) & $>$ (.38)\\
\midrule
\multicolumn{6}{l}{\emph{Subsets of the intermediate layers ($\UT_5$ only)}}\\
w2$\to$top & n/a & -- & -- & 524k & $>$ (.63)\\
w2,w3$\to$top & n/a & n/a & n/a & 131k & $>$ (.80)\\
w1,w2$\to$top & n/a & n/a & n/a & $>$ (.87) & $>$ (.46)\\
w3$\to$top & n/a & n/a & n/a & $>$ (.33) & $>$ (.32)\\
\bottomrule
\end{tabular}
\caption{For every output variant, the smallest $N$ on the grid
(powers of $2$, not interpolated) at which the top
coordinate, generated greedily without teacher forcing, is correct in
$90\%$ of test words whose top coordinate is nonzero (median of 3 seeds,
fixed-step protocol, 20k steps, $N\le2^{17}$ for $H_3$ and $\le2^{19}$ otherwise).
Column headers give the group and $L$. ``$>$'' means not reached, and the
number in parentheses is the median accuracy at the largest $N$. Restricting
to nonzero cases removes the advantage of always answering $0$, which is
correct for $10\%$, $64\%$, $28\%$, $92\%$ and $62\%$ of words in the five
columns. \emph{Top-first} outputs the top coordinate first and then the same
lower layers as byweight (package~9, $\UT_4$ only). $^{\ast}$Median of
6 seeds (packages~8 and~10; see \cref{app:scaffoldsupp}). The variants in the lower block output subsets of the intermediate layers of $\UT_5$: w$k$ denotes the
weight-$k$ layer. They do not apply to $H_3$, which has no intermediate layer
(its weight-2 layer is the top coordinate), nor, apart from w2$\to$top, to
$\UT_4$, whose weight-3 layer is the top coordinate and whose w1,w2$\to$top
is byweight. ``n/a'': not applicable; ``--'': not run. Interpolated values and exact-match agreement for $H_3$
are in \cref{app:scaffoldsupp}.}
\label{tab:scaffold}
\end{table}

\paragraph{Central-coordinate learning in $H_3$.}
For $H_3$, whose center sits directly above the abelian layer, the central
coordinate alone needs as much data as the full normal form, with or
without the abelian coordinates as a hint (\cref{fig:scaffold}a).

\paragraph{Intermediate outputs in $\UT_4$.}
For $\UT_4$, the full normal form and the by-weight order, which both output
the weight-2 layer, reach $90\%$ on the top coordinate at $16$k ($L=8$) and
$33$k ($L=16$) samples (\cref{tab:scaffold}). With the top coordinate as the sole target, the median accuracy over six
seeds stays below $90\%$ at both lengths for $N\le2^{19}$. Some individual
seeds exceed $90\%$ at one $N$ and drop below $30\%$ at a larger $N$
(\cref{app:scaffoldsupp}).
Outputting only the weight-1
layer before the top coordinate (ab$\to$top) recovers the gain at $L=16$ ($33$k) and part of it at
$L=8$ ($66$k). The same contrast holds with $25$M and $85$M parameters at $L=16$:
the full normal form and the top-first order reach $90\%$ at $66$k samples,
while the top coordinate alone stays below $45\%$ up to $N=2^{19}$
(\cref{app:scale}).

\paragraph{Lower layers supplied as input.} With all lower
coordinates as input (hint-all) the top coordinate reaches $90\%$ at $L=8$
only at $131$k samples, eight times as many as when the model predicts the lower layers, and it falls back to $86\%$ at $2^{19}$. At $L=16$ it reaches only $62\%$ at
$N=2^{19}$, compared with $96\%$ for the full normal form. Giving only the abelian layer as input (top+hint) is
worse ($51\%$ and $58\%$). Training the model to predict the intermediate layers thus helps more than giving them as input.

\paragraph{Intermediate outputs in $\UT_5$.}
$\UT_5$ adds one more layer (\cref{tab:scaffold}, \cref{fig:scaffold}d--f). At $L=8$ the variants
that output both the weight-2 and weight-3 layers (nf, byweight,
w2,w3$\to$top) reach $90\%$ at $131$k samples. Outputting the weight-2 layer
alone reaches it only at $2^{19}$ ($91\%$), and every variant that neither
outputs nor receives the weight-2 layer stays, at $L=8$, below $60\%$ at every $N$ and
at or below $41\%$ at $2^{19}$. At $L=16$
no variant reaches $90\%$ by $2^{19}$, but the ordering is the same. Predicting the weight-3 layer also helps in
the presence of weight-2 supervision. \Cref{app:scaffoldsupp} examines
additional comparisons between layer subsets.

\paragraph{Predicting the top coordinate first.}
An output that precedes the top coordinate can help in two ways. During
training it adds a loss on the lower layers, which may shape the internal
representation (an \emph{auxiliary-loss} effect). During generation the
model can read its own earlier output tokens when it writes the top
coordinate (a \emph{context} effect). A variant that outputs the top coordinate first and the
same lower layers after it (\emph{top-first}) keeps the auxiliary loss but
removes the context effect (package~9, $\UT_4$, 3 seeds).
It performs like byweight and the full normal form, reaching $90\%$ on the top
coordinate at $16$k ($L=8$) and $33$k ($L=16$) samples
(\cref{tab:scaffold}) and, at $N=2^{19}$, $100\%$ and $97\%$ compared with $99\%$
and $96\%$ for the full normal form. The improvement therefore does not require the context effect.

\paragraph{Linear probes.}
Linear probes on the residual stream at the last input position (method
in \cref{app:scaffoldsupp}) agree with these results. In all twelve $\UT_4$ models that output
the weight-2 layer (nf, byweight) this layer is linearly decodable before any output
is produced (maximum held-out $R^2$ across layers $0.82$--$0.92$). Of the six \emph{top} models probed (the first three seeds at each of $L=8$ and $16$), the probes recover little information about either layer in the four
unsuccessful runs. In the two successful runs ($93\%$ and $96\%$), they recover
the top coordinate almost exactly and the weight-2 layer only partly
($R^2=0.42$ and $0.52$). Decodability does not show that the model uses these
representations to compute the top coordinate; testing that requires
interventions such as ablating or patching the probed directions, which we
have not done.

\paragraph{Interpretation.}
The results are consistent with a model that builds the lower layers of the
lower central series $G\supset\gamma_2G\supset\gamma_3G\supset\cdots$ on the
way to the top coordinate. When only the top coordinate of $\UT_4$ or $\UT_5$ is supervised, the model does not learn it reliably, and for $\UT_4$ supervision on the lower layers removes this failure. Intermediate supervision helped when it followed the algebraic structure of the problem (ordering by commutator weight); a scratchpad of intermediate states ordered by time did not help on nilpotent groups (\cref{app:scaffoldsupp}). This parallels the staged learning of \citet{marchetti2026sequential} in finite groups.

\section{Deciding whether two words are equal}
\label{sec:teq}

In almost every setting, models need more examples to decide
whether two words represent the same element than to compute the normal
form of a single word. When we evaluate both methods on the same word
pairs, comparing generated normal forms requires fewer training examples
than direct classification in every setting tested.

In T-eq the model sees two words and answers \texttt{yes} or \texttt{no}.
In each negative pair for a non-abelian group the two words have the same
image in the abelianization but represent different elements, so the task isolates the non-abelian part of the word problem
(1260 models; \cref{tab:teq}).

\begin{table}[!htbp]
\centering
\small
\begin{tabular}{lccccccc}
\toprule
Group & $L{=}4$ & $L{=}6$ & $L{=}8$ & $L{=}12$ & $L{=}16$ & $L{=}24$ & $L{=}32$ \\
\midrule
$\Z^2$ & 718 & 1917 & 2484 & 7001 & 13325 & 26613 & 28329 \\
$\Z^4$ & 2060 & 3791 & 5505 & 6991 & 10727 & 21996 & 28642 \\
$H_3$ & 324 & 50912 & $>2^{17}$ & $>2^{17}$ & $>2^{17}$ & $>2^{17}$ & $>2^{17}$ \\
$F_2$ & $\le256$ & 2033 & 17020 & $>2^{17}$ & $>2^{17}$ & $>2^{17}$ & $>2^{17}$ \\
$BS(1,2)$ & 900 & 7140 & 12384 & 105640 & $>2^{17}$ & $>2^{17}$ & $>2^{17}$ \\
$\Z_2\wr\Z$ & $\le256$ & 1828 & 15277 & $>2^{17}$ & $>2^{17}$ & $>2^{17}$ & $>2^{17}$ \\
\bottomrule
\end{tabular}
\caption{T-eq: $\Nstar(L)$ for 90\% accuracy (seed-mean curve, 3 seeds).
For non-abelian groups the two words of a negative pair have the same abelianization.
Abelian groups use unrestricted negatives, so their row is not
difficulty-matched to the others.}
\label{tab:teq}
\end{table}

\paragraph{Direct equality prediction on $H_3$.}
For $H_3$ a negative differs from a positive only in the central coordinate.
At $L\ge8$ the accuracy stays at chance level for every $N\le2^{17}$ in every seed but
one (\cref{tab:teq}, package~2), although the same architecture computes the full normal form of a
single $H_3$ word at $L=32$ from $1.5\times10^4$ examples. Models learn the central
coordinate alone in T-nf with relatively little data (\cref{sec:scaffold}).
They also learn a one-bit property of a single word's central coordinate,
such as its sign or parity, from $0.7$k--$7.2$k examples at $L=8$--$32$
(sign: $0.9$k, $1.8$k, $3.1$k; parity: $0.7$k, $3.2$k, $7.2$k at $L=8,16,32$;
package~4, median of 3 seeds).
T-eq requires a decision that depends on both words. Write
$\bar u=(x,y,z)$ and $\bar v=(x,y,z')$, which share $(x,y)$ because a
negative shares the abelianization of its partner. The multiplication
rule of \cref{sec:growth} gives $\bar v^{-1}=(-x,-y,-z'+xy)$ and
$\bar u\bar v^{-1}=(0,0,z-z')$, so the cross term cancels and $u=_Gv$ exactly
when $z=z'$. The model must therefore compare the central coordinates of two
words, although it is supervised on neither of them.

\paragraph{Pipeline versus direct classification.}
T-eq and T-nf differ in input, word distribution and supervision, so the
gap between \cref{tab:teq} and \cref{tab:p1} does not come from a controlled comparison. To match the evaluation distribution, we evaluated the same pairs in two ways (package~9, fixed-step protocol, 3 seeds):
by a T-eq model, and by a \emph{pipeline} in which a T-nf model trained on
$N$ single words generates the normal form of each word greedily and the
two outputs are compared (\cref{tab:teqpipe}; learning curves in \cref{fig:teqpipe}). In all eight
cells the pipeline reaches $90\%$ with less data, by a factor of $1.6$ for
$BS(1,2)$ and of $7$ and $12$ for the lamplighter group and $F_2$ at
$L=8$; in four cells the direct model does not reach $90\%$ by $2^{17}$. For
$H_3$ the pipeline is at least $99.6\%$ accurate from $2^{13}$ samples onward, while the direct
model stays at chance level at $L=12$ for every $N$, and at $L=8$ up to $2^{15}$; at
$L=8$, in this fixed-step rerun, two of three seeds leave chance at $2^{16}$ (seed median $0.80$), but the median
falls back to $0.53$ at $2^{17}$.
The difficulty of T-eq is therefore not an artifact of the evaluation pairs or
of the protocol.

\begin{table}[!htbp]
\centering
\small
\begin{tabular}{llcccc}
\toprule
Group & $L$ & $\Nstar$ pipeline & $\Nstar$ direct & acc.\ at $2^{13}$ & acc.\ at $2^{17}$ \\
\midrule
$H_3$ & 8 & 1.4k & $>$ (.53) & 1.00 / 0.49 & 1.00 / 0.53 \\
$H_3$ & 12 & 2.3k & $>$ (.50) & 1.00 / 0.49 & 1.00 / 0.50 \\
$F_2$ & 8 & 1.5k & 18.8k & 0.99 / 0.89 & 1.00 / 0.94 \\
$F_2$ & 12 & 5.0k & $>$ (.87) & 0.94 / 0.81 & 1.00 / 0.87 \\
$BS(1,2)$ & 8 & 4.7k & 7.6k & 0.94 / 0.94 & 1.00 / 1.00 \\
$BS(1,2)$ & 12 & 9.2k & 14.5k & 0.89 / 0.54 & 1.00 / 0.93 \\
$\Z_2\wr\Z$ & 8 & 1.1k & 8.1k & 0.98 / 0.91 & 1.00 / 0.91 \\
$\Z_2\wr\Z$ & 12 & 4.8k & $>$ (.50) & 0.95 / 0.52 & 0.99 / 0.50 \\
\bottomrule
\end{tabular}
\caption{Deciding identical T-eq evaluation pairs in two ways (package~9,
fixed-step protocol, 3 seeds). \emph{Pipeline}: a T-nf model trained on $N$ words
generates both normal forms, which are compared. \emph{Direct}: a T-eq model
trained on $N$ pairs. $\Nstar$ is the $N$ at which the seed-median accuracy
reaches $90\%$ (log-interpolated); ``$>$'' means not reached by $2^{17}$, with
the accuracy there in parentheses. The last two columns give pipeline /
direct accuracy; chance is $0.5$.}
\label{tab:teqpipe}
\end{table}

\paragraph{One-word control.}
The one-word marginals of positives and negatives are not exactly equal
(\cref{sec:e2}), which a model could exploit. A one-word control, a model
that sees only the first word of each pair (package~9), measures this leak. It is
above chance for $F_2$ at $L=8$ ($0.62$--$0.63$ at
$N=2^{15},2^{17}$) and for the
lamplighter group at $L=8$ ($0.55$--$0.57$), so the $F_2$ and lamplighter entries of \cref{tab:teq}
for short words are partly due to this leak: for $F_2$ at $L=8$ the one-word model's margin
above chance ($0.13$) is about $30\%$ of the two-word model's ($0.44$). The leak does not affect the conclusion for $H_3$, where
both the one-word and the two-word models are at chance. The remaining
cells and the source of the leak are in \cref{app:teqsupp}.

\paragraph{Interpretation.}
The T-eq results agree with \cref{sec:scaffold}. Where the intermediate
quantity is supervised (the normal form of each word), the problem is easy;
where it is not (the relation between two words), the model falls back on
local heuristics or fails: for $F_2$ at $L=12$ its behavior is consistent
with detecting a local discrepancy the size of one commutator rather than
performing free reduction (\cref{app:teqsupp}). 

\section{Lemmas in a Mathlib-like hierarchy}
\label{sec:mathlib}

In the Mathlib-like source, excess loss on held-out top-level statements from the original library
changes little with depth at $N=2^{12}$. In the default model, intermediate statements
improve prediction of new compositions, especially when references carry
random renamings.

We extend the study of intermediate supervision to a synthetic library of
definitions. Measurements of Mathlib's dependency structure guide the
generator. The experiment tests prediction of synthetic statements, and
its implications for the use of lemmas in proofs remain hypotheses
(\cref{sec:implications}).

\begin{figure}[!htbp]
\centering
\includegraphics[width=\linewidth]{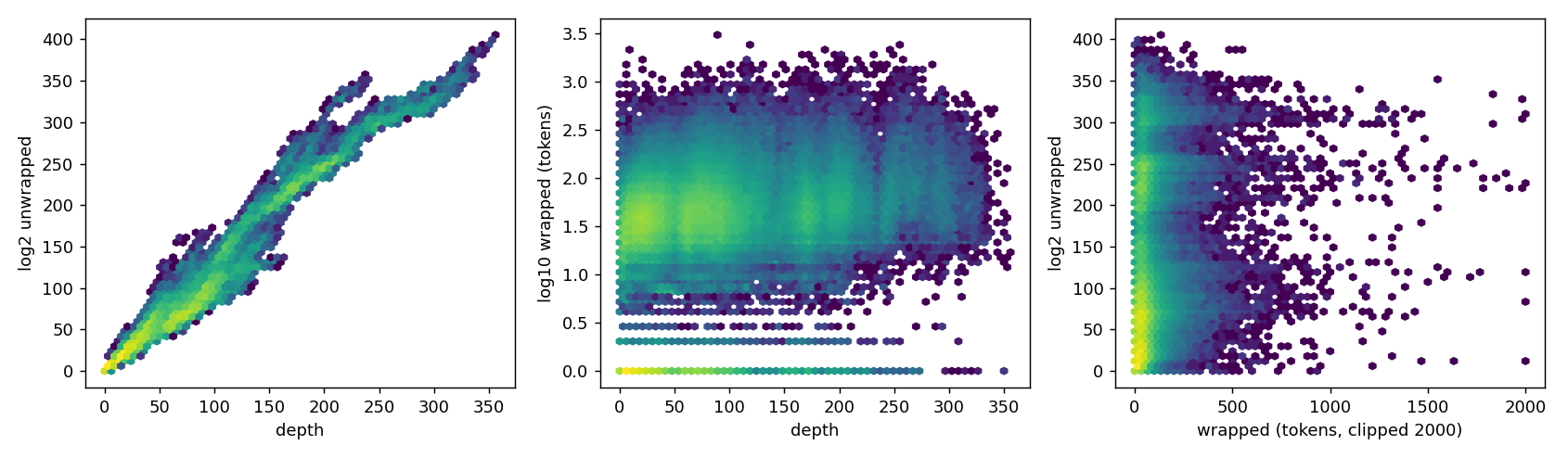}
\caption{Mathlib declaration graph. Left: $\log_2$ unwrapped length versus
depth. Middle: wrapped length versus depth. Right: $\log_2$ unwrapped length
versus wrapped length.}
\label{fig:mathlib}
\end{figure}

\paragraph{Measuring Mathlib.}
We extract the full dependency graph of Mathlib (v4.36.0, commit
\texttt{fc4f59e5}). Its nodes are the $807{,}065$ constants, i.e., the named
objects in the Lean environment after importing Mathlib, including Lean's core library and
compiler-generated auxiliary declarations. There is an edge from $A$ to $B$
whenever the statement or proof of $A$ refers to $B$, weighted by the number
of such references. Edges are read off the elaborated kernel terms, so
implicit arguments, instances and lemmas inserted by tactics count as
references. Depth and unwrapped length are defined as in \cref{sec:macros}, with each reference counted
according to its weight in the unwrapped length; wrapped length is the number of Lean source tokens of the declaration, without comments
(\cref{app:background}). We analyze the $310{,}116$ declarations written in the
Mathlib source (excluding auxiliary declarations and attribute-generated
aliases) and qualitatively reproduce the
findings of \citet{aksenov2026compression} (\cref{fig:mathlib}): $\log_2$ of
the unwrapped length grows by $1.22$ bits per level of depth, up to depth
$357$ and $10^{122}$ primitive symbols, while the median wrapped length, in
bins of 20 levels, stays at 27--56 tokens below depth $220$ (50--84 beyond),
compared with about 1 bit per level and 13--65 tokens up to depth 200 (35--100 beyond) in their measurement. The graph also has
three features that a balanced hierarchy like our E1 sources lacks:
\begin{enumerate}
  \renewcommand{\labelenumi}{(\roman{enumi})}
  \item \emph{One dominant chain}: the largest contribution of a single
  reference (weight times unwrapped length) accounts for a median of
  $87\%$ of the unwrapped length of a declaration.
  \item \emph{Few references to the level just below}: a declaration of
  depth $\ell$ has a median of $2$ weighted references to declarations of
  depth $\ell-1$ or $\ell-2$, and most references ($96\%$) go more than 20
  levels down, to heavily reused basic material.
  \item \emph{Heavy-tailed reuse}: the fraction of declarations with
  in-degree $\ge k$ falls like $k^{-0.80}$.
\end{enumerate}

\paragraph{A chain source inspired by Mathlib.}
The small number of near-depth references and the heavy-tailed reuse in
Mathlib motivate the chain source, a macro library in the sense of \cref{def:library}
(\cref{fig:chainsrc}; variants in \cref{app:chainsupp}, generator in \cref{app:chain}). The
definition of each level-$\ell$ macro is a string of $b=5$ symbols, of which
$2$, at random positions, are level-$(\ell-1)$ macros, chosen with a Zipf law
of exponent $1.25$ to reproduce the in-degree tail, and $3$ are primitives
(drawn from $k=8$). Intermediate levels have $K=16$ macros and the top level has
$K_{\mathrm{top}}=1024$; the unwrapped length grows from $U=13$ ($D=2$) to
$253$ ($D=6$). A sample is a single macro, fully unwrapped and preceded by a
token that gives its level. We interpret this source through a loose analogy
with mathematics: a macro is a named declaration; top-level macros play the
role of the theorems that a library is built to state, and intermediate macros
the role of the definitions and lemmas they use; a fully unwrapped sample
corresponds to a declaration written out in primitives. Macros are, however, strings rather than statements with proofs, so the source
distinguishes neither definitions from lemmas nor true from false, and a
macro's role is fixed by its level, whereas in Mathlib the same declaration
can be a theorem in its own right and a lemma for later results. We compare three training sets with the same
\emph{token budget}: the constructed training corpus contains about
$N\cdot U$ primitive tokens (statements are added until this number is
reached, so the last one may overshoot it slightly). Training then samples minibatches of statements from this corpus, so
the number of primitive tokens processed during training is not matched
between regimes. \emph{Top}
contains only top-level statements; \emph{all} contains macros of a
uniformly random level $1,\dots,D$, so intermediate macros, the analogues of
lemmas, are also stated on their own; \emph{flat} is an entropy-matched
control whose top-level codewords are random primitive strings without
shared parts. In the variant with \emph{renamed instances}, each reference
carries a permutation of the primitives drawn from a fixed pool of
$n_{\mathrm{sub}}$ permutations (which includes the identity), so an intermediate macro
occurs in the unwrapped top-level statements mostly in renamed forms, like a lemma applied to new arguments, whereas the
\emph{all} regime also shows it in its original form. We train 1240 models
(packages 4--6), and 144 more with other library seeds (package~9).

\begin{figure}[!htbp]
\centering
\includegraphics[width=\linewidth]{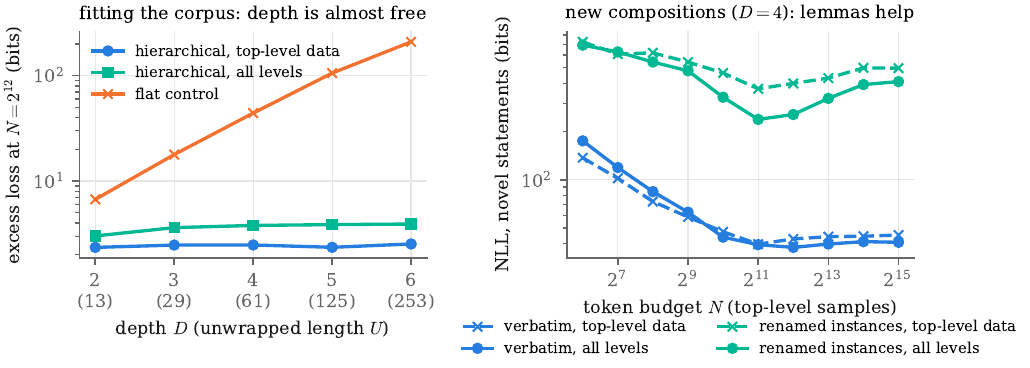}
\caption{Mathlib-like chain source. Left: excess loss on top-level
statements at $N=2^{12}$ versus depth; the hierarchical source stays
near $2.5$ bits while the unwrapped length grows $19$-fold, and the flat
control grows with it. Right: NLL of \emph{novel} top-level statements at
$D=4$. Training on statements of all levels (solid) gives lower NLL than top-level-only training (dashed) once $N\gtrsim2^{10}$, with a larger gap when intermediate references carry random renamings (green).}
\label{fig:chain}
\end{figure}

\paragraph{Fit to top-level statements from the original library.}
For the hierarchical source, the excess loss on top-level statements is
$2.4$--$2.5$ bits for every $D$ at $N=2^{12}$, while the unwrapped length
grows $19$-fold (\cref{fig:chain} left; full values in \cref{tab:chain}).
The flat control grows roughly in proportion to the unwrapped length, so
the advantage of the hierarchy reaches a factor of about $80$ at $D=6$. At the
same token budget and $N=2^{12}$, the \emph{all} regime is not better than \emph{top} on
held-out top-level statements in any of the 18 configurations of packages 4 and 5 (at $N=2^{10}$ it is
ahead in three of them, by at most $4\%$). Without renaming, intermediate macros recur as substrings of expanded
top-level statements. Top-level training can exploit those repetitions,
while including standalone intermediate statements reduces the number of
top-level examples at the same token budget.

\paragraph{Generalization to novel statements.}
To test whether models can reuse intermediate macros in new combinations, we evaluate models on $2048$ \emph{novel} top-level statements: top-level
macros that never occur in training, generated by the same random process
from the same intermediate macros. We report their negative
log-likelihood (NLL) in bits per statement (\cref{fig:chain} right; all
configurations in \cref{tab:chaingen}). As a reference, the
\emph{generating-process code length} is the average of $-\log_2$ of the
probability of the random choices that generated each novel statement (an
upper bound on $-\log_2$ of the probability of the statement itself, since
different choices can give the same string); a
model that had learned the intermediate macros and the process that combines
them could approximately reach it. For $N\ge2^{10}$ the \emph{all} model
assigns higher likelihood to novel statements than the \emph{top} model in
91 of 108 comparisons for generator seed $0$ (the nine source settings in
\cref{tab:chaingen}, two run seeds, and six budgets from $2^{10}$ to $2^{15}$).
At $N=2^{15}$, all 18 comparisons favor \emph{all}. When lemmas
occur verbatim ($K=16$, $D=3$--$5$), the reduction in NLL is small and not uniform: $-7\%$ to
$+9\%$ at $N=2^{10}$ over three libraries, and $7$--$11\%$ at $N=2^{15}$. It
is largest, $22$--$36\%$ over three libraries, when
each reference carries a renaming drawn from $n_{\mathrm{sub}}=64$
permutations, with $D=4,5$ and $N=2^{10}$
($463\to327$ and $775\to494$ bits), although both values remain far above
the generating-process code length ($30.5$ bits). In both regimes, novel-statement NLL is lowest near $N=2^{11}$--$2^{12}$
and then rises, consistent with increased memorization of training
statements.
See \cref{app:chainsupp} for results by library. With $25$M parameters
and random renamings, training on all levels still reduces NLL at
$N=2^{10}$, but the effect varies in sign at $N=2^{12}$--$2^{14}$
(\cref{tab:scalechain}).

\paragraph{Interpretation.}
The chain source shows a pattern parallel to that of \cref{sec:scaffold}.
When intermediate objects can be read off the surface of the expanded
statements, unwrapped data already expose them, and depth costs little. When they are latent (renamed instances here, quadratic functions
of the input for the weight-2 coordinates of $\UT_4$), explicit intermediate statements help most. Their benefit appears in generalization to new statements; the fit to top-level statements from the original library barely changes.

\section{Related work}
\label{sec:related}

\paragraph{Structure of mathematics.}
\citet{aksenov2026compression} model mathematics as macro compression in
monoids, \citet{barkeshli2026structure} propose hypergraph models of formal
mathematics, and \citet{li2026mathlibnetwork} analyze the network structure
of Mathlib. \citet{patel2026interesting} define the interestingness of a
theorem as the ratio of proof length to statement length (a compression
ratio), show that it correlates with downstream utility, and train models to find such theorems; we ask instead whether compressibility makes a system easier to learn. None of these works measures sample
complexity.

\paragraph{Scaling-law theory.}
\citet{sharma2020scaling} and \citet{bahri2024explaining} tie exponents to
the intrinsic dimension of a data manifold; quanta models
\citep{michaud2023quantization,hutter2021learning} and the statistics-based
formula of \citet{cagnetta2026deriving} give exponents for discrete targets.
\citet{barkeshli2026origin} obtain scaling laws empirically for transformers predicting
random walks on graphs (including Erd\H{o}s--R\'enyi and preferential-attachment graphs) and on language bigrams, but do not consider Cayley graphs or vary the graph dimension; our E2 is a group-theoretic counterpart.

\paragraph{Hierarchical data.}
Hierarchical data have been studied through the Random Hierarchy Model
\citep{cagnetta2024rhm,cagnetta2024language,cagnetta2025powerlaw}, synthetic
context-free grammars \citep{allenzhu2023cfg} and hierarchical filtering
\citep{garnierbrun2024filtering}; \citet{zetzsche2026compression} relate
length generalization to compressed strings. Sparse autoencoders and probes have been
applied to formal languages \citep{menon2024sae,allenzhu2023cfg}.

\paragraph{Group word problems and state tracking.}
Prior work covers shortcuts to automata \citep{liu2023shortcuts},
circuit-complexity and algebraic expressivity limits
\citep{merrill2023parallelism,merrill2024illusion,shakerinava2026diagonal},
data requirements versus state-space size for finite groups
\citep{ebrahimi2026induction}, coset and abelianization solutions, including
Heisenberg quotients \citep{zhang2026cosets}, and grokking
\citep{power2022grokking}. \citet{marchetti2026sequential} prove that
two-layer networks learn sequential composition in a \emph{finite} group one
irreducible representation at a time; the order we observe, in which the coordinates of $\UT_n$ are learned by commutator weight with the intermediate layer as a scaffold (\cref{sec:scaffold}), is an empirical analogue for infinite nilpotent groups. To our
knowledge no prior work measures sample complexity as a function of group
growth. \citet{weissblat2026cayley} train graph neural networks on finite Cayley
graphs and evaluate them on truncated Cayley graphs of infinite groups,
including $\Z^d$, the Heisenberg group and free groups, but
study neither sample complexity nor word problems.

\section{Discussion}
\label{sec:discussion}

\subsection{Reuse, nesting depth and intermediate supervision}
Our experiments (\cref{fig:overview}) suggest that the data requirements of a small transformer depend on
how often parts recur (\cref{sec:e1results}), how deeply
non-commuting operations must be nested to compute the hardest quantity
(\cref{sec:groups}), and whether the training data expose intermediate results
as prediction targets (\cref{sec:scaffold,sec:mathlib}). Counting arguments based on the
number of distinct answers, which underlie the growth-based form of the
compressibility hypothesis, do not predict these costs.

\subsection{Implications for why LLMs learn mathematics}
\label{sec:implications}

Our systems are small and synthetic, so the statements below are hypotheses about large models.

\paragraph{Structure in the source and in the data.}
Our experiments separate two properties of a compressible system: whether the source has a short description in terms of reusable parts (E1 and the \emph{top} regime), and whether the data also present intermediate objects explicitly, as targets or as standalone statements, which a language model is likewise trained to predict (the $\UT_4$ variants trained to predict the lower layers and the \emph{all} regime). In E1, reuse reduced excess
loss most at small $N$. In $\UT_4$, explicit supervision made learning
the top coordinate more reliable. In the chain source, the benefit for
novel compositions depended on model size and the training budget. Human mathematics has both properties: in textbooks and in Mathlib, intermediate results are named, stated and proved on their own. Our results are consistent with the view that this presentation
contributes to the learnability of mathematics, and suggest that
the same mathematics would be harder to learn if it were available only in
expanded form.

\paragraph{Data-scarce settings.}
Because the benefit of compressibility in E1 vanishes once each codeword
has been seen often enough, and modern LLMs
see large amounts of mathematical text, the plain compressibility
advantage may already be saturated for standard material. It should matter most where data are scarce, for instance in specialized areas, in recent research, and for new statements that combine known ingredients. The chain source likewise
shows the largest effect of exposed lemmas on novel
statements, which memorizing the training statements does not help to predict.

\paragraph{Expected difficulty.}
The group experiments suggest that difficulty depends on how deeply a domain's non-commuting constructions are nested rather than on the number of distinct objects, and within a problem by the quantity of highest
nesting depth. A large but shallow space of objects (the abelian groups studied here)
can be easy, while fewer objects built from commutators ($H_3$
against $\Z^6$ at $L\ge8$) are harder. For LLMs we would expect failures to concentrate on quantities that require several layers of non-commutative
composition, with error rates tracking the nesting depth of the hardest component. The T-eq results suggest
that relational judgments, such as deciding whether two expressions are equal, may be much harder to learn than computing either expression when the intermediate normal forms are not supervised; a model may then learn local heuristics that succeed on easy cases, as does our $F_2$ model at $L=12$, which reliably rejects only pairs that differ by a single commutator.

\paragraph{Form of intermediate steps.}
In the experiments of \cref{sec:scaffold}, intermediate results organized by the algebraic structure of the problem (the weight-2 layer of $\UT_4$)
reduce the data needed for the top coordinate, whereas intermediate states organized by time (the element after each quarter of the word) hurt on $H_3$,
$\UT_4$ and $BS(1,2)$ (for $H_3$ they raise the data needed by a factor of 2--2.6), although they help on $F_2$, whose
natural algorithm is sequential. For reasoning traces in LLMs, the value of a chain of thought may then depend more on whether its steps follow the decomposition that makes the problem easy than on its length. Likewise, supervision on intermediate results is not easily replaced by supplying them as context: in $\UT_4$ giving the lower layers as input helps much less
than training the model to predict them.

\paragraph{Implications for training data.}
If explicit intermediate results help, corpora that state intermediate definitions and
lemmas explicitly should be worth more per token of corpus than corpora of final
theorems and their proofs, and generators of synthetic mathematical data might produce libraries of reusable intermediate results instead of isolated problem--solution pairs. In the chain experiments, evaluation on held-out statements from the original
library alone would have missed the improvement on novel statements;
tests on new combinations of known parts measure the predicted
generalization more directly.

\paragraph{Testable predictions.}
In-context and fine-tuning experiments with LLMs can check four predictions.
\begin{enumerate}
  \item In-context sample complexity for group word problems is ordered by
  nilpotency class rather than by growth degree.
  \item For $\UT_4$-type problems, demonstrations that include the
  intermediate commutator layer reduce the number of examples needed more
  than demonstrations with the final answer only, or with time-ordered
  intermediate states.
  \item At equal token count, fine-tuning on a formal library with its
  intermediate lemmas improves performance on new theorems built from those
  lemmas more than fine-tuning on the same theorems with lemmas inlined,
  while the effect on held-out loss of the training distribution is small or
  negative.
  \item This benefit is largest when lemmas are used in instantiated form,
  with new arguments, rather than verbatim.
\end{enumerate}

\subsection{Limitations}
\begin{itemize}
  \item Most models have at most $5$M parameters. We use short sequences
  (words of length $L\le32$ and corpus samples of at most $253$ primitive
  tokens). Limited model capacity partly explains the steep increase in
  sample complexity for long words. In the scale check (C6 in \cref{tab:claims}),
  the ordering by nilpotency class persists at $L=8,16$ up to $85$M
  parameters, although the ratios of sample complexities vary with model size.
  For larger models, we tested lower-layer supervision only in $\UT_4$ at
  $L=16$, where it remains beneficial. For the chain source, the only
  larger model we tested had $25$M parameters (2 seeds). With renaming,
  the benefit of intermediate statements persists at $N=2^{10}$ but
  varies in sign at $N=2^{12}$--$2^{14}$ (\cref{tab:scalechain}).
  Whether these findings extend to LLMs remains open.
  \item Fitted exponents depend on the range of $L$ and on the training
  protocol, so we base our conclusions on orderings and prefactors, which
  are less sensitive to these choices.
  \item Our testbeds capture non-commutative composition and hierarchical
  reuse only: proof search, quantifiers and natural language are absent, and
  the chain source is far shallower than Mathlib.
  \item Along $\UT_n$ the nilpotency class changes together with the number
  of generators, the number of output coordinates and the value distribution
  of the top coordinate, so we report an ordering among the groups compared, not an effect of the class alone.
  \item Linear probes show that intermediate layers are decodable but not
  that the model uses them; we made no interventions on the activations.
  \item T-eq is not difficulty-matched between abelian and non-abelian
  groups, and its one-word marginals differ between positives and negatives (a model
  that sees only one word is above chance for $F_2$ and the lamplighter
  group, mainly at $L=8$). The comparison with T-nf on identical pairs controls
  for the evaluation pairs but not for the difference in supervision.
  \item The hierarchical and flat E1 sources differ in local token statistics
  as well as in description length; the block-flat control separates the two
  only in part, since it keeps a quarter of the difference in local
  statistics. Robustness to the choice of library was checked for E1 at
  $D=3$ and for the chain source at $D=3$--$5$ (three libraries each); other
  configurations use a single library.
  \item The scaffold and pipeline comparisons use three seeds per cell (six
  for the top-only variant of $\UT_4$), and top-only learning varies widely
  between seeds. For the chain source, we approximately match the
  number of primitive symbols in the training corpora. The number of
  top-level statements and the number of tokens processed during training
  can differ between regimes.
\end{itemize}

\subsection{Outlook}
We see three directions for further work. First, it remains open whether the
ordering by nilpotency class and the benefit of supervising intermediate
layers persist in models well beyond $85$M parameters, and in
frontier LLMs probed in context, as in the predictions above.

Second, linear probes, sparse autoencoders and causal interventions
\citep{menon2024sae} could help determine whether E1 models represent
and use the underlying macro structure. Probes for the abelian and
central coordinates of $H_3$ could test the coset picture of
\citet{zhang2026cosets}.

Third, the testbeds can serve as benchmarks with known ground truth.
For example, we could compare the definitions an agent proposes for an
E1 corpus with the macros that generated it
\citep{aksenov2026compression,barkeshli2026structure}. We could also
measure the value of a hint by varying which intermediate quantities,
such as the weight-2 layer of $\UT_4$, the model receives as inputs or
predicts as targets. Such comparisons could help calibrate measures of
the information content of proof hints.

\section*{Acknowledgments}
The author thanks Tatsuo Azeyanagi for stimulating discussions that were essential to this project.
This research was supported in part by the World Premier International
Research Center Initiative (WPI), MEXT, Japan; JSPS KAKENHI Grant
No.~23K25865; and JST, Japan (CREST Grant No.~JPMJCR26XA, Moonshot R\&D Grant
No.~JPMJMS256E).
The author used AI tools (Anthropic Claude Code and OpenAI Codex) to
help draft and revise the text of this manuscript, to
organize the literature, to carry out numerical computations, and to check the manuscript against the data and scripts.
The author checked and revised all text, claims and references.

\bibliographystyle{plainnat}
\bibliography{refs}

\appendix
\section{Background: macro libraries, groups and circuit classes}
\label{app:background}

This appendix collects a worked example of a macro library, detailed
descriptions of the exponential-growth groups, and the random-walk and
circuit-complexity background referred to in \cref{sec:setup}.

\subsection{Macro libraries}

\begin{figure}[!htbp]
\centering
\begin{tikzpicture}[
  >=Stealth, font=\small,
  band/.style={fill=gray!10, rounded corners=3pt},
  mac/.style={circle, draw=blue!60!black, fill=blue!10, minimum size=6mm, inner sep=0pt},
  prim/.style={rectangle, draw=black!70, fill=white, minimum size=5.5mm, inner sep=0pt},
  lab/.style={font=\scriptsize, fill=gray!10, inner sep=1pt}]
  \foreach \y/\t in {2.6/{level 2: $M_2$}, 1.3/{level 1: $M_1$}, 0/{level 0: $\Sigma_0$}}{
    \fill[band] (-0.2,\y-0.38) rectangle (9.2,\y+0.38);
    \node[anchor=east, font=\footnotesize] at (-0.3,\y) {\t};
  }
  \node[font=\footnotesize\bfseries] at (2.0,3.35) {(a) the library};
  \node[font=\footnotesize\bfseries] at (7.0,3.35) {(b) unwrapping $z$};
  \node[mac]  (z) at (1.2,2.6) {$z$};
  \node[mac]  (x) at (0.4,1.3) {$x$};
  \node[mac]  (y) at (2.0,1.3) {$y$};
  \node[prim] (a) at (0.4,0)   {$a$};
  \node[prim] (b) at (2.0,0)   {$b$};
  \draw[->] (z) -- node[lab, pos=0.45, left]  {1,3} (x);
  \draw[->] (z) -- node[lab, pos=0.45, right] {2} (y);
  \draw[->] (x) -- node[lab, pos=0.2] {1} (a);
  \draw[->] (x) -- node[lab, pos=0.2] {2} (b);
  \draw[->] (y) -- node[lab, pos=0.2] {1} (b);
  \draw[->] (y) -- node[lab, pos=0.2] {2} (a);
  \node[anchor=west, font=\footnotesize] at (2.65,2.6) {$\delta(z)=x\,y\,x$};
  \node[anchor=west, font=\footnotesize, align=left] at (2.65,1.3)
    {$\delta(x)=a\,b$\\ $\delta(y)=b\,a$};
  \node[anchor=west, font=\footnotesize] at (2.65,0) {primitive};
  \draw[densely dashed, gray] (4.55,-0.5) -- (4.55,3.1);
  \node[mac] (r)  at (7.0,2.6) {$z$};
  \node[mac] (c1) at (5.6,1.3) {$x$};
  \node[mac] (c2) at (7.0,1.3) {$y$};
  \node[mac] (c3) at (8.4,1.3) {$x$};
  \foreach \c/\p/\q in {c1/5.6/{a,b}, c2/7.0/{b,a}, c3/8.4/{a,b}}{
    \foreach \s [count=\i] in \q {
      \node[prim] (\c\i) at (\p-0.9+0.6*\i,0) {$\s$};
      \draw[->] (\c) -- (\c\i);
    }
  }
  \foreach \c in {c1,c2,c3} \draw[->] (r) -- (\c);
  \node[anchor=west, font=\footnotesize] at (7.4,2.6) {$|z|=1$};
  \draw[decorate, decoration={brace, mirror, amplitude=4pt}]
    (5.15,-0.45) -- (8.85,-0.45)
    node[midway, below=5pt, font=\footnotesize] {$u(z)=abbaab$,\quad $|u(z)|=6$};
\end{tikzpicture}

\vspace{1.2em}
\begin{tikzpicture}[
  >=Stealth, font=\small,
  band/.style={fill=gray!10, rounded corners=3pt},
  dot/.style={circle, fill=black!60, minimum size=2.2mm, inner sep=0pt}]
  \foreach \y/\t in {3/{level $\ell$}, 2/{level $\ell-1$}, 1/{level $\ell-2$}, 0/{levels $\ell-3,\dots,0$}}{
    \fill[band] (-0.2,\y-0.32) rectangle (6.6,\y+0.32);
    \node[anchor=east, font=\footnotesize] at (-0.3,\y) {\t};
  }
  \node[font=\footnotesize\bfseries] at (3.0,3.65) {(c) the general rule for a macro $\mu$ of level $\ell$};
  \node[circle, draw=blue!60!black, fill=blue!10, minimum size=6mm, inner sep=0pt] (mu) at (1.2,3) {$\mu$};
  \node[dot] (p) at (0.6,2) {};
  \node[dot] (q) at (2.0,1) {};
  \node[dot] (r) at (4.0,0) {};
  \node[dot] (s) at (4.6,3) {};
  \draw[->, thick] (mu) -- (p) node[pos=0.5, left=2pt, font=\scriptsize] {required};
  \draw[->, densely dashed] (mu) -- (q);
  \draw[->, densely dashed] (mu) -- (r);
  \node[anchor=west, font=\scriptsize, align=left] at (4.2,0.5)
    {dashed: allowed (Mathlib);\\ not used in E1};
  \draw[->, red!70!black] (mu) -- (s)
    node[pos=0.5, above=1pt, font=\scriptsize, text=red!70!black] {forbidden};
  \node[text=red!70!black, font=\bfseries] at (2.9,3) {$\times$};
\end{tikzpicture}
\caption{The hierarchy of a macro library (\cref{def:library}).
Horizontal bands are levels; circles are macros and squares are primitive
symbols.
(a)~The library of the example below: $\Sigma_0=\{a,b\}$, $M_1=\{x,y\}$,
$M_2=\{z\}$. An arrow $\mu\to\nu$ means that $\nu$ occurs in the definition
$\delta(\mu)$; the small numbers give the positions at which it occurs, so
$z\to x$ carries $1,3$ because $\delta(z)=xyx$. Since every arrow points
strictly downward, the graph has no cycles.
(b)~The unwrapping map $u$ (\cref{def:unwrap}) applied to $z$: each macro
is replaced by its definition, level by level, until only primitives are
left. The wrapped length $|z|=1$ counts the symbols at the top, and the
unwrapped length $|u(z)|=6$ counts the leaves at the bottom.
(c)~The symbols a definition $\delta(\mu)$ with $\mu\in M_\ell$ may contain. It must
contain at least one symbol of level $\ell-1$ (solid arrow), so that $\mu$ has level exactly $\ell$. It may also contain symbols of any lower level
(dashed arrows), as happens in Mathlib and in our Mathlib-like source but
not in the E1 corpora, where all arrows go to level $\ell-1$. It may not
contain symbols of the same or a higher level (red arrow).}
\label{fig:library}
\end{figure}
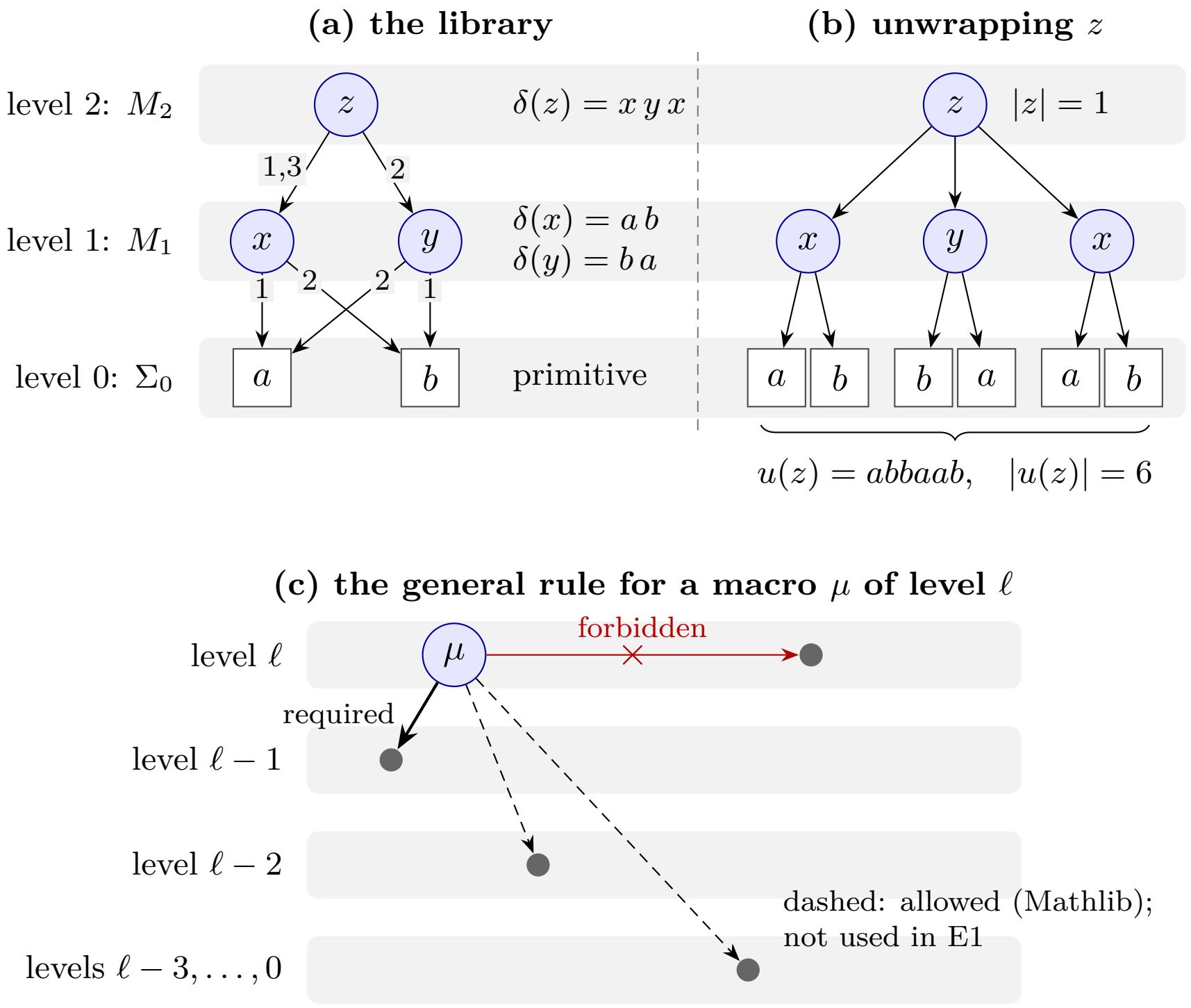

\Cref{fig:library} draws the levels of a macro library
(\cref{def:library}) as horizontal bands.

Equivalently, the map $u$ of \cref{def:unwrap} is the unique monoid
homomorphism $\Sigma^*\to\Sigma_0^*$ that fixes the primitives and satisfies
$u(\mu)=u(\delta(\mu))$.

\paragraph{Example.}
Let $\Sigma_0=\{a,b\}$, $M_1=\{x,y\}$ with $\delta(x)=ab$ and $\delta(y)=ba$,
and $M_2=\{z\}$ with $\delta(z)=xyx$ (\cref{fig:library}(a)). Then, as drawn in \cref{fig:library}(b),
\[
  u(z)=u(x)\,u(y)\,u(x)=ab\,ba\,ab=abbaab .
\]
The one-symbol string $z$ has wrapped length $1$ and unwrapped length $6$,
and the string $zz$ has wrapped length $2$ and unwrapped length $12$.

\paragraph{Relation to Mathlib.}
In Mathlib, the primitives are the basic objects of Lean's core (the core
library and the universe sorts, following \citet{aksenov2026compression}),
the macros are the declarations, and $\delta(\mu)$ records which
declarations the statement and proof of $\mu$ refer to, and how often. The
unwrapped length is computed by the recursion of \cref{def:unwrap}, as the
sum over the references of $\mu$ of their unwrapped lengths, counted with
multiplicity. We measure wrapped length in Lean source tokens. An automation command
such as \texttt{simp} can produce many internal references from a single
source token.

\subsection{The exponential-growth groups}

\paragraph{The Baumslag--Solitar group $BS(1,2)$.}
This is the group with presentation
$BS(1,2)=\langle a,t\mid tat^{-1}=a^2\rangle$: conjugating $a$ by $t$ squares
it. To represent this group by affine maps of the real line, let
$a$ and $t$ act by
\[
  a:\ x\mapsto x+1,\qquad t:\ x\mapsto 2x .
\]
Then $tat^{-1}$ maps $x$ to $2(x/2+1)=x+2$, which is $a^2$, so the relation
holds; in fact this representation is faithful, i.e.\ $BS(1,2)$ is
isomorphic to the group generated by these two maps. Every element is
therefore an affine map
\[
  g:\ x\mapsto 2^kx+q,\qquad k\in\Z,\quad q\in\Z[1/2],
\]
where $\Z[1/2]$ denotes the dyadic rationals $r/2^v$ ($r\in\Z$,
$v\ge0$). We write $g=(k,q)$, or equivalently
$g=\left(\begin{smallmatrix}2^k&q\\0&1\end{smallmatrix}\right)$; the product
is $(k,q)\cdot(k',q')=(k+k',\,q+2^kq')$, and $BS(1,2)\cong\Z[1/2]\rtimes\Z$
with $\Z$ acting by multiplication by $2$. Multiplying on the right by a
generator acts as
\[
  (k,q)\cdot t^{\pm1}=(k\pm1,\,q),\qquad (k,q)\cdot a^{\pm1}=(k,\,q\pm2^k).
\]
Hence for a word $w=w_1\cdots w_L$, with $\pi_i$ the exponent sum of $t$ in
the prefix $w_1\cdots w_i$ (the number of letters $t$ minus the number of
letters $t^{-1}$; $\pi_0=0$),
\begin{equation}
  \bar w=\Bigl(\pi_L,\ \sum_{i:\,w_i=a^{\pm1}}\pm2^{\pi_{i-1}}\Bigr).
  \label{eq:bs}
\end{equation}
For example, $a\,t\,a$ represents $(1,1+2)=(1,3)$, i.e.\ $x\mapsto2x+3$, and
$t^{-1}a$ represents $(-1,1/2)$. Our normal form writes $k$ and $q=r/2^v$ in
lowest terms as the tokens $k\,|\,r/v$ (numerator $r$, exponent $v$) (\cref{app:generators}).

By \eqref{eq:bs}, $q$ is a sum of signed powers of two whose exponents are
running sums of the $t$-letters, which is why computing it requires exact
arithmetic on numbers whose binary expansion grows with $L$
(\cref{sec:growth}). The group has exponential
growth: the $2^r$ words $a^{\varepsilon_0}ta^{\varepsilon_1}t\cdots
a^{\varepsilon_{r-1}}t$ with $\varepsilon_i\in\{0,1\}$ have length at most
$2r$ and represent the distinct elements
$(r,\sum_i\varepsilon_i2^i)$, so $|B(2r)|\ge2^r$. It is solvable (its
translations $\{(0,q)\}$ form an abelian normal subgroup with abelian
quotient $\Z$) but not virtually nilpotent, and it is finitely presented,
with the single relation above. Its abelianization is $\Z$, given by
$k$, because in an abelian group the relation $tat^{-1}=a^2$ becomes $a=2a$,
i.e.\ $a=0$.

\paragraph{The free group $F_2$.}
The free group on two generators $a,b$ is the group in which no relations
hold among $a,b,a^{-1},b^{-1}$ other than those forced by the group axioms.
Formally, call a word \emph{freely reduced} if it contains no adjacent pair
$ss^{-1}$ with $s\in\{a,b,a^{-1},b^{-1}\}$. Every word can be brought to a
freely reduced word by repeatedly deleting such pairs (\emph{free
reduction}), and the result does not depend on the order of deletions. The
elements of $F_2$ are the freely reduced words, the product of two elements
is their concatenation followed by free reduction, and the identity is the
empty word. Two words represent the same element exactly when they have the
same free reduction. For example, $a\,b\,b^{-1}\,a^{-1}\,b$ reduces to $b$, and
$aba^{-1}b^{-1}$ is already reduced and therefore a non-trivial element.
Our normal form is the reduced word itself, one token per letter, or the
symbol \texttt{e} for the empty word.

Free reduction is computed by a single left-to-right scan with a stack: push
each letter, unless it is the inverse of the letter on top of the stack, in
which case pop. The answer is the final stack, whose length is the distance
of $\bar w$ from $e$. For a random word this distance grows linearly, since
when the stack is nonempty, the next letter extends the reduced word
with probability $3/4$ and shortens it with probability $1/4$. At the
empty stack, the next letter always increases its length. The length
therefore grows at rate $3/4-1/4=1/2$ per letter, and a random word of
length $L$ typically has a normal form of about $L/2$ letters.
The growth is exponential, since there are $4\cdot3^{r-1}$ reduced words of length
$r\ge1$, so $|B(r)|=2\cdot3^r-1$. The abelianization is $\Z^2$, given by the
exponent sums of $a$ and of $b$, and the subgroup $\gamma_2F_2$ consists of
the elements with both exponent sums zero; its shortest non-trivial
elements are commutators such as $aba^{-1}b^{-1}$, of length $4$. Every group
generated by two elements is a quotient of $F_2$.

\paragraph{The lamplighter group.}
Consider an infinite street with a lamp at every integer position
$x\in\Z$, each either on or off, and a lamplighter standing at one of the
positions. A \emph{configuration} is a pair $(f,n)$, where
$f:\Z\to\Z_2=\{0,1\}$ records which lamps are on ($f(x)=1$ means lit) and is
nonzero at only finitely many positions, and $n\in\Z$ is the position of the
lamplighter (the \emph{cursor}). The lamplighter group $\Z_2\wr\Z$ is the
set of these pairs with the product
\[
  (f,n)\cdot(f',n')=(f+\tau_nf',\;n+n'),\qquad (\tau_nf')(x)=f'(x-n),
\]
where $+$ is addition modulo $2$ at each position. In words, to multiply by
$(f',n')$ one performs the instructions $(f',n')$ \emph{relative to the
current cursor}: toggle the lamps that $f'$ lights, shifted so that its
origin sits at the cursor, and then move the cursor by $n'$. The identity is
$(0,0)$: all lamps off and the cursor at $0$. Algebraically, $\Z_2\wr\Z$ is
the semidirect product $\bigl(\bigoplus_{x\in\Z}\Z_2\bigr)\rtimes\Z$, in which
$\Z$ acts on the lamps by translation; the symbol $\wr$ (``wreath
product'') denotes this construction. The group is generated by
\begin{align*}
  t&=(0,1) &&\text{(move the cursor one step to the right)},\\
  a&=(\delta_0,0) &&\text{(toggle the lamp at the cursor)},
\end{align*}
where $\delta_0$ is the configuration with only the lamp at $0$ lit.
Indeed, $(f,n)\cdot t=(f,n+1)$ and $(f,n)\cdot a=(f+\delta_n,n)$. Since
$a^2=e$, the letters $a$ and $a^{-1}$ act in the same way. For example, the
word $a\,t\,a\,t^{-1}$ lights the lamp at $0$, moves to $1$, lights the lamp
there, and returns, so it represents the configuration with lamps $0$ and $1$
lit and the cursor at $0$; the word $t\,a\,t^{-1}\,a\,t\,a\,t^{-1}\,a$ toggles
each of these lamps twice and represents $e$. Our normal form of an element
lists the cursor position followed by the sorted positions of the lit lamps
(\cref{app:generators}).

Three properties matter in this paper. First, the group has
\emph{exponential growth}: for each of the $2^r$ subsets of
$\{0,\dots,r-1\}$ there is a word of length at most $3r$ that lights exactly
that subset (walk to the right, toggling where needed, and walk back), so
$|B(3r)|\ge2^r$. Second, it is \emph{solvable but not nilpotent}, so its
lower central series does not reach $\{e\}$ and it has no nilpotency class;
moreover, it is \emph{not finitely presented}: the relations
$a^2=e$ and $[t^iat^{-i},a]=e$ for all $i\in\Z$ (lamps at different positions
commute) define it, but no finite subset of them suffices. Third, its
abelianization records only the cursor position and the parity of the number
of lit lamps, $(f,n)\mapsto\bigl(n,\sum_xf(x)\bmod2\bigr)\in\Z\times\Z_2$.
As noted in \cref{sec:growth}, the element a word represents is computed by a
left-to-right scan that updates the cursor and the set of lit lamps; the
circuit complexity of this computation is discussed in \cref{app:circuits}.

\begin{figure}[!htbp]
\centering
\begin{minipage}[b]{0.27\linewidth}\centering
\begin{tikzpicture}
\draw[gray!40] (-1.26,-1.26) -- (-1.26,1.26);
\draw[gray!40] (-1.26,-1.26) -- (1.26,-1.26);
\draw[gray!40] (-0.84,-1.26) -- (-0.84,1.26);
\draw[gray!40] (-1.26,-0.84) -- (1.26,-0.84);
\draw[gray!40] (-0.42,-1.26) -- (-0.42,1.26);
\draw[gray!40] (-1.26,-0.42) -- (1.26,-0.42);
\draw[gray!40] (0.00,-1.26) -- (0.00,1.26);
\draw[gray!40] (-1.26,0.00) -- (1.26,0.00);
\draw[gray!40] (0.42,-1.26) -- (0.42,1.26);
\draw[gray!40] (-1.26,0.42) -- (1.26,0.42);
\draw[gray!40] (0.84,-1.26) -- (0.84,1.26);
\draw[gray!40] (-1.26,0.84) -- (1.26,0.84);
\draw[gray!40] (1.26,-1.26) -- (1.26,1.26);
\draw[gray!40] (-1.26,1.26) -- (1.26,1.26);
\fill[gray!60] (-1.26,-1.26) circle (1.0pt);
\fill[gray!60] (-1.26,-0.84) circle (1.0pt);
\fill[gray!60] (-1.26,-0.42) circle (1.0pt);
\fill[gray!60] (-1.26,0.00) circle (1.0pt);
\fill[gray!60] (-1.26,0.42) circle (1.0pt);
\fill[gray!60] (-1.26,0.84) circle (1.0pt);
\fill[gray!60] (-1.26,1.26) circle (1.0pt);
\fill[gray!60] (-0.84,-1.26) circle (1.0pt);
\fill[gray!60] (-0.84,-0.84) circle (1.0pt);
\fill[gray!60] (-0.84,-0.42) circle (1.0pt);
\fill[blue!60!black] (-0.84,0.00) circle (1.6pt);
\fill[gray!60] (-0.84,0.42) circle (1.0pt);
\fill[gray!60] (-0.84,0.84) circle (1.0pt);
\fill[gray!60] (-0.84,1.26) circle (1.0pt);
\fill[gray!60] (-0.42,-1.26) circle (1.0pt);
\fill[gray!60] (-0.42,-0.84) circle (1.0pt);
\fill[blue!60!black] (-0.42,-0.42) circle (1.6pt);
\fill[blue!60!black] (-0.42,0.00) circle (1.6pt);
\fill[blue!60!black] (-0.42,0.42) circle (1.6pt);
\fill[gray!60] (-0.42,0.84) circle (1.0pt);
\fill[gray!60] (-0.42,1.26) circle (1.0pt);
\fill[gray!60] (0.00,-1.26) circle (1.0pt);
\fill[blue!60!black] (0.00,-0.84) circle (1.6pt);
\fill[blue!60!black] (0.00,-0.42) circle (1.6pt);
\fill[blue!60!black] (0.00,0.00) circle (1.6pt);
\fill[blue!60!black] (0.00,0.42) circle (1.6pt);
\fill[blue!60!black] (0.00,0.84) circle (1.6pt);
\fill[gray!60] (0.00,1.26) circle (1.0pt);
\fill[gray!60] (0.42,-1.26) circle (1.0pt);
\fill[gray!60] (0.42,-0.84) circle (1.0pt);
\fill[blue!60!black] (0.42,-0.42) circle (1.6pt);
\fill[blue!60!black] (0.42,0.00) circle (1.6pt);
\fill[blue!60!black] (0.42,0.42) circle (1.6pt);
\fill[gray!60] (0.42,0.84) circle (1.0pt);
\fill[gray!60] (0.42,1.26) circle (1.0pt);
\fill[gray!60] (0.84,-1.26) circle (1.0pt);
\fill[gray!60] (0.84,-0.84) circle (1.0pt);
\fill[gray!60] (0.84,-0.42) circle (1.0pt);
\fill[blue!60!black] (0.84,0.00) circle (1.6pt);
\fill[gray!60] (0.84,0.42) circle (1.0pt);
\fill[gray!60] (0.84,0.84) circle (1.0pt);
\fill[gray!60] (0.84,1.26) circle (1.0pt);
\fill[gray!60] (1.26,-1.26) circle (1.0pt);
\fill[gray!60] (1.26,-0.84) circle (1.0pt);
\fill[gray!60] (1.26,-0.42) circle (1.0pt);
\fill[gray!60] (1.26,0.00) circle (1.0pt);
\fill[gray!60] (1.26,0.42) circle (1.0pt);
\fill[gray!60] (1.26,0.84) circle (1.0pt);
\fill[gray!60] (1.26,1.26) circle (1.0pt);
\draw[blue!60!black, thick, dashed] (0,0.84) -- (0.84,0) -- (0,-0.84) -- (-0.84,0) -- cycle;
\node[font=\scriptsize] at (0,-1.62) {$|B(2)|=13$};
\end{tikzpicture}\\[2pt]
{\small (a) $\Z^2$: polynomial}
\end{minipage}\hfill
\begin{minipage}[b]{0.3\linewidth}\centering
\begin{tikzpicture}[scale=0.92]
\draw[blue!60!black, line width=0.9pt] (0.000,0.000) -- (1.250,0.000);
\draw[blue!60!black, line width=0.7pt] (1.250,0.000) -- (1.845,0.000);
\draw[blue!60!black, line width=0.5pt] (1.845,0.000) -- (2.129,0.000);
\draw[orange!80!black, line width=0.5pt] (1.845,0.000) -- (1.845,0.283);
\draw[orange!80!black, line width=0.5pt] (1.845,0.000) -- (1.845,-0.283);
\draw[orange!80!black, line width=0.7pt] (1.250,0.000) -- (1.250,0.595);
\draw[blue!60!black, line width=0.5pt] (1.250,0.595) -- (1.533,0.595);
\draw[blue!60!black, line width=0.5pt] (1.250,0.595) -- (0.967,0.595);
\draw[orange!80!black, line width=0.5pt] (1.250,0.595) -- (1.250,0.879);
\draw[orange!80!black, line width=0.7pt] (1.250,0.000) -- (1.250,-0.595);
\draw[blue!60!black, line width=0.5pt] (1.250,-0.595) -- (1.533,-0.595);
\draw[blue!60!black, line width=0.5pt] (1.250,-0.595) -- (0.967,-0.595);
\draw[orange!80!black, line width=0.5pt] (1.250,-0.595) -- (1.250,-0.879);
\draw[blue!60!black, line width=0.9pt] (0.000,0.000) -- (-1.250,0.000);
\draw[blue!60!black, line width=0.7pt] (-1.250,0.000) -- (-1.845,0.000);
\draw[blue!60!black, line width=0.5pt] (-1.845,0.000) -- (-2.129,0.000);
\draw[orange!80!black, line width=0.5pt] (-1.845,0.000) -- (-1.845,0.283);
\draw[orange!80!black, line width=0.5pt] (-1.845,0.000) -- (-1.845,-0.283);
\draw[orange!80!black, line width=0.7pt] (-1.250,0.000) -- (-1.250,0.595);
\draw[blue!60!black, line width=0.5pt] (-1.250,0.595) -- (-0.967,0.595);
\draw[blue!60!black, line width=0.5pt] (-1.250,0.595) -- (-1.533,0.595);
\draw[orange!80!black, line width=0.5pt] (-1.250,0.595) -- (-1.250,0.879);
\draw[orange!80!black, line width=0.7pt] (-1.250,0.000) -- (-1.250,-0.595);
\draw[blue!60!black, line width=0.5pt] (-1.250,-0.595) -- (-0.967,-0.595);
\draw[blue!60!black, line width=0.5pt] (-1.250,-0.595) -- (-1.533,-0.595);
\draw[orange!80!black, line width=0.5pt] (-1.250,-0.595) -- (-1.250,-0.879);
\draw[orange!80!black, line width=0.9pt] (0.000,0.000) -- (0.000,1.250);
\draw[blue!60!black, line width=0.7pt] (0.000,1.250) -- (0.595,1.250);
\draw[blue!60!black, line width=0.5pt] (0.595,1.250) -- (0.879,1.250);
\draw[orange!80!black, line width=0.5pt] (0.595,1.250) -- (0.595,1.533);
\draw[orange!80!black, line width=0.5pt] (0.595,1.250) -- (0.595,0.967);
\draw[blue!60!black, line width=0.7pt] (0.000,1.250) -- (-0.595,1.250);
\draw[blue!60!black, line width=0.5pt] (-0.595,1.250) -- (-0.879,1.250);
\draw[orange!80!black, line width=0.5pt] (-0.595,1.250) -- (-0.595,1.533);
\draw[orange!80!black, line width=0.5pt] (-0.595,1.250) -- (-0.595,0.967);
\draw[orange!80!black, line width=0.7pt] (0.000,1.250) -- (0.000,1.845);
\draw[blue!60!black, line width=0.5pt] (0.000,1.845) -- (0.283,1.845);
\draw[blue!60!black, line width=0.5pt] (0.000,1.845) -- (-0.283,1.845);
\draw[orange!80!black, line width=0.5pt] (0.000,1.845) -- (0.000,2.129);
\draw[orange!80!black, line width=0.9pt] (0.000,0.000) -- (0.000,-1.250);
\draw[blue!60!black, line width=0.7pt] (0.000,-1.250) -- (0.595,-1.250);
\draw[blue!60!black, line width=0.5pt] (0.595,-1.250) -- (0.879,-1.250);
\draw[orange!80!black, line width=0.5pt] (0.595,-1.250) -- (0.595,-0.967);
\draw[orange!80!black, line width=0.5pt] (0.595,-1.250) -- (0.595,-1.533);
\draw[blue!60!black, line width=0.7pt] (0.000,-1.250) -- (-0.595,-1.250);
\draw[blue!60!black, line width=0.5pt] (-0.595,-1.250) -- (-0.879,-1.250);
\draw[orange!80!black, line width=0.5pt] (-0.595,-1.250) -- (-0.595,-0.967);
\draw[orange!80!black, line width=0.5pt] (-0.595,-1.250) -- (-0.595,-1.533);
\draw[orange!80!black, line width=0.7pt] (0.000,-1.250) -- (0.000,-1.845);
\draw[blue!60!black, line width=0.5pt] (0.000,-1.845) -- (0.283,-1.845);
\draw[blue!60!black, line width=0.5pt] (0.000,-1.845) -- (-0.283,-1.845);
\draw[orange!80!black, line width=0.5pt] (0.000,-1.845) -- (0.000,-2.129);
\fill[black] (0.000,0.000) circle (1.6pt);
\fill[black] (1.250,0.000) circle (1.3pt);
\fill[black] (1.845,0.000) circle (1.0pt);
\fill[gray] (2.129,0.000) circle (0.7pt);
\fill[gray] (1.845,0.283) circle (0.7pt);
\fill[gray] (1.845,-0.283) circle (0.7pt);
\fill[black] (1.250,0.595) circle (1.0pt);
\fill[gray] (1.533,0.595) circle (0.7pt);
\fill[gray] (0.967,0.595) circle (0.7pt);
\fill[gray] (1.250,0.879) circle (0.7pt);
\fill[black] (1.250,-0.595) circle (1.0pt);
\fill[gray] (1.533,-0.595) circle (0.7pt);
\fill[gray] (0.967,-0.595) circle (0.7pt);
\fill[gray] (1.250,-0.879) circle (0.7pt);
\fill[black] (-1.250,0.000) circle (1.3pt);
\fill[black] (-1.845,0.000) circle (1.0pt);
\fill[gray] (-2.129,0.000) circle (0.7pt);
\fill[gray] (-1.845,0.283) circle (0.7pt);
\fill[gray] (-1.845,-0.283) circle (0.7pt);
\fill[black] (-1.250,0.595) circle (1.0pt);
\fill[gray] (-0.967,0.595) circle (0.7pt);
\fill[gray] (-1.533,0.595) circle (0.7pt);
\fill[gray] (-1.250,0.879) circle (0.7pt);
\fill[black] (-1.250,-0.595) circle (1.0pt);
\fill[gray] (-0.967,-0.595) circle (0.7pt);
\fill[gray] (-1.533,-0.595) circle (0.7pt);
\fill[gray] (-1.250,-0.879) circle (0.7pt);
\fill[black] (0.000,1.250) circle (1.3pt);
\fill[black] (0.595,1.250) circle (1.0pt);
\fill[gray] (0.879,1.250) circle (0.7pt);
\fill[gray] (0.595,1.533) circle (0.7pt);
\fill[gray] (0.595,0.967) circle (0.7pt);
\fill[black] (-0.595,1.250) circle (1.0pt);
\fill[gray] (-0.879,1.250) circle (0.7pt);
\fill[gray] (-0.595,1.533) circle (0.7pt);
\fill[gray] (-0.595,0.967) circle (0.7pt);
\fill[black] (0.000,1.845) circle (1.0pt);
\fill[gray] (0.283,1.845) circle (0.7pt);
\fill[gray] (-0.283,1.845) circle (0.7pt);
\fill[gray] (0.000,2.129) circle (0.7pt);
\fill[black] (0.000,-1.250) circle (1.3pt);
\fill[black] (0.595,-1.250) circle (1.0pt);
\fill[gray] (0.879,-1.250) circle (0.7pt);
\fill[gray] (0.595,-0.967) circle (0.7pt);
\fill[gray] (0.595,-1.533) circle (0.7pt);
\fill[black] (-0.595,-1.250) circle (1.0pt);
\fill[gray] (-0.879,-1.250) circle (0.7pt);
\fill[gray] (-0.595,-0.967) circle (0.7pt);
\fill[gray] (-0.595,-1.533) circle (0.7pt);
\fill[black] (0.000,-1.845) circle (1.0pt);
\fill[gray] (0.283,-1.845) circle (0.7pt);
\fill[gray] (-0.283,-1.845) circle (0.7pt);
\fill[gray] (0.000,-2.129) circle (0.7pt);
\node[font=\scriptsize] at (0,-2.5) {$|B(3)|=53$};
\end{tikzpicture}\\[2pt]
{\small (b) $F_2$: exponential}
\end{minipage}\hfill
\begin{minipage}[b]{0.38\linewidth}\centering
\begin{tikzpicture}
\node[anchor=east, font=\scriptsize] at (-2.75,-0.00) {$e$};
\draw[fill=white] (-1.00,-0.00) circle (0.13);
\draw[fill=white] (-0.50,-0.00) circle (0.13);
\draw[fill=white] (0.00,-0.00) circle (0.13);
\draw[fill=white] (0.50,-0.00) circle (0.13);
\draw[fill=white] (1.00,-0.00) circle (0.13);
\draw[fill=white] (1.50,-0.00) circle (0.13);
\fill[red!70!black] (0.00,-0.20) -- ++(-0.09,-0.15) -- ++(0.18,0) -- cycle;
\node[anchor=east, font=\scriptsize] at (-2.75,-0.62) {$a$};
\draw[fill=white] (-1.00,-0.62) circle (0.13);
\draw[fill=white] (-0.50,-0.62) circle (0.13);
\draw[fill=yellow!80!orange] (0.00,-0.62) circle (0.13);
\draw[fill=white] (0.50,-0.62) circle (0.13);
\draw[fill=white] (1.00,-0.62) circle (0.13);
\draw[fill=white] (1.50,-0.62) circle (0.13);
\fill[red!70!black] (0.00,-0.82) -- ++(-0.09,-0.15) -- ++(0.18,0) -- cycle;
\node[anchor=east, font=\scriptsize] at (-2.75,-1.24) {$at$};
\draw[fill=white] (-1.00,-1.24) circle (0.13);
\draw[fill=white] (-0.50,-1.24) circle (0.13);
\draw[fill=yellow!80!orange] (0.00,-1.24) circle (0.13);
\draw[fill=white] (0.50,-1.24) circle (0.13);
\draw[fill=white] (1.00,-1.24) circle (0.13);
\draw[fill=white] (1.50,-1.24) circle (0.13);
\fill[red!70!black] (0.50,-1.44) -- ++(-0.09,-0.15) -- ++(0.18,0) -- cycle;
\node[anchor=east, font=\scriptsize] at (-2.75,-1.86) {$ata$};
\draw[fill=white] (-1.00,-1.86) circle (0.13);
\draw[fill=white] (-0.50,-1.86) circle (0.13);
\draw[fill=yellow!80!orange] (0.00,-1.86) circle (0.13);
\draw[fill=yellow!80!orange] (0.50,-1.86) circle (0.13);
\draw[fill=white] (1.00,-1.86) circle (0.13);
\draw[fill=white] (1.50,-1.86) circle (0.13);
\fill[red!70!black] (0.50,-2.06) -- ++(-0.09,-0.15) -- ++(0.18,0) -- cycle;
\node[anchor=east, font=\scriptsize] at (-2.75,-2.48) {$ata\,t^{-1}$};
\draw[fill=white] (-1.00,-2.48) circle (0.13);
\draw[fill=white] (-0.50,-2.48) circle (0.13);
\draw[fill=yellow!80!orange] (0.00,-2.48) circle (0.13);
\draw[fill=yellow!80!orange] (0.50,-2.48) circle (0.13);
\draw[fill=white] (1.00,-2.48) circle (0.13);
\draw[fill=white] (1.50,-2.48) circle (0.13);
\fill[red!70!black] (0.00,-2.68) -- ++(-0.09,-0.15) -- ++(0.18,0) -- cycle;
\foreach \p in {-2,...,3} \node[font=\tiny, gray] at (0.5*\p,0.32) {$\p$};
\end{tikzpicture}\\[2pt]
{\small (c) $\Z_2\wr\Z$: reading the word $a\,t\,a\,t^{-1}$}
\end{minipage}
\caption{Growth of three groups. (a)~The Cayley graph of $\Z^2$ (vertices:
elements; edges: multiplication by a generator). The ball $B(2)$ of
elements within word length $2$ (filled, inside the dashed diamond) has
$2r^2+2r+1=13$ elements ($r=2$); the growth is polynomial of degree $2$. (b)~The Cayley
graph of $F_2$ is a tree (edges for $a^{\pm1}$ in blue, for $b^{\pm1}$ in
orange, drawn shorter at each step), and $B(3)$ already has $2\cdot3^3-1=53$
elements; the growth is exponential. (c)~The lamplighter group: lamps at the
integer positions (lit lamps in yellow) and a cursor (triangle). Each row
shows the configuration after reading one more letter: $a$ toggles the lamp
at the cursor, $t^{\pm1}$ moves the cursor. Every subset of lamps can be
lit, so the growth is exponential.}
\label{fig:cayley}
\end{figure}
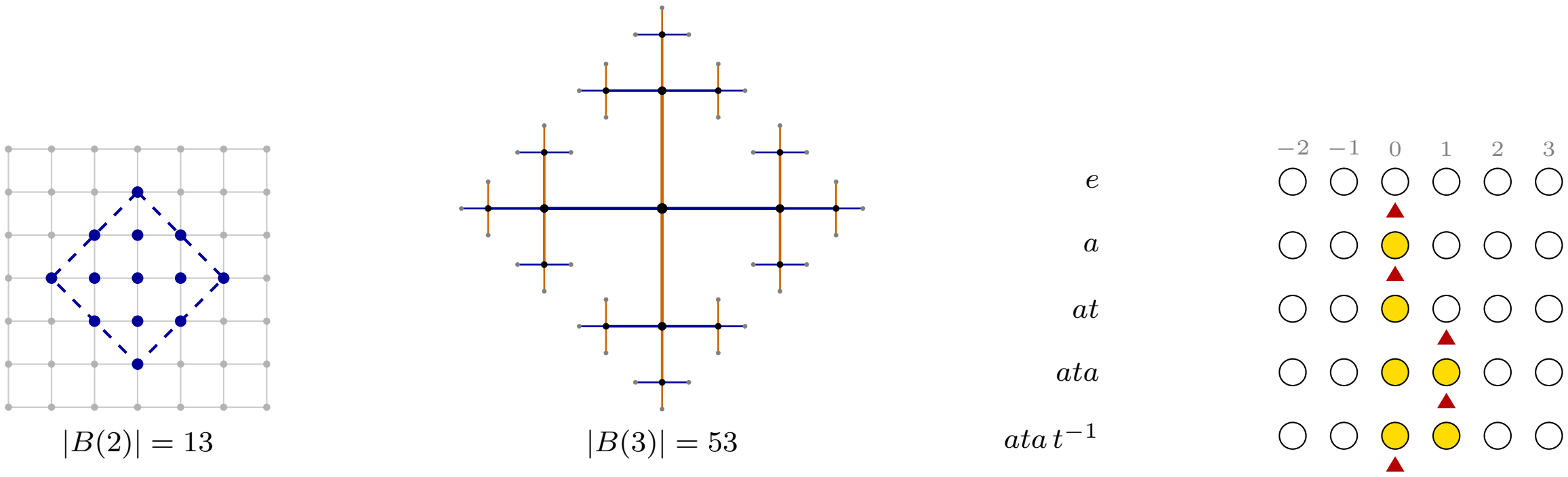

\subsection{Coordinates, growth and random walks}
\label{app:walks}

\paragraph{Typical size of a weight-$k$ coordinate.}
For a random word of length $L$, a weight-$k$ coordinate of $\UT_n(\Z)$ has typical size
$L^{k/2}$. Indeed, the letters are independent and each $\varepsilon^{(j)}_p$
has mean zero, so in \eqref{eq:iterated} two terms with different position
tuples $(p_1,\dots,p_k)$ are uncorrelated, because some position occurs in
only one of them and its factor averages to zero. The variance of the sum is
therefore the sum of the variances of its terms. There are $\binom Lk$ terms,
each with variance $(n-1)^{-k}$, so the coordinate has mean $0$ and standard
deviation $\binom Lk^{1/2}(n-1)^{-k/2}\asymp L^{k/2}$ for fixed $k$ and $n$.

\paragraph{Weights in the Bass--Guivarc'h formula.}
In \eqref{eq:bass}, the weight-$k$ layer contributes its rank multiplied by
$k$, because a weight-$k$ coordinate of an element of word length $r$ can be
of order $r^k$.

\paragraph{Random walks and return probabilities.}
Let $\phi$ be the image in $G$ of the uniform distribution on the
alphabet $A$ (for $\Z_2\wr\Z$ a step flips the lamp with probability
$1/2$); $\phi$ is symmetric. The element
represented by a random word of length $L$, i.e.\ the position of the simple
random walk after $L$ steps (\cref{sec:growth}), is distributed according to the
$L$-fold convolution $p_L=\phi^{*L}$, where
$(\phi_1*\phi_2)(g)=\sum_{h\in G}\phi_1(h)\,\phi_2(h^{-1}g)$. The return probability
$p_{2L}(e)$ satisfies
$p_{2L}(e)\asymp L^{-d/2}$ for polynomial growth of degree $d$
\citep{varopoulos1992analysis};
$p_{2L}(e)=\exp(-\Theta(L^{1/3}))$ for $BS(1,2)$ and $\Z_2\wr\Z$
\citep{pittet2002wreath,pittet2003solvable}; and
$p_{2L}(e)\asymp\rho^{2L}L^{-3/2}$ for $F_2$, an exponential decay, where
$\rho=\sqrt3/2$ is the spectral radius \citep{kesten1959symmetric} (for the local
limit theorem see \citet{woess2000random}).

Heuristically, for a nilpotent group, the weight-$k$ coordinates of the endpoint are spread over about
$L^{k/2}$ values each (see above), so the endpoint is spread over about
$\prod_k(L^{k/2})^{\operatorname{rank}(\gamma_k/\gamma_{k+1})}=L^{d/2}$
elements, and the chance of hitting any one of them, in particular $e$, is
about $L^{-d/2}$. For the lamplighter group, a walk returns to $e$ only if
the cursor returns to $0$ and every lamp it has visited is off. One way to achieve this is to stay for all $L$ steps within an interval of $R$
positions, which has probability about $e^{-cL/R^2}$, and then to find all
lamps in that interval off, which has probability about $2^{-R}$. The best
compromise is $R\asymp L^{1/3}$, giving $\exp(-\Theta(L^{1/3}))$; the cited
results show that this is the true order, and that $BS(1,2)$ behaves in the
same way. For $F_2$ the distance from $e$ drifts upward at speed $1/2$ (see the
description of $F_2$ above), and a return requires the walk to work against this drift for the whole
time, which is exponentially unlikely.

\subsection{Circuit classes}
\label{app:circuits}
Some hypotheses refer to the computational complexity of the word problem,
viewed as the problem of deciding whether a word of length $n$ represents
$e$. Circuit complexity measures how much parallel computation a problem
needs. A problem is solved by a \emph{family of Boolean circuits}
$(C_n)_{n\ge1}$ if $C_n$ takes the encoding of an input of length $n$ (a
fixed number of bits per letter) and outputs the answer. The classes we use
require the size of $C_n$ (its number of gates) to be polynomial in $n$ and
restrict its depth (the length of the longest path from an input to the
output, i.e.\ the number of sequential steps) and its gate types:
\begin{itemize}
  \item $\mathrm{ACC}^0$: constant depth; AND and OR gates with any
  number of inputs, NOT gates, and gates that test whether the number of true inputs is
  divisible by a fixed $m$.
  \item $\mathrm{TC}^0$: constant depth; in addition to the gates of $\mathrm{ACC}^0$, \emph{majority} gates,
  which output true when more than half of their inputs are true. Such gates
  can count, add and compare numbers in constant depth, which is why
  iterated sums such as \eqref{eq:iterated} are computable in
  $\mathrm{TC}^0$ for fixed $k$.
  \item $\mathrm{NC}^1$: depth $O(\log n)$, with AND and OR gates of
  two inputs and NOT gates.
\end{itemize}
These classes satisfy $\mathrm{ACC}^0\subseteq\mathrm{TC}^0\subseteq\mathrm{NC}^1$, and it is
widely believed but unproven that $\mathrm{TC}^0\ne\mathrm{NC}^1$.
A family is \emph{uniform} if the circuit $C_n$ can
be produced from $n$ by a simple algorithm, which excludes circuits that
encode arbitrary information for each $n$. We also
mention the class $\mathrm{LSPACE}$ (often written $\mathrm{L}$) of problems solvable by an algorithm that uses
only $O(\log n)$ bits of working memory; it contains uniform $\mathrm{NC}^1$. A
problem is \emph{$\mathrm{NC}^1$-hard} if every problem in $\mathrm{NC}^1$
can be reduced to it by a simple transformation of the input (computable
in $\mathrm{AC}^0$, constant depth without counting gates), and
\emph{$\mathrm{NC}^1$-complete} if it is moreover in $\mathrm{NC}^1$; such a
problem is among the hardest in $\mathrm{NC}^1$. Barrington's theorem
\citep{barrington1989bounded} states that the word problem of any finite
non-solvable group, such as $A_5$, is $\mathrm{NC}^1$-complete, whereas for
finite solvable groups such as $S_4$ it lies in $\mathrm{ACC}^0$
\citep{barrington1988finite}. Finally, a transformer of fixed
depth whose arithmetic has logarithmic precision can be simulated in uniform
$\mathrm{TC}^0$ \citep{merrill2023parallelism,merrill2024illusion}. If
$\mathrm{TC}^0\ne\mathrm{NC}^1$, such a transformer therefore cannot solve an
$\mathrm{NC}^1$-hard word problem at all lengths.

\paragraph{Word problems of the groups studied.}
The known results are listed in the caption of \cref{tab:groups}. For $F_2$
the word problem is $\mathrm{NC}^1$-hard \citep{robinson1993parallel} and in $\mathrm{LSPACE}$
\citep{lipton1977logspace}, but no completeness result is known
\citep{bartholdi2019alogtime}. For the lamplighter group we give the
elementary argument.

\paragraph{Lamplighter group in $\mathrm{TC}^0$.}
With the generators $t$ and $a$ of \cref{app:background}, for a word $w=w_1\cdots w_L$, the cursor position after the
prefix $w_1\cdots w_i$ is $\pi_i=\#\{j\le i:w_j=t\}-\#\{j\le i:w_j=t^{-1}\}$ (with $\pi_0=0$), a
difference of two counts, computable for all $i$ in parallel in uniform $\mathrm{TC}^0$. The lamp at position $x$ is on iff
$\#\{i:w_i\in\{a,a^{-1}\},\ \pi_{i-1}=x\}$ is odd, again a counting
predicate (equality tests followed by a parity gate); only the $2L+1$
positions $|x|\le L$ can be lit. Finally, $w=_G e$ iff $\pi_L=0$ and every
one of these lamps is off. Each step is a threshold circuit of constant
depth and size polynomial in $L$ whose wiring is given by a simple formula
in $L$, so the family is uniform and the word problem is in uniform $\mathrm{TC}^0$. The same argument gives $\mathrm{TC}^0$ for $A\wr\Z$ with $A$
finite abelian.

\section{Coverage bounds: proofs and coordinate-wise count}
\label{app:coverage}

\subsection{Proofs of the coverage bounds}

The lower bound of \cref{prop:covlb} rests on the following identity.

\begin{proposition}[Collision probability of a random word]
\label{prop:renyi}
Let the step distribution be symmetric, $\phi(s)=\phi(s^{-1})$. Then
\[
  \sum_{g\in G} p_L(g)^2 \;=\; p_{2L}(e).
\]
\end{proposition}

\begin{proof}[Proof of \cref{prop:renyi}]
Since $\phi$ is symmetric, so is $p_L=\phi^{*L}$, i.e.\ $p_L(g)=p_L(g^{-1})$.
Hence
\[
  \sum_g p_L(g)^2=\sum_g p_L(g)\,p_L(g^{-1})=(p_L*p_L)(e)=p_{2L}(e).\qedhere
\]
\end{proof}

Thus two independent random words of length $L$ end at the same
element exactly when the first word followed by the inverse of the second
(a word of length $2L$) returns to $e$. Equivalently, the collision (Rényi-2)
entropy of the endpoint is $H_2(p_L)=-\log p_{2L}(e)$.

\begin{proof}[Proof of \cref{prop:covlb}]
By the Cauchy--Schwarz inequality and \cref{prop:renyi},
\[
  p_{2m}(g)=\sum_hp_m(h)\,p_m(h^{-1}g)
  \le\Bigl(\sum_hp_m(h)^2\Bigr)^{1/2}\Bigl(\sum_hp_m(h^{-1}g)^2\Bigr)^{1/2}
  =p_{2m}(e),
\]
since $h\mapsto h^{-1}g$ is a bijection of $G$; equality holds at $g=e$.
For odd length, $p_{2m+1}(g)=\sum_s\phi(s)\,p_{2m}(s^{-1}g)\le p_{2m}(e)$. A
training set of $N$ examples covers at most $N$ elements, each of test
probability at most $\max_gp_L(g)$, which gives the bound on the accuracy;
setting it to $0.9$ gives the bound on $\Nstar_{\mathrm{cov}}$.
\end{proof}

\begin{remark}[What the bound does not give]
\label{rem:covub}
\Cref{prop:covlb} gives only a lower bound, and collision entropy alone does not
determine how many examples suffice. For example, a distribution with half of its mass on
one element and the other half spread evenly over $M$ elements has
$\sum_gp(g)^2\approx1/4$, yet $90\%$ coverage requires $\Theta(M)$ examples.
For nilpotent groups, two-sided Gaussian estimates for $p_L$ suggest that
the lower bound is attained up to a constant factor, but we do not rely on
this; \cref{sec:groups} evaluates $\Nstar_{\mathrm{cov}}$ directly
(\cref{tab:coverage}).
\end{remark}

\subsection{Coordinate-wise coverage}

For $\UT_n$, a weight-$k$ coordinate has a typical scale of order
$L^{k/2}$ (\cref{app:walks}). For example, the central coordinate $z$
of $H_3$ has scale of order $L$. Multiplying these scales recovers the
heuristic joint count $L^{d/2}$ of \cref{app:walks}. The largest individual scale, $L^{c/2}$ for the
top coordinate, motivates \hyp{H2b}. \Cref{sec:groups} reports
coordinate-wise coverage estimated from samples.

\section{Experimental design: further details}
\label{app:design}

\subsection{E1: description lengths, variants and related models}

\paragraph{Description lengths.}
Writing down the hierarchical library takes
$Km\log_2 k+(D-2)Km\log_2 K+K_{\mathrm{top}}m\log_2 K$ bits for $D\ge2$:
$K$ level-1 definitions of $m$ primitives each, $D-2$ further levels of $K$
definitions of $m$ symbols from an alphabet of size $K$, and
$K_{\mathrm{top}}$ top-level definitions of the same kind. The flat codebook
needs $K_{\mathrm{top}}\,m^D\log_2 k$ bits, one primitive string of length
$m^D$ per codeword. The frequencies $p$ are common to both and are not
counted. For variable-length variants of the generator, unique
decodability is checked with the Sardinas--Patterson algorithm.

\paragraph{Variants.}
The generator can vary the depth $D$, the top-level width $K_{\mathrm{top}}$ and the Zipf exponent $s$.
It also has an abelian variant, in which a sample records only how often each macro was
drawn (a bag of macros), unlike the non-abelian (string) variant of
\cref{sec:e1}, in which the order matters, as in \citet{aksenov2026compression}. This paper reports only the string
variant, and calibration to Mathlib is done for the chain source
(\cref{sec:mathlib}), not for E1.

\paragraph{Relation to the Random Hierarchy Model.}
The Random Hierarchy Model (RHM)
\citep{cagnetta2024rhm,cagnetta2024language,cagnetta2025powerlaw} generates
data from a fixed-shape tree in which each symbol can be rewritten by one of
several equivalent (synonymous) rules chosen at random. Our macros, by contrast, are
deterministic reused substrings that form a directed acyclic graph (as in Mathlib), and our
independent variable is the description length at fixed exact entropy.

\subsection{E2: construction of T-eq examples}

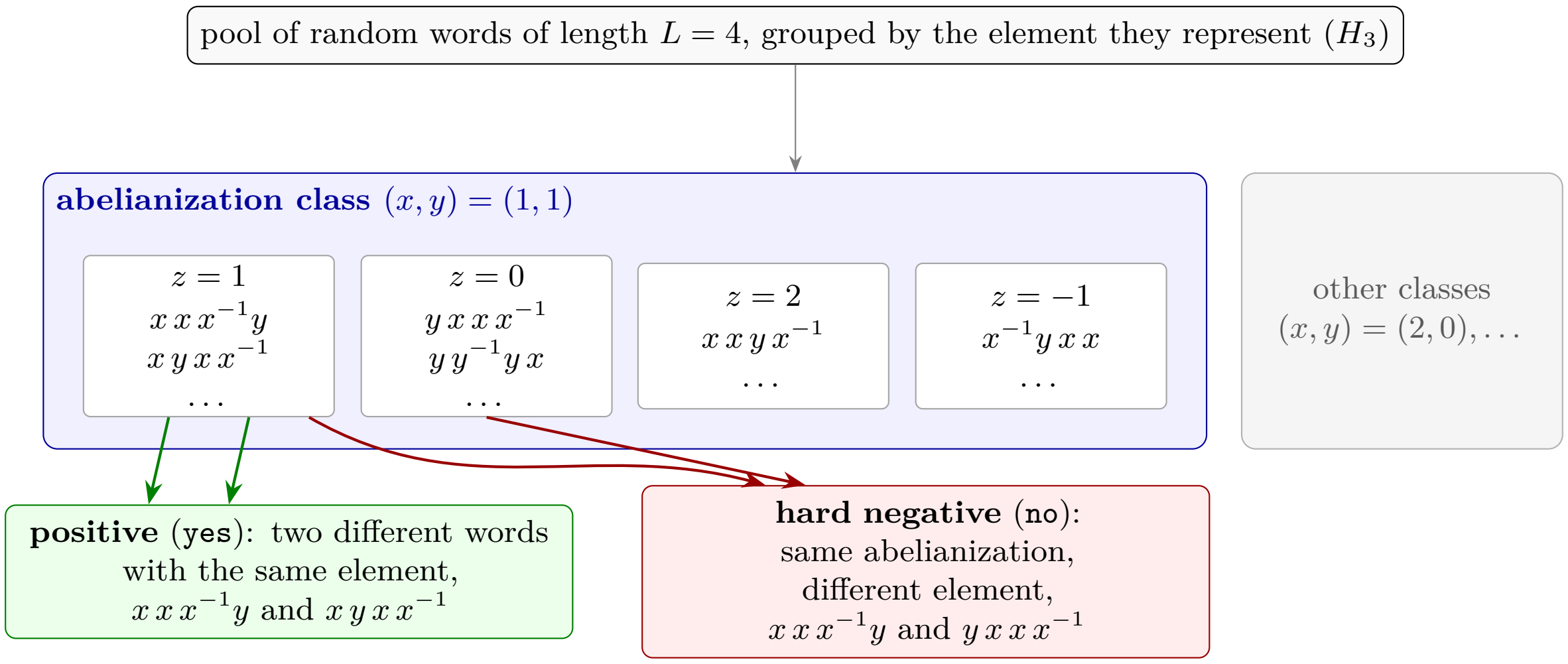
\begin{figure}[!htbp]
\centering
\begin{tikzpicture}[font=\footnotesize, >=Stealth,
  el/.style={draw=gray!70, rounded corners=2pt, fill=white, align=center, inner sep=3pt, minimum width=2.5cm, minimum height=1.45cm},
  wd/.style={font=\scriptsize}]
  \node[draw=blue!60!black, rounded corners=4pt, fill=blue!6, minimum width=11.6cm, minimum height=2.75cm] (cls) at (0,0) {};
  \node[anchor=north west, font=\footnotesize\bfseries, text=blue!60!black] at (cls.north west) {abelianization class $(x,y)=(1,1)$};
  \node[el] (z1) at (-4.15,-0.25) {\textbf{$z=1$}\\[1pt] $x\,x\,x^{-1}y$\\ $x\,y\,x\,x^{-1}$\\ \dots};
  \node[el] (z0) at (-1.38,-0.25) {\textbf{$z=0$}\\[1pt] $y\,x\,x\,x^{-1}$\\ $y\,y^{-1}y\,x$\\ \dots};
  \node[el] (z2) at (1.38,-0.25) {\textbf{$z=2$}\\[1pt] $x\,x\,y\,x^{-1}$\\ \dots};
  \node[el] (zm) at (4.15,-0.25) {\textbf{$z=-1$}\\[1pt] $x^{-1}y\,x\,x$\\ \dots};
  \node[draw=gray!60, rounded corners=4pt, fill=gray!8, minimum width=3.2cm, minimum height=2.75cm, align=center, text=gray!70!black] (oth) at (7.75,0) {other classes\\ $(x,y)=(2,0),\dots$};
  \node[draw, rounded corners=3pt, fill=gray!5, align=center] (pool) at (1.7,2.75)
    {pool of random words of length $L=4$, grouped by the element they represent ($H_3$)};
  \draw[->, gray] (pool.south) -- (cls.north -| pool.south);
  \node[draw=green!50!black, fill=green!8, rounded corners=3pt, align=center, text width=5.4cm] (pos) at (-3.35,-2.6)
    {\textbf{positive} (\texttt{yes}): two different words\\ with the same element, $x\,x\,x^{-1}y$ and $x\,y\,x\,x^{-1}$};
  \draw[->, thick, green!50!black] ([xshift=-0.4cm]z1.south) -- ([xshift=-1.4cm]pos.north);
  \draw[->, thick, green!50!black] ([xshift=0.4cm]z1.south) -- ([xshift=-0.6cm]pos.north);
  \node[draw=red!60!black, fill=red!7, rounded corners=3pt, align=center, text width=5.4cm] (neg) at (3.0,-2.6)
    {\textbf{hard negative} (\texttt{no}): same abelianization,\\ different element, $x\,x\,x^{-1}y$ and $y\,x\,x\,x^{-1}$};
  \draw[->, thick, red!60!black] ([xshift=1.0cm]z1.south) to[out=-30, in=165] ([xshift=-1.6cm]neg.north);
  \draw[->, thick, red!60!black] (z0.south) -- ([xshift=-1.2cm]neg.north);
\end{tikzpicture}
\caption{How T-eq examples are built, for $H_3$ with $L=4$. A large pool of
random words is grouped by element (inner boxes, labeled by the top
coordinate $z$) and by abelianization class (outer box: the exponent sums
$x,y$). A positive pair takes two different words from one element; a hard
negative takes two words from different elements of the same
abelianization class, so the two words have the same exponent sums and can be
told apart only through the order of their letters (here through $z$).
Words are drawn with weights that give both classes the same element
frequencies before rejection (\cref{app:teq}).}
\label{fig:teq}
\end{figure}

Both classes are built from a large pool of random words of length $L$
(\cref{fig:teq}). Positives are drawn uniformly from colliding pairs. To
build a negative we choose an abelianization class and draw two words from
it independently, each word with weight $n_g-1$, where $n_g$ is the number
of pool words representing the same element $g$ as that word. This weight
is the number of colliding pairs, including pairs of identical strings, that
contain the word, so it matches the one-word marginal of a positive pair
drawn from all colliding pairs. The construction then departs from this
candidate distribution in three ways: positives reject pairs of identical
strings; negatives are restricted to abelianization classes that contain at
least two different elements; and negative pairs that represent the same
element are rejected and redrawn, which preferentially removes words whose
element dominates its class. The one-word marginals of the two classes are
therefore not exactly equal, and the one-word control (\cref{sec:teq})
measures how much label information this leaks. The exact procedure is in \cref{app:teq}.

\section{E1: supplementary results}
\label{app:e1supp}

\paragraph{Fitted exponents.}
On the decaying part of the learning curves ($N\le4096$), the fitted
exponents $\alpha$ of $\mathrm{excess}(N)\approx A N^{-\alpha}$ are
smaller for the hierarchical source ($2.05/2.07$, $1.33/1.56$,
$1.45/1.84$ and $1.24/1.44$, hierarchical/flat, for the four configurations
of \cref{tab:e1}).

\paragraph{Correlation- and entropy-based theory.}
A comparison with the theory of
\citet{cagnetta2026deriving} would require their two statistics: the rate at which
correlations between tokens decay with distance, measured by the
operator norm of the covariance matrix of token pairs, and the rate at which
the conditional entropy of the next token decays with context length. We have not yet measured these and leave the comparison open.

\paragraph{Local statistics.}
Building codewords from shared parts also changes the local statistics,
which we measured on long samples of each source
(file \texttt{runs/e1\_local\_stats.md} of the released results). For $(D,K_{\mathrm{top}})=(3,1024)$, in
addition to the conditional entropies given in \cref{sec:e1results}, the $1024$
codewords of the hierarchical source begin with $12$ distinct three-symbol
prefixes, compared with $444$ for the flat source. The block-flat source
has $16$ prefixes, and its description is three times longer than that of
the hierarchical source ($37$k versus $12.6$k bits).

\paragraph{Block-flat control.}
For the library used throughout (generator seed $0$), the block-flat
control (package~9, 2 seeds, same entropy as the other two sources) was run
at $D=3$ and $4$. Measured by $N_2$ (as in \cref{tab:e1}), the hierarchical,
block-flat and flat sources need $3.3$k, $3.9$k and $5.2$k samples for
$(D,K_{\mathrm{top}})=(3,256)$; $6.0$k, $10.5$k and $11.5$k for $(3,1024)$;
$2.1$k, $5.1$k and $6.8$k for $(4,256)$; and $4.3$k, $14.4$k and $23.8$k for
$(4,1024)$. The gap is larger at small $N$. At $N=2^8$ and $(4,1024)$ the
excess losses are $26$, $385$ and $870$ bits. The block-flat conditional
entropy ($1.63$ bits) lies a quarter of the way from the hierarchical
$1.25$ to the flat $2.77$, so the block-flat source does not remove all
local regularities.

\paragraph{Generator seeds.}
With generator seeds $1$ and $2$ for $D=3$, the excess losses at
$N\le2^{10}$ change by about $\pm15\%$, much less than the factor of $4$--$8$
between hierarchical and flat at $N=2^8$. At larger $N$, where all excess
losses are a few bits, the seeds differ more (up to $50\%$ at $N=2^{12}$),
and for $(3,256)$ with seed $1$ the block-flat source is slightly worse than
the flat one ($47.0$ versus $44.4$ bits at $N=2^{10}$).

\paragraph{Frequencies.}
With a more concentrated law over top symbols ($s=1.5$) the gap widens at
intermediate $N$: for $(3,1024)$, $N_2$ is $3.3$k for the hierarchical
source against $26.2$k for the flat one, compared with $6.0$k against
$11.5$k at $s=1$. With a flatter law ($s=0.5$) the gap is large at $N=2^8$
($118$ versus $1068$ bits) but has narrowed by $N_2$ ($6.7$k versus
$10.9$k), because every top symbol is seen early.

\section{Word problems: supplementary results}
\label{app:groupsupp}

\paragraph{Additive model for the abelian groups.}
The additive model \eqref{eq:additive} has 6 parameters and fits the 26
uncensored abelian cells as well as four independent power laws with 8
parameters (rms error $0.10$ versus $0.11$ in $\ln\Nstar$;
$a_d=148,269,422,842$). The fixed cost grows somewhat faster than the number
of generators ($a_d/d=74$, $90$, $106$, $140$ for $d=2,3,4,6$).

\paragraph{Single-entry targets in $\UT_4$.}
For the single-entry models of \cref{fig:coord}, $\Nstar$ is
log-interpolated. Restricted to words whose requested entry is nonzero, the
weight-1 and weight-2 entries need $\le256$/$467$ and $3.4$k/$6.2$k samples at
$L=8$/$16$, while the corner entry does not reach $90\%$ at either length with
$2^{19}$ samples (at most $76\%$ at $L=8$ and $83\%$ at $L=16$). Its
learning curve is also not monotone in $N$. On nonzero words at $L=8$ it
peaks at $76\%$ at $2^{15}$ and falls to $31\%$ at $2^{19}$, so its all-word
$\Nstar$ of $31.7$k marks a first crossing rather than a stable value. As
stated in \cref{sec:groups}, the value distributions do not explain the
ordering by weight: at $L=8$ the entropies of the three entries are $2.8$, $2.7$ and $2.0$ bits, so the
hardest entry has the least spread; at $L=16$ they are $3.3$, $3.8$
and $3.8$ bits, so the weight-2 and weight-3 entries are equally spread,
yet on all words the weight-2 entry needs $5.5$k samples and the weight-3 entry is not
learned by $2^{19}$ (entropies estimated from $2\times10^5$
random words).

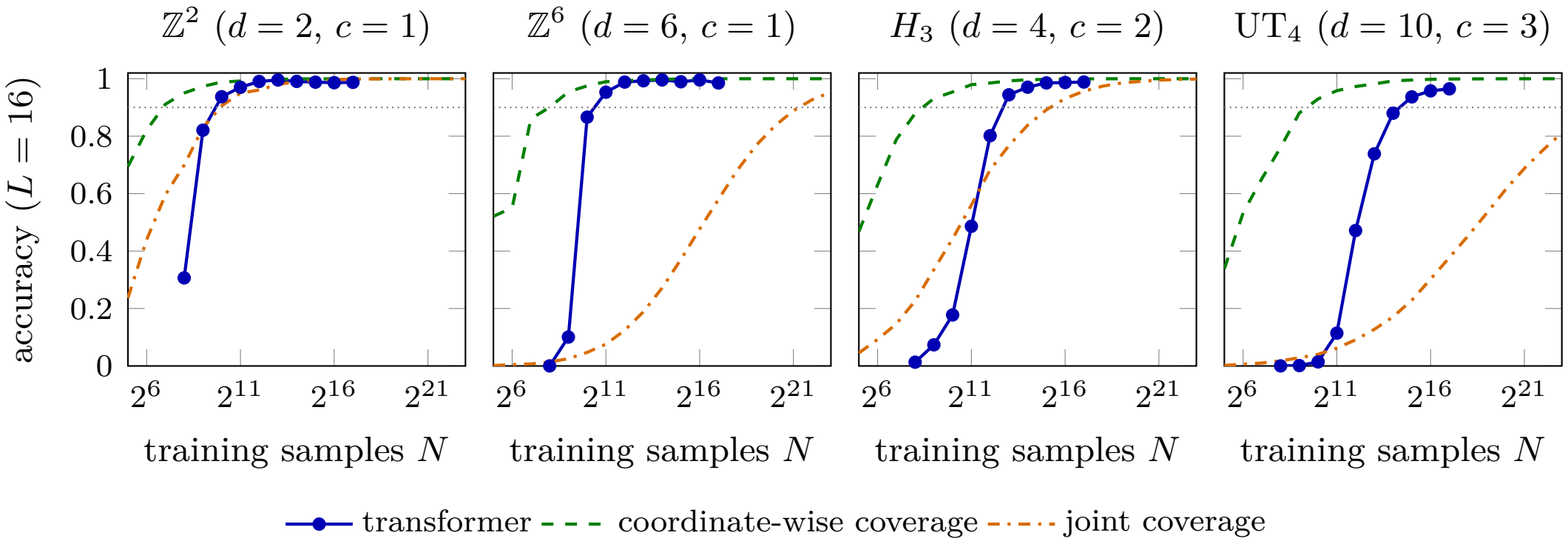
\begin{figure}[!htbp]
\centering
\begin{tikzpicture}
\begin{groupplot}[group style={group size=4 by 1, horizontal sep=0.25cm},
  width=4.6cm, height=4.2cm, xmode=log, log basis x=2, xmin=32, xmax=8388608,
  ymin=0, ymax=1.02, xtick={2^6,2^11,2^16,2^21}, xticklabels={$2^6$,$2^{11}$,$2^{16}$,$2^{21}$},
  tick label style={font=\scriptsize}, title style={font=\footnotesize, yshift=-3pt},
  label style={font=\footnotesize}, xlabel={training samples $N$},
  legend style={font=\scriptsize, at={(0.5,-0.33)}, anchor=north, legend columns=3, draw=none},
]
\nextgroupplot[title={$\Z^2$ ($d=2$, $c=1$)}, ylabel={accuracy ($L=16$)}, legend to name=covlegend]
\addplot[blue!70!black, thick, mark=*, mark size=1.3pt] coordinates {(256,0.3066) (512,0.8208) (1024,0.9373) (2048,0.9701) (4096,0.9904) (8192,0.9956) (16384,0.9906) (32768,0.9880) (65536,0.9862) (131072,0.9873)};
\addplot[green!50!black, thick, dashed] coordinates {(32,0.6943) (64,0.8213) (128,0.9114) (256,0.9502) (512,0.9734) (1024,0.9884) (2048,0.9919) (4096,0.9939) (8192,0.9977) (16384,0.9995) (32768,0.9995) (65536,0.9999) (131072,0.9999) (262144,1.0000) (524288,1.0000) (1048576,1.0000) (2097152,1.0000) (4194304,1.0000) (8388608,1.0000)};
\addplot[orange!85!black, thick, dashdotted] coordinates {(32,0.2369) (64,0.4401) (128,0.5962) (256,0.6993) (512,0.8296) (1024,0.9059) (2048,0.9499) (4096,0.9608) (8192,0.9800) (16384,0.9899) (32768,0.9929) (65536,0.9970) (131072,0.9986) (262144,0.9993) (524288,0.9997) (1048576,0.9999) (2097152,1.0000) (4194304,1.0000) (8388608,1.0000)};
\addplot[gray, densely dotted, domain=32:8388608, samples=2] {0.9};
\legend{transformer, coordinate-wise coverage, joint coverage}
\nextgroupplot[title={$\Z^6$ ($d=6$, $c=1$)}, yticklabels={}]
\addplot[blue!70!black, thick, mark=*, mark size=1.3pt] coordinates {(256,0.0003) (512,0.1006) (1024,0.8662) (2048,0.9530) (4096,0.9883) (8192,0.9928) (16384,0.9958) (32768,0.9894) (65536,0.9958) (131072,0.9852)};
\addplot[green!50!black, thick, dashed] coordinates {(32,0.5209) (64,0.5505) (128,0.8608) (256,0.9003) (512,0.9545) (1024,0.9751) (2048,0.9896) (4096,0.9933) (8192,0.9952) (16384,0.9979) (32768,0.9993) (65536,0.9997) (131072,0.9998) (262144,1.0000) (524288,1.0000) (1048576,1.0000) (2097152,1.0000) (4194304,1.0000) (8388608,1.0000)};
\addplot[orange!85!black, thick, dashdotted] coordinates {(32,0.0015) (64,0.0046) (128,0.0071) (256,0.0138) (512,0.0255) (1024,0.0472) (2048,0.0760) (4096,0.1239) (8192,0.1887) (16384,0.2718) (32768,0.3708) (65536,0.4768) (131072,0.5796) (262144,0.6810) (524288,0.7670) (1048576,0.8354) (2097152,0.8888) (4194304,0.9270) (8388608,0.9532)};
\addplot[gray, densely dotted, domain=32:8388608, samples=2] {0.9};
\nextgroupplot[title={$H_3$ ($d=4$, $c=2$)}, yticklabels={}]
\addplot[blue!70!black, thick, mark=*, mark size=1.3pt] coordinates {(256,0.0132) (512,0.0736) (1024,0.1777) (2048,0.4863) (4096,0.8016) (8192,0.9440) (16384,0.9705) (32768,0.9854) (65536,0.9867) (131072,0.9884)};
\addplot[green!50!black, thick, dashed] coordinates {(32,0.4680) (64,0.6308) (128,0.7887) (256,0.8789) (512,0.9313) (1024,0.9539) (2048,0.9792) (4096,0.9851) (8192,0.9926) (16384,0.9962) (32768,0.9981) (65536,0.9991) (131072,0.9993) (262144,0.9998) (524288,0.9999) (1048576,1.0000) (2097152,1.0000) (4194304,1.0000) (8388608,1.0000)};
\addplot[orange!85!black, thick, dashdotted] coordinates {(32,0.0452) (64,0.0925) (128,0.1467) (256,0.2266) (512,0.3353) (1024,0.4432) (2048,0.5603) (4096,0.6826) (8192,0.7671) (16384,0.8380) (32768,0.8917) (65536,0.9310) (131072,0.9565) (262144,0.9741) (524288,0.9851) (1048576,0.9908) (2097152,0.9950) (4194304,0.9973) (8388608,0.9988)};
\addplot[gray, densely dotted, domain=32:8388608, samples=2] {0.9};
\nextgroupplot[title={$\UT_4$ ($d=10$, $c=3$)}, yticklabels={}]
\addplot[blue!70!black, thick, mark=*, mark size=1.3pt] coordinates {(256,0.0002) (512,0.0013) (1024,0.0142) (2048,0.1143) (4096,0.4714) (8192,0.7386) (16384,0.8799) (32768,0.9368) (65536,0.9577) (131072,0.9647)};
\addplot[green!50!black, thick, dashed] coordinates {(32,0.3379) (64,0.5327) (128,0.6520) (256,0.7605) (512,0.8808) (1024,0.9297) (2048,0.9583) (4096,0.9728) (8192,0.9820) (16384,0.9924) (32768,0.9954) (65536,0.9979) (131072,0.9990) (262144,0.9993) (524288,0.9997) (1048576,0.9998) (2097152,0.9999) (4194304,0.9999) (8388608,1.0000)};
\addplot[orange!85!black, thick, dashdotted] coordinates {(32,0.0019) (64,0.0062) (128,0.0103) (256,0.0180) (512,0.0284) (1024,0.0404) (2048,0.0621) (4096,0.0911) (8192,0.1275) (16384,0.1711) (32768,0.2293) (65536,0.3022) (131072,0.3773) (262144,0.4530) (524288,0.5326) (1048576,0.6142) (2097152,0.6875) (4194304,0.7520) (8388608,0.8114)};
\addplot[gray, densely dotted, domain=32:8388608, samples=2] {0.9};
\end{groupplot}
\end{tikzpicture}\\[2pt]
\pgfplotslegendfromname{covlegend}
\caption{Coverage baselines compared with the transformer.
Accuracy on test words of length exactly $16$ against the number of
training samples, for the transformer (T-nf, package~1, mean of 3 seeds)
and for two learners that only count (medians of 3 seeds): joint coverage
answers correctly when the whole answer occurred in training, and
coordinate-wise coverage when every coordinate value did. Joint coverage
needs far more data for $\Z^6$ than for $H_3$ (growth degree $6$ against $4$); the transformer
needs few samples for $\Z^6$ and more as the nilpotency class $c$ grows.
Coordinate-wise coverage reaches $90\%$ at much smaller $N$ than the transformer, and the gap grows with $c$. Dotted line: the $90\%$ threshold that defines
$\Nstar$. Numbers for all groups and lengths are in \cref{tab:coverage}.}
\label{fig:coverage}
\end{figure}

\paragraph{Coverage baselines.}
For each training set we determine exactly whether each test word is
covered under each rule in \cref{tab:coverage}. We estimate accuracy on
$2\times10^4$ test words, using three seeds and training sets of up to
$2^{23}$ words. \Cref{fig:coverage} shows the
curves at $L=16$. The fitted exponents of coordinate-wise coverage
($L=8,16,24,32$) are $0.41$, $0.52$, $0.63$ for $\Z^2,\Z^4,\Z^6$ and $0.74$,
$1.20$, $1.48$ for $H_3,\UT_4,\UT_5$. The measured $\Nstar$ is $4$--$10$
times the coordinate-wise value for the abelian groups, $18$--$26$ times for
$H_3$, $30$--$34$ times for $\UT_4$ and $59$ times for $\UT_5$ at $L=8$. For
$F_2$ at $L=32$, joint coverage reaches only $17\%$ with $2^{23}$ samples.

\paragraph{LSTM.}
\Cref{tab:lstm} gives the LSTM and fixed-step transformer values behind
\cref{sec:controls}.

\begin{table}[!htbp]
\centering\small
\begin{tabular}{lcccc}
\toprule
& \multicolumn{3}{c}{$\Nstar$ at $L=8,16,32$} & $\kappa$ ($L=8$--$32$)\\
\midrule
$\Z^2$, LSTM & $0.5$k & $1.7$k & $3.9$k & $1.46$\\
$\Z^2$, transformer & $\le256$ & $0.8$k & $1.7$k & $1.04$\\
$\Z^4$, LSTM & $1.2$k & $2.6$k & $7.3$k & $1.28$\\
$\Z^4$, transformer & $0.5$k & $1.0$k & $2.1$k & $1.02$\\
$H_3$, LSTM & $3.8$k & $13.5$k & $30.4$k & $1.50$\\
$H_3$, transformer & $3.9$k & $8.1$k & $16.2$k & $1.03$\\
$\UT_4$, LSTM & $10.8$k & $44.5$k & $>2^{17}$ & --\\
$\UT_4$, transformer & $9.8$k & $22.4$k & $>2^{19}$ & --\\
$F_2$, LSTM & $1.9$k & $9.3$k & $30.2$k & $2.01$\\
$F_2$, transformer & $2.4$k & $7.4$k & $83.3$k & $2.57$\\
$\Z_2\wr\Z$, LSTM & $1.7$k & $5.0$k & $14.3$k & $1.55$\\
$\Z_2\wr\Z$, transformer & $2.4$k & $30.6$k & $>2^{19}$ & --\\
\bottomrule
\end{tabular}
\caption{T-nf: 2-layer LSTM versus the default transformer.
All rows use the fixed-step protocol (20k steps, $\eta=10^{-3}$, median of 2--3 seeds);
transformer rows are from the fixed-step T-nf panel. For the $\Z^2$
transformer the $L=8$ point is at the grid floor, so its $\kappa$ is fitted
over $L=16$--$32$.}
\label{tab:lstm}
\end{table}

\section{Lower layers: supplementary results}
\label{app:scaffoldsupp}

\paragraph{Interpolated values and exact match.}
Interpolated values of $\Nstar$ in \cref{tab:scaffold} for $\UT_4$ are $15.8$k/$25.7$k (nf), $13.8$k/$29.5$k
(byweight) and $16.0$k/$25.2$k (top-first) at $L=8$/$16$.
Across $L\in\{8,16,24,32\}$ the nf and ab$\to$top variants of $H_3$ also
agree in exact match of the requested output ($\kappa=1.06$ and $1.04$).

\paragraph{The top-only variant for $\UT_4$, seed by seed.}
The top-only entries of \cref{tab:scaffold} are medians of six seeds
(packages~8 and~10). The median accuracy peaks at $76\%$ for $L=8$ and $83\%$ for $L=16$. At
$N=2^{19}$, it is $31\%$ and $38\%$, respectively.
At $L=16$ and $N=2^{19}$ the six seeds reach $50$, $96$, $92$, $23$, $23$ and
$27\%$. Four of the six pass $90\%$ at some $N$, but three of these fall
below $30\%$ again at a larger $N$ (one of them recovers to $92\%$ at $2^{19}$), and at $L=8$ only one seed ever passes $90\%$ ($93\%$ at $2^{17}$,
$36$--$47\%$ for larger $N$). With only the first three seeds, the median at
$L=16$ crossed $90\%$ at $2^{19}$, but the three added seeds do not
reproduce this crossing, which is therefore not stable.

\paragraph{$\UT_5$ in detail.}
At $L=8$, outputting the weight-3 layer without the weight-2 layer
gives only a modest improvement over the top coordinate alone
($33\%$ versus $26\%$). At $L=16$ the ordering of the variants is
$80$--$81\%$ with both intermediate layers, $63\%$ with the
weight-2 layer, $32\%$ with the weight-3 layer, $24\%$ with neither. Two
observations do not fit the view that each layer is computed from the one
below. First, outputting the weight-1
layer before the weight-2 layer lowers accuracy ($87\%$ versus $91\%$ at $L=8$,
$46\%$ versus $63\%$ at $L=16$), although adding it in front of both
intermediate layers (byweight) does not. Second, hint-all, which receives
all lower layers as input, reaches $78\%$ at $L=8$ but only $38\%$ at $L=16$. The
full normal form and the by-weight order, which supervise the same
coordinates in different orders, give the same top-coordinate accuracy
($80\%$ and $81\%$ at $L=16$, on words with a nonzero top coordinate) and the same exact match on the whole
requested output over all test words ($88\%$ at $L=16$).

\paragraph{Linear probes.}
The \emph{residual stream} of a transformer is the vector of hidden activations
that each layer reads and adds to; we record it at the last input position,
just before the model starts to write its answer. A probe is a linear
regression from this vector to a target quantity, here a weight-2 or
weight-3 coordinate. We fit it with a small ridge penalty on $4000$ fresh
random words and report the maximum over layers of its $R^2$ on $2000$
further words (the layer is selected on these same words; \cref{app:auxiliary}). An $R^2$ near $1$ means that the coordinate is linearly recoverable, and a value near $0$
means that the probe does no better than a constant predictor. We probed the runs behind
\cref{tab:scaffold} ($\UT_4$, $N=2^{17}$, three seeds each at $L=8$ and $16$).
The weight-2 layer is decodable with $R^2=0.82$--$0.92$ in the nf and
byweight models, and less so in ab$\to$top models
($0.59$--$0.73$). Of the six \emph{top} models, four reach only $19$--$40\%$
top-coordinate accuracy on nonzero cases. At the last input position,
linear probes recover little of either layer in these runs ($R^2\le0.03$
for weight 2 and $R^2\le0$ for weight 3). In the two runs with accuracies
of $93\%$ and $96\%$, the probes recover the top coordinate with
$R^2=0.91$ and $1.00$, respectively, and the weight-2 coordinates with
$R^2=0.42$ and $0.52$.
Probes measure linear decodability at a single position only. In
models given the lower layers as input (hint-all), where the weight-2 layer is spread over several
input positions, they give $R^2=0.46$--$0.66$ for that layer.

\paragraph{Time-ordered scratchpad.}
As in chain-of-thought reasoning, we trained the model to
output the normal forms of the prefixes at $1/4$, $1/2$ and $3/4$ of the word
before the answer. This does not help on nilpotent groups. For $H_3$ the scratchpad model, scored on the final answer with the correct intermediate states teacher-forced, needs
$16.2$k and $42.2$k samples at $L=16,32$, compared with $8.1$k and $16.2$k without
the scratchpad; for $\UT_4$, and also for the non-nilpotent $BS(1,2)$, the scratchpad version does not
reach $90\%$ within $2^{17}$ at $L=16$ (accuracy at $2^{17}$: $87\%$ versus $97\%$ without the scratchpad for $\UT_4$, $82\%$ versus $91\%$ for $BS(1,2)$). For $F_2$, whose word problem is a
sequential stack computation, it reduces the data needed fivefold at $L=32$ ($15.5$k versus
$83.3$k).

\section{Equality of two words: supplementary results}
\label{app:teqsupp}

\begin{figure}[!htbp]
\centering
\includegraphics[width=\linewidth]{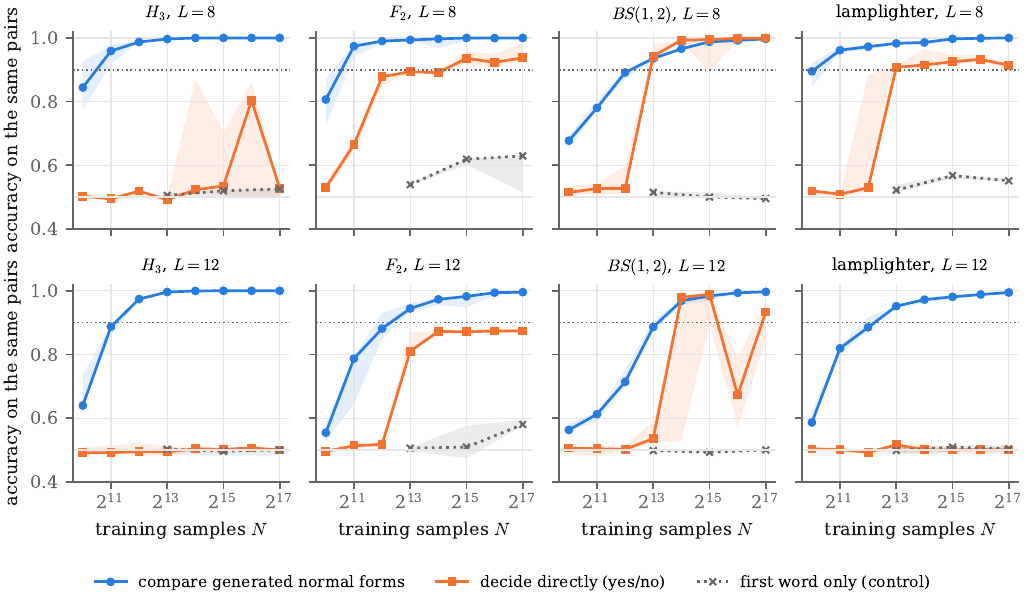}
\caption{The data of \cref{tab:teqpipe} as learning curves (median of 3
seeds, bands span the seeds). Blue: the pipeline, a T-nf model whose two
generated normal forms are compared. Orange: a T-eq model that decides
the pair directly. Gray dotted: a control model that sees only the first
word of each pair, trained at $N=2^{13},2^{15},2^{17}$. The gray line at
$0.5$ is chance, the dotted black line $90\%$. The pipeline reaches
$90\%$ in every panel; the T-eq model does not reach $90\%$ for $H_3$ at
$L=8$ and $12$ and for $F_2$ and the lamplighter group at $L=12$, and is
unstable for $BS(1,2)$ at $L=12$.}
\label{fig:teqpipe}
\end{figure}

\paragraph{The one-word control in full.}
The control model that sees only the first word of each pair is trained at
$N=2^{13},2^{15},2^{17}$ (gray in \cref{fig:teqpipe}). Relative to the $2\sigma$ band of $0.5\pm0.022$ for 2048
test pairs, its accuracy is at chance level for $BS(1,2)$ at both lengths, for the
lamplighter group at $L=12$, and for $F_2$ at $L=12$ up to $2^{15}$; for
$H_3$ it stays within or just at the edge of the band ($0.50$--$0.525$). Besides
$F_2$ and the lamplighter group at $L=8$ (\cref{sec:teq}), it is above
chance for $F_2$ at $L=12$ and $N=2^{17}$ ($0.58$). For $F_2$ and the
lamplighter group, part of the label is therefore visible in a single word. Elements that occur in only one class cannot explain it, since at most $3\%$ of test words have an element
that never appears in the other class of the training pairs. The cause is the frequencies: after the rejection step, each element occurs with
different frequencies in positives and negatives, and a lookup table that
predicts the label from the element of the first word $u$ alone, by majority over the
$2^{17}$ training pairs, reaches $0.65$ and $0.60$ on the test pairs for
$F_2$ at $L=8,12$, $0.57$ for the lamplighter group, $0.54$ for $H_3$ and
$0.52$ for $BS(1,2)$ at $L=8$. Where the one-word model is above chance it is
close to this ceiling.

\paragraph{A local test for $F_2$.}
For $F_2$ at $L=12$ the accuracy plateaus at $0.86$--$0.87$ for all
$N\ge2^{15}$. For a negative pair, the word $uv^{-1}$ represents a
non-trivial element, and the length of its free reduction
(\cref{app:background}) measures how much the two words differ. Since $u$ and
$v$ have the same exponent sums, this length is at least $4$, the length of
a single commutator $aba^{-1}b^{-1}$. Grouping the negatives by this
reduced length shows that the model
rejects $99\%$ of negatives that differ by a single commutator (reduced
length 4), but only $49\%$ at length 6 and $66$--$71\%$ at lengths 8--12,
while accepting $94\%$ of positives. The model thus appears to detect a local difference of one commutator, without performing free reduction.

\section{The Mathlib-like chain source: specification and supplementary results}
\label{app:chainsupp}

\begin{figure}[!htbp]
\centering
\begin{minipage}[t]{0.47\linewidth}\centering
\begin{tikzpicture}[font=\scriptsize, >=Stealth,
  slot/.style={draw, minimum width=0.48cm, minimum height=0.42cm, inner sep=0pt},
  ref/.style={slot, fill=blue!20}, prim/.style={slot, fill=gray!15}]
  \foreach \y/\l/\uu in {0/3/29, -1.45/2/13, -2.9/1/5} {
    \node[anchor=east] at (-0.55,\y) {level \l};
    \node[anchor=west, text=gray!70!black] at (3.05,\y) {$U_{\l}=\uu$};
  }
  \node[ref]  (a1) at (0,0) {$\mu$}; \node[prim] at (0.5,0) {p}; \node[ref] (a3) at (1.0,0) {$\nu$};
  \node[prim] at (1.5,0) {p}; \node[prim] at (2.0,0) {p};
  \node[prim] at (-0.25,-1.45) {p}; \node[ref] (b2) at (0.25,-1.45) {}; \node[prim] at (0.75,-1.45) {p};
  \node[ref] (b4) at (1.25,-1.45) {}; \node[prim] at (1.75,-1.45) {p};
  \node[font=\scriptsize] at (0.75,-1.0) {$\mu$};
  \draw[->, blue!60!black] (a1.south) to[out=-90, in=90] (0.75,-1.15);
  \node[draw, dashed, gray, font=\scriptsize, minimum height=0.42cm] (nu) at (2.45,-1.45) {$\nu$\,\dots};
  \draw[->, blue!60!black] (a3.south) to[out=-90, in=90] (nu.north);
  \foreach \x in {0.0,0.5,1.0,1.5,2.0} \node[prim] at (\x,-2.9) {p};
  \draw[->, blue!60!black] (b2.south) -- (0.6,-2.62);
  \draw[->, blue!60!black] (b4.south) -- (1.1,-2.62);
  \node[align=left, anchor=north west, font=\scriptsize] at (-1.3,-3.35)
    {above level 1, each definition: $b=5$ slots,\\ $2$ references to the level below
     (blue, Zipf law)\\ and $3$ primitives (p);\\
     unwrapped length $U_\ell=2U_{\ell-1}+3$};
\end{tikzpicture}\\[2pt]
{\small (a) definitions}
\end{minipage}\hfill
\begin{minipage}[t]{0.5\linewidth}\centering
\begin{tikzpicture}[font=\scriptsize,
  s1/.style={fill=green!30, draw=green!40!black, minimum height=0.32cm, inner sep=0pt},
  s2/.style={fill=blue!20, draw=blue!50!black, minimum height=0.32cm, inner sep=0pt},
  s3/.style={fill=orange!35, draw=orange!70!black, minimum height=0.32cm, inner sep=0pt},
  sf/.style={pattern=north east lines, pattern color=gray, draw=gray, minimum height=0.32cm, inner sep=0pt}]
  \def\chainunit{0.0295}
  \newcommand{\chainseq}[4]{\node[#1, minimum width=#2*\chainunit cm, anchor=west] at (#3,#4) {};}
  \node[anchor=east] at (-0.1,0) {top};
  \foreach \i in {0,...,3} \chainseq{s3}{29}{\i*0.88}{0}
  \node[anchor=east] at (-0.1,-0.62) {all};
  \chainseq{s2}{13}{0}{-0.62}\chainseq{s1}{5}{0.40}{-0.62}\chainseq{s3}{29}{0.57}{-0.62}\chainseq{s1}{5}{1.45}{-0.62}
  \chainseq{s2}{13}{1.62}{-0.62}\chainseq{s3}{29}{2.02}{-0.62}\chainseq{s2}{13}{2.90}{-0.62}\chainseq{s1}{5}{3.30}{-0.62}\chainseq{s1}{5}{3.47}{-0.62}
  \node[anchor=east] at (-0.1,-1.24) {flat};
  \foreach \i in {0,...,3} \chainseq{sf}{29}{\i*0.88}{-1.24}
  \draw[decorate, decoration={brace, amplitude=3pt, mirror}] (0,-1.5) -- (3.52,-1.5)
    node[midway, below=4pt] {same token budget ($N=4$ top-level samples)};
  \node[anchor=east] at (-0.1,-2.55) {test};
  \foreach \i in {0,1} \chainseq{s3}{29}{\i*0.88}{-2.55}
  \node[anchor=west, align=left] at (1.85,-2.55) {top-level statements};
  \node[anchor=east] at (-0.1,-3.15) {novel};
  \foreach \i in {0,1} \chainseq{s3}{29}{\i*0.88}{-3.15}
  \foreach \i in {0,1} \draw[red!70!black, thick] (\i*0.88+0.05,-3.32) rectangle (\i*0.88+0.81,-2.98);
  \node[anchor=west, align=left] at (1.85,-3.15) {new compositions of\\ the same level-2 macros};
  \begin{scope}[shift={(0,-4.2)}]
    \node[s1, minimum width=0.3cm] at (0.15,0) {}; \node[anchor=west] at (0.35,0) {level 1};
    \node[s2, minimum width=0.3cm] at (1.55,0) {}; \node[anchor=west] at (1.75,0) {level 2};
    \node[s3, minimum width=0.3cm] at (2.95,0) {}; \node[anchor=west] at (3.15,0) {level 3};
  \end{scope}
\end{tikzpicture}\\[2pt]
{\small (b) training regimes and tests ($D=3$)}
\end{minipage}
\caption{The Mathlib-like chain source. (a)~Each level-$\ell$ macro with $\ell\ge2$ is
defined by five slots: two references to level-$(\ell-1)$ macros (blue) and
three primitives (p); level-1 macros consist of five primitives. Each reference slot contributes the same length, giving
$U_\ell=2U_{\ell-1}+3$. Unlike in Mathlib, no single reference dominates the unwrapped length. With renamed instances
($n_{\mathrm{sub}}>1$), each reference also carries a permutation of the primitives. (b)~Three training sets
with the same number of primitive tokens (bar length $\propto$ unwrapped
length): \emph{top} contains only top-level statements; \emph{all} also states intermediate macros on their own; \emph{flat}
replaces the top-level statements by random strings of the same length and
frequencies. Models are tested on top-level statements and on novel
top-level statements that never occur in training.}
\label{fig:chainsrc}
\end{figure}
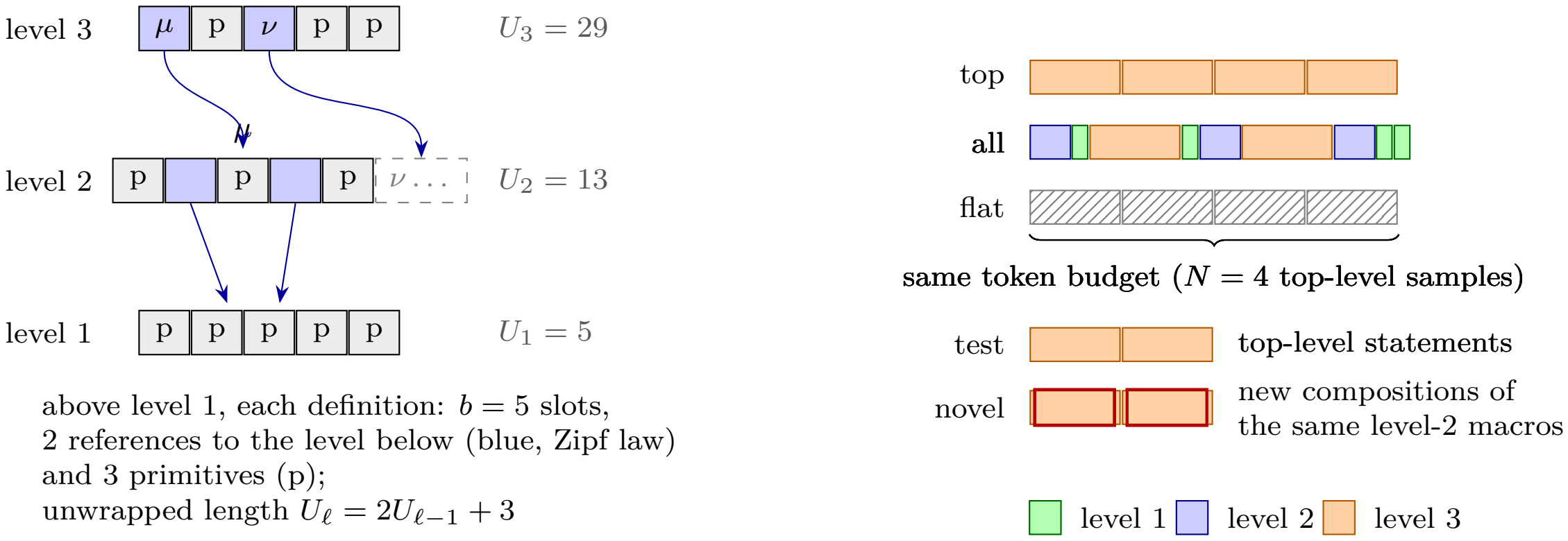

This appendix supplements \cref{sec:mathlib}. It illustrates the chain source
(\cref{fig:chainsrc}), lists its variants, gives the excess loss on top-level
statements for all depths (\cref{tab:chain}) and the NLL of novel
statements for all configurations (\cref{tab:chaingen}), and reports the
checks over generator seeds.

\paragraph{Specification and variants.}
The default chain source and the three training regimes are described in
\cref{sec:mathlib}, and every step of the generator is given in
\cref{app:chain}. The unwrapped length satisfies $U_\ell=2U_{\ell-1}+3$
with $U_1=5$, and the level token that precedes a sample plays the role of
the header of a declaration. Top-level macros are drawn from Zipf$(1)$, so
all sources have the same top-level entropy ($7.51$ bits). We also vary the
library in three ways.
\emph{Wider levels}: $K$ up to $1024$ (at $K=1024$ also with reuse exponent $0.5$ instead of $1.25$). \emph{Thin chains}: one reference to
the level below and three primitives per definition ($U_\ell=U_{\ell-1}+3$),
up to $D=20$. \emph{Renamed instances}: we fix a pool of $n_{\mathrm{sub}}$
permutations of the $k$ primitives, the first being the identity. Each
reference in a definition carries a permutation drawn from the pool, and the
referenced macro enters its parent with its primitives renamed by that
permutation. Since the identity is drawn with probability
$1/n_{\mathrm{sub}}$, an intermediate macro occurs in the unwrapped
top-level statements mostly in renamed forms (\cref{sec:mathlib}).

\begin{table}[!htbp]
\centering\small
\begin{tabular}{lccccccccc}
\toprule
& \multicolumn{3}{c}{$N=2^6$} & \multicolumn{3}{c}{$N=2^9$} & \multicolumn{3}{c}{$N=2^{12}$}\\
$D$ ($U$) & top & all & flat & top & all & flat & top & all & flat\\
\midrule
2 (13) & 35.6 & 41.0 & 67.3 & 11.2 & 13.2 & 28.7 & 2.4 & 3.0 & 6.7\\
3 (29) & 54.1 & 59.3 & 182 & 12.5 & 15.7 & 78.1 & 2.5 & 3.6 & 17.9\\
4 (61) & 70.6 & 101 & 409 & 13.5 & 18.1 & 185 & 2.5 & 3.8 & 44.2\\
5 (125) & 119 & 153 & 897 & 15.9 & 20.1 & 417 & 2.4 & 3.9 & 106\\
6 (253) & 147 & 280 & 1914 & 17.9 & 27.8 & 793 & 2.5 & 3.9 & 209\\
\bottomrule
\end{tabular}
\caption{Chain source: excess loss on top-level samples (bits per sample,
median of 2 seeds) for the three training regimes. $N$ is the token budget
in units of top-level samples, and $U$ is the unwrapped length of a
top-level statement.}
\label{tab:chain}
\end{table}

\paragraph{Fit to top-level statements from the original library.}
\Cref{tab:chain} gives the excess loss of the three regimes for all depths.
The excess loss of thin chains stays small up to $D=20$ ($1.4$ bits for \emph{top} at $N=2^{12}$, compared with $1.3$ bits for
thin chains of depth $D=5$). The 18 configurations over which \emph{all} and \emph{top} are
compared in \cref{sec:mathlib} include those with more macros per level and
with renamed instances.

\paragraph{Novel statements and generator seeds.}
The novel statements are generated once for each library, with a fixed
random seed, so the same set is used for both training regimes and every
$N$. This set is disjoint from every training set, because a training sample is either one
of the $K_{\mathrm{top}}$ top-level macros of the library, which the novel
set excludes by construction, or an intermediate macro, whose unwrapped
length is shorter than that of any top-level statement. All results of
\cref{sec:mathlib} use one random library per configuration (generator seed $0$)
unless stated otherwise. Two further libraries (generator seeds $1$ and $2$, package~9) show
similar effects. At $N=2^{10}$, training on all
levels lowers the NLL of the novel statements by $22$--$36\%$ with
renaming ($n_{\mathrm{sub}}=64$, $D=4,5$; seed $0$: $29\%$ and $36\%$,
seeds $1$/$2$: $24\%$/$22\%$ and $30\%$/$34\%$) and by $9$--$14\%$ at
$D=3$, compared with $-7\%$ to $+9\%$ without renaming ($K=16$, $D=3$--$5$). 
In seed-wise comparisons
over $N\ge2^{10}$, $D=3$--$5$ and $K=16$, training on all levels wins $66$ of $72$
times for seed $0$, $31$ of $36$ for seed $1$ and $32$ of $36$ for seed $2$.
Most exceptions are near $N=2^{12}$, where the NLL is at its minimum and
varies most between runs (for $D=3$ with renaming, seeds $1$ and $2$ favor
top-level training there: $150.6$ versus $162.6$ and $156.8$ versus $171.8$
bits).

\begin{table}[!htbp]
\centering\small
\begin{tabular}{lcccccc}
\toprule
& \multicolumn{2}{c}{$N=2^{10}$} & \multicolumn{2}{c}{$N=2^{12}$} & \multicolumn{2}{c}{$N=2^{15}$}\\
source & top & all & top & all & top & all\\
\midrule
$D=3$ & 44.7 & 42.5 & 41.7 & 33.4 & 44.3 & 40.8\\
$D=4$ & 47.3 & 43.8 & 42.7 & 37.8 & 45.2 & 40.7\\
$D=5$ & 49.0 & 52.4 & 40.9 & 38.2 & 44.6 & 39.7\\
$D=4$, $K=256$ & 109 & 90.1 & 77.8 & 76.0 & 77.7 & 66.9\\
$D=3$, $n_{\mathrm{sub}}=64$ & 224 & 203 & 177 & 168 & 227 & 204\\
$D=4$, $n_{\mathrm{sub}}=64$ & 463 & 327 & 399 & 255 & 496 & 409\\
$D=5$, $n_{\mathrm{sub}}=64$ & 775 & 494 & 596 & 543 & 820 & 630\\
thin, $D=10$ & 30.7 & 35.1 & 27.9 & 26.8 & 29.9 & 25.8\\
thin, $D=20$ & 29.8 & 36.8 & 28.8 & 28.2 & 30.3 & 26.1\\
\bottomrule
\end{tabular}
\caption{Chain source: NLL (bits per sample, median of 2 seeds) of novel
top-level statements that never occur in training. The generating-process code
length (mean $-\log_2$ probability of the generator's choices) of these samples is $18.5$ bits ($K=16$), $22.5$ ($K=256$), $30.5$
($n_{\mathrm{sub}}=64$) and $14.3$ (thin chains).}
\label{tab:chaingen}
\end{table}

\section{Pilot studies}
\label{app:pilots}
Two pilots tested the pipeline before the main runs. The first pilot (one
seed, 2k steps, $N\in\{512,2048,8192\}$, test-set model selection) is summarized in
\cref{tab:pilot}. Even in this pilot, $\Z^4$ and $H_3$, which share $d=4$, differ by a
factor of about 6 at $L=16$, contrary to \hyp{H2a} and \hyp{H2c}, and the
exponential-growth groups are the hardest. The second pilot
(\cref{tab:pilot2}) added validation-based model selection and the novel and
fixed-length test views. The $\Z^4$/$H_3$ gap (a factor of 4--8 where both are observed) appeared in every view, and in the fixed-length view the exponents were close to $c/2$.
These are single-seed estimates over three lengths and are superseded by the
main panel (\cref{tab:p1}). In the second pilot, a depth-3 E1 source with
$K_{\mathrm{top}}=256$ already showed $10\times$ and $4.4\times$ lower excess
loss than its flat control at $N=256$ and $1024$, whereas the main runs, with two
seeds and more steps, give smaller factors (\cref{tab:e1}).

\begin{table}[!htbp]
\centering
\small
\begin{tabular}{lcccc}
\toprule
Group & $d$ & $c$ & $\Nstar(L{=}8)$ & $\Nstar(L{=}16)$ \\
\midrule
$\Z^2$ & 2 & 1 & $\le 512$ & $\le 512$ \\
$\Z^4$ & 4 & 1 & $\le 512$ & 831 \\
$H_3$ & 4 & 2 & 1796 & 5080 \\
$F_2$ & exp & -- & 2288 & 7670 \\
$BS(1,2)$ & exp & -- & 5392 & $>8192$ \\
\bottomrule
\end{tabular}
\caption{Pilot $\Nstar$ (90\% in-distribution exact match). Preliminary; see text.}
\label{tab:pilot}
\end{table}

\begin{table}[!htbp]
\centering
\small
\begin{tabular}{llccccc}
\toprule
View & Group & $L{=}8$ & $L{=}16$ & $L{=}24$ & fitted $\kappa$ & \hyp{H2a} / \hyp{H2c} / \hyp{H2b} \\
\midrule
novel & $\Z^4$ & 492 & 780 & 926 & 0.59 & 2 / 2 / 0.5 \\
novel & $H_3$ & 3106 & 3737 & 5586 & 0.51 & 2 / 1.5 / 1 \\
fixed $L$ & $\Z^4$ & 791 & 997 & 1343 & 0.47 & 2 / 2 / 0.5 \\
fixed $L$ & $H_3$ & 3814 & 7809 & $>16384$ & $1.03^{\dagger}$ & 2 / 1.5 / 1 \\
\bottomrule
\end{tabular}
\caption{Second pilot: $\Nstar(L)$ and fitted exponents $\kappa$ in
$\Nstar\propto L^\kappa$, with the exponents predicted by \hyp{H2a}, \hyp{H2c} and
\hyp{H2b}. $^\dagger$From $L=8,16$ only; including the censored $L=24$ point
gives $\kappa\gtrsim1.3$.}
\label{tab:pilot2}
\end{table}

\section{Training-protocol calibration}
\label{sec:protocol}
In the early-stopping protocol (packages 1--2), each T-nf panel model is trained for 100 epochs, clipped to $[5\mathrm{k},20\mathrm{k}]$
steps, and stopped early on validation exact match (\cref{tab:protocols} gives the T-eq and capacity-check settings). At $N\ge2^{15}$ the step cap binds, so larger
training sets receive fewer passes. Early stopping sometimes terminates
training on a transient plateau. To quantify this, we retrained the most affected cells
($\UT_4$, $\UT_5$, $\Z_2\wr\Z$ at $L\in\{16,24\}$, $N=2^{12}$--$2^{19}$) under
the fixed-step protocol with 40k steps and three learning rates (288 models, 2 seeds;
\cref{tab:protocol}). The early-stopping protocol agrees with the fixed-step protocol at small $\Nstar$ but
overestimates $\Nstar$ by a factor of $2$--$2.5$ once $\Nstar\gtrsim5\times10^4$.
Learning rates $10^{-3}$ and $3\times10^{-3}$ give similar results, while
$3\times10^{-4}$ is worse. All results in the main text that compare groups at
large $N$ either use the fixed-step protocol or are stated as orderings that hold under both.

\begin{table}[!htbp]
\centering
\small
\begin{tabular}{llcccc}
\toprule
Group & $L$ & Early stopping & Fixed, $\eta=3{\times}10^{-4}$ & Fixed, $\eta=10^{-3}$ & Fixed, $\eta=3{\times}10^{-3}$ \\
\midrule
$\UT_4$ & 16 & 21.1k & 26.5k & 24.2k & 24.3k \\
$\UT_4$ & 24 & 106k & 59.9k & 46.4k & 44.2k \\
$\UT_5$ & 16 & 146k & 65.0k & 63.1k & 59.3k \\
$\UT_5$ & 24 & $>2^{19}$ & $>2^{19}$ & $>2^{19}$ & 224k \\
$\Z_2\wr\Z$ & 16 & 34.6k & 32.7k & 23.9k & 19.4k \\
$\Z_2\wr\Z$ & 24 & 210k & 223k & 89.9k & 103k \\
\bottomrule
\end{tabular}
\caption{$\Nstar$ (median-seed, 90\% fixed-length exact match) under
the early-stopping protocol ($\eta=10^{-3}$) and under the fixed-step protocol (40k steps) at three learning rates $\eta$.
Early-stopping values above $2^{17}$ are from the capacity check ($S_{\max}=40$k, package~2).}
\label{tab:protocol}
\end{table}

\section{Capacity and the \texorpdfstring{$N$}{N} ceiling}
\label{sec:capacity}
\label{app:capacity}
For the four groups with censored cells in \cref{tab:p1} we raised the
ceiling to $N=2^{19}$ for the $128\times4$ model (early-stopping protocol, $S_{\max}=40$k) and trained a $256\times6$ model at $N=2^{12}$--$2^{19}$ (480 models, 3 seeds;
\cref{tab:cap}). Five of the nine previously censored cells now reach the threshold by
$N=2^{19}$. The larger model helps
at long lengths (by $1.9\times$ for $\UT_4$ at $L=24$, by more than $3\times$
for $\UT_5$ at $L=24$, by $4$--$5\times$ for $\Z_2\wr\Z$ at $L\ge24$). For
$\UT_4$, $\UT_5$ and $BS(1,2)$ it is neutral or worse at $L=12$ (and, except for $\UT_5$, at $L=16$), while
the lamplighter group gains at all lengths, so the steep long-$L$ part of the panel
curves is partly a capacity effect. The ordering $\Nstar(\UT_5)>\Nstar(\UT_4)$ holds at the lengths shown for both models,
including where the $\UT_5$ threshold is censored and that of $\UT_4$ is
observed. With the larger model, the lamplighter group requires the fewest
samples of the four.

\begin{table}[!htbp]
\centering
\small
\begin{tabular}{llcccc}
\toprule
Group & Model & $L{=}12$ & $L{=}16$ & $L{=}24$ & $L{=}32$ \\
\midrule
$\UT_4$ & $128\times4$ & 15.0k & 21.1k & 106k & 154k \\
        & $256\times6$ & 25.1k & 32.5k & 57.1k & 116k \\
$\UT_5$ & $128\times4$ & 45.2k & 146k & $>2^{19}$ & $>2^{19}$ \\
        & $256\times6$ & 49.5k & 110k & 158k & $>2^{19}$ \\
$BS(1,2)$ & $128\times4$ & 44.3k & 154k & $>2^{19}$ & $>2^{19}$ \\
        & $256\times6$ & 86.5k & 214k & $>2^{19}$ & $>2^{19}$ \\
$\Z_2\wr\Z$ & $128\times4$ & 14.5k & 34.6k & 210k & 238k \\
        & $256\times6$ & 8.5k & 15.7k & 41.7k & 53.0k \\
\bottomrule
\end{tabular}
\caption{T-nf capacity check: $\Nstar$ (90\% fixed-length exact match;
median-seed curve, 3 seeds; ceiling $2^{19}$). For $128\times4$, $N\le2^{17}$
is from package~1; the values differ slightly from the seed-mean values of \cref{tab:p1}.}
\label{tab:cap}
\end{table}

\section{Larger models}
\label{app:scale}
To test whether the orderings of \cref{sec:groups} and the effect of
\cref{sec:scaffold} depend on model size (C6 in \cref{tab:claims}), we trained
the same architecture at $512\times8$ (8 heads, $25$M parameters) and
$768\times12$ (12 heads, $85$M parameters) on T-nf for $\Z^6$, $H_3$, $\UT_4$
and $\UT_5$ at $L=8,16$, and on the top and top-first variants of
$\UT_4$ at $L=16$ (package~11; $N=2^8$--$2^{19}$, 3 seeds, fixed-step protocol with
$20$k updates and generation-based evaluation as in package~8; 720 models; the nf variant of $\UT_4$ reuses the T-nf runs). The learning rate was chosen for each size
from $\{10^{-4},3\times10^{-4},10^{-3}\}$ by validation exact match on
$H_3$, $L=16$, $N=2^{13}$ and $\UT_4$, $L=16$, $N=2^{15}$ (seed $0$; 12 models):
$10^{-3}$ for $512\times8$ (best on $H_3$, within $0.01$ of the best on
$\UT_4$) and $3\times10^{-4}$ for $768\times12$ (best on $\UT_4$, within $0.01$
of the best on $H_3$). No learning rate was tuned on $\UT_5$.

\Cref{tab:scale} gives the results. The ordering $\Z^6<H_3<\UT_4<\UT_5$ holds
at both lengths for all three sizes (for $\Z^6$ at $0.8$M, under the
early-stopping protocol, \cref{tab:p1}), and also seed by seed at $25$M and $85$M: in the closest
comparison ($768\times12$, $L=8$) the three $\UT_4$ seeds yield $15.3$k--$17.1$k
and the three $\UT_5$ seeds $18.9$k--$20.8$k. The ratios of sample complexities between groups
change with size. At $L=16$, $\UT_5$ needs $9.4$ times as many samples as
$\UT_4$ with $128\times4$ ($0.8$M), but $2.1$ and $2.3$ times as many with $512\times8$ and
$768\times12$, respectively. At both lengths, for $H_3$ and $\UT_4$ the larger models need $1.5$--$2.2$ times
as many samples as $128\times4$ at the same training budget. For $\UT_4$ at
$L=16$, the variants that output the lower layers reach $90\%$ on the top
coordinate at all three sizes, while the top coordinate alone does not reach
$90\%$ at any size by $N=2^{19}$.

\begin{table}[!htbp]
\centering
\small
\begin{tabular}{lcccccc}
\toprule
& \multicolumn{3}{c}{$L=8$} & \multicolumn{3}{c}{$L=16$}\\
\cmidrule(lr){2-4}\cmidrule(lr){5-7}
& $0.8$M & $25$M & $85$M & $0.8$M & $25$M & $85$M\\
\midrule
\multicolumn{7}{l}{\emph{T-nf, $\Nstar$ (fixed-length exact match)}}\\
$\Z^6$ & -- & 1.7k & 1.8k & -- & 1.6k & 2.1k\\
$H_3$ & 3.9k & 7.2k & 6.7k & 7.9k & 14.1k & 16.6k\\
$\UT_4$ & 10.4k & 18.7k & 16.1k & 22.1k & 39.6k & 49.2k\\
$\UT_5$ & 20.6k & 27.6k & 19.8k & 209k & 82.5k & 114k\\
\midrule
\multicolumn{7}{l}{\emph{$\UT_4$ output variants, top coordinate (greedy, nonzero top; as in \cref{tab:scaffold})}}\\
nf & & & & 33k & 66k & 66k\\
top-first & & & & 33k & 66k & 66k\\
top & & & & $>$ (.38) & $>$ (.14) & $>$ (.43)\\
\bottomrule
\end{tabular}
\caption{Scale check (package~11). Upper block: $\Nstar$ (90\% fixed-length
exact match, log-linearly interpolated, median-seed curve) for $128\times4$
($0.8$M; fixed-step runs of the same configuration from packages 3, 4, 7, 8
and 9 with seeds 0--2; most configurations were run in two of these packages,
and the two runs of a seed, which share data and initialization and differ only
through nondeterministic GPU kernels, are pooled; these values therefore differ
slightly from those in \cref{tab:lstm}), $512\times8$ ($25$M) and $768\times12$ ($85$M; 3
seeds each). ``--'': not run under the fixed-step protocol. Lower block: smallest $N$ on the grid
at which the greedily generated top coordinate is correct on $90\%$ of
test words with a nonzero top coordinate (median of 3 seeds, 6 for the
$0.8$M top-only variant); ``$>$'' means not reached by $2^{19}$, with the median accuracy at $2^{19}$ in
parentheses. The $0.8$M values are those of \cref{tab:scaffold}.}
\label{tab:scale}
\end{table}

\paragraph{Chain source.}
To test claim C5 at a larger size, package~13 repeats the package-6
comparison of \cref{sec:mathlib} (\emph{top} versus \emph{all}, $D=4,5$,
$K=16$, $n_{\mathrm{sub}}=1$ and $64$, generator seed $0$, $N=2^6$--$2^{15}$,
fixed-step protocol) with the $512\times8$ model ($25$M parameters, $\eta=10^{-3}$,
the value chosen on T-nf; not tuned on the chain source) and run seeds $0$ and
$1$ (160 models). \Cref{tab:scalechain} gives the reduction in the NLL of
novel statements. On held-out top-level statements from the original
library, training on all levels rarely lowers excess loss. With renaming
at $N=2^{10}$, it does lower excess loss for the $0.8$M model at both
depths, but not for the $25$M model. Without renaming, the two model
sizes show similar differences in excess loss (for example, $2.4$ versus $3.6$ bits for \emph{top} and
\emph{all}, $D=4$, $n_{\mathrm{sub}}=1$, $N=2^{12}$, at $25$M; $2.5$ versus $3.7$ at
$0.8$M). On novel statements, the reduction at $N=2^{10}$ with renaming
remains ($25\%$ and $18\%$ for $D=4,5$, against $29\%$ and $36\%$ at $0.8$M), and
without renaming the reduction at $N=2^{15}$ is similar ($15\%$ and $12\%$,
against $10\%$ and $11\%$). With renaming and $N=2^{12}$--$2^{14}$, the model trained on
top-level statements alone benefits more from the increase in model size
than the model trained on all levels. For example, at $D=4$ and $N=2^{12}$,
the NLL for \emph{top} falls from $399$ to $269$ bits. At $25$M parameters,
the relative reduction from training on all levels ranges from $-19\%$
to $+4\%$ across these budgets. Both seeds favor \emph{top} at
$D=4$, $N=2^{12}$ and at $D=5$, $N=2^{14}$. Across the four sources
and six budgets with $N\ge2^{10}$, \emph{all} yields a lower NLL in
$31$ of $48$ seed-wise comparisons at $25$M parameters and $43$ of $48$
at $0.8$M. With renaming, the benefit at $25$M therefore holds for small training sets but not consistently at intermediate sizes.

\begin{table}[!htbp]
\centering\small
\begin{tabular}{lcccccc}
\toprule
& \multicolumn{2}{c}{$N=2^{10}$} & \multicolumn{2}{c}{$N=2^{12}$} & \multicolumn{2}{c}{$N=2^{15}$}\\
\cmidrule(lr){2-3}\cmidrule(lr){4-5}\cmidrule(lr){6-7}
source & $0.8$M & $25$M & $0.8$M & $25$M & $0.8$M & $25$M\\
\midrule
$D=4$ & $7$ & $-1$ & $11$ & $2$ & $10$ & $15$\\
$D=5$ & $-7$ & $-1$ & $7$ & $-3$ & $11$ & $12$\\
$D=4$, renaming $64$ & $29$ & $25$ & $36$ & $-19$ & $18$ & $6$\\
$D=5$, renaming $64$ & $36$ & $18$ & $9$ & $-7$ & $23$ & $3$\\
\bottomrule
\end{tabular}
\caption{Chain source at two model sizes: reduction (\%) in the NLL of the
$2048$ novel top-level statements when training on all levels instead of
top-level statements only, $100\,(\mathrm{NLL}_{\mathit{top}}-\mathrm{NLL}_{\mathit{all}})/\mathrm{NLL}_{\mathit{top}}$
(median of 2 run seeds, best-NLL checkpoint; generator seed $0$; $K=16$).
$0.8$M: package~6 (values of \cref{tab:chaingen}); $25$M: package~13.}
\label{tab:scalechain}
\end{table}

\section{Positive monoids}
\label{app:positive}
The main E2 experiments allow cancellation, whereas the monoid models of
\citet[\S4.2--4.3]{aksenov2026compression} do not (\cref{sec:design}, ``Groups
rather than monoids''). To test whether cancellation affects the ordering of
the groups, package~12 repeats the T-nf experiments for $\Z^4$, $H_3$, $\UT_4$ and
$\UT_5$ at $L=8,16$ with words over the generators only (\texttt{--positive 1}):
letters are drawn uniformly from $S$ instead of $S\cup S^{-1}$, in training,
validation and test sets alike, so each input word represents an element of the positive
monoid. For $H_3$ this is the nonnegative Heisenberg monoid. We use
the default model, the fixed-step protocol and a common sample grid ($128\times4$, $N=2^8$--$2^{19}$, seeds 0--2). \Cref{tab:positive} compares $\Nstar$ with the
group values.

\begin{table}[!htbp]
\centering\small
\begin{tabular}{lcccccc}
\toprule
& \multicolumn{3}{c}{$L=8$} & \multicolumn{3}{c}{$L=16$}\\
\cmidrule(lr){2-4}\cmidrule(lr){5-7}
& group & monoid & ratio & group & monoid & ratio\\
\midrule
$\Z^4$ & 511 & 271 & 0.53 & 952 & 613 & 0.64\\
$H_3$ & 3.9k & 1.5k$^{\ast}$ & 0.39 & 7.9k & 7.6k & 0.97\\
$\UT_4$ & 10.4k & 4.1k & 0.39 & 22.1k & 26.7k & 1.21\\
$\UT_5$ & 20.6k & 5.2k & 0.25 & 209k & 188k & 0.90\\
\bottomrule
\end{tabular}
\caption{T-nf on groups and on their positive monoids: $\Nstar$ (90\%
fixed-length exact match, median-seed curve), and the ratio monoid/group.
Group values are those of the $0.8$M column of \cref{tab:scale} ($\Z^4$:
package~4, 2 seeds); monoid values are from package~12 (3 seeds).
$^{\ast}$Only $2^8=256$ positive words of length $8$ exist for $H_3$, and
$40$--$86\%$ of the fixed-length test words occur in the training sets at
$N=2^{10}$--$2^{12}$; for the other cells the overlap at $\Nstar$ is below
$8\%$.}
\label{tab:positive}
\end{table}

The ordering by class is the same for the monoids as for the groups at both
lengths: $\Z^4<H_3<\UT_4<\UT_5$. At $L=16$ the monoids need between $0.64$ and
$1.21$ times as many samples as the groups; at $L=8$ the corresponding
ratios range from $0.25$ to $0.53$. Positive words of a given length
reach fewer elements than words over $S\cup S^{-1}$, and every reachable element has nonnegative coordinates, which may explain the lower sample complexity at $L=8$. For $\UT_5$ at $L=16$, one of the three monoid
seeds does not reach $90\%$ by $2^{19}$, as for the group. Cancellation in the
inputs therefore does not determine the ordering in \cref{sec:groups}.

\section{Index of runs}
\label{app:runs}
\Cref{tab:runs} lists all training runs by package, with the sections
that use them.

\begin{table}[!htbp]
\centering\small
\begin{tabular}{lp{0.42\textwidth}rp{0.22\textwidth}}
\toprule
Package & Content & Models & Used in\\
\midrule
1 & T-nf panel, 10 groups (early-stopping protocol) & 2100 & \cref{sec:groups,sec:protocol,sec:capacity}\\
2 & T-eq; capacity check & 1740 & \cref{sec:teq,sec:capacity}\\
3 & protocol calibration; output variants; E1 & 1168 & \cref{sec:groups,sec:protocol,sec:scaffold,sec:e1results}\\
4 & LSTM; one-bit targets; $\UT_4$ output variants; probes; $F_2$ T-eq prediction dumps; scratchpad; E1 Zipf/depth; chain source; fixed-step panel & 1898 & \crefrange{sec:e1results}{sec:mathlib}\\
5 & chain-source variants & 580 & \cref{sec:mathlib}\\
6 & chain source, novel-statement test & 360 & \cref{sec:mathlib}\\
7 & panel at $L=24$; $\UT_4$ at $L=24,32$; $N$ up to $2^{19}$; $\UT_5$ output variants & 612 & \cref{sec:groups,sec:scaffold}\\
8 & output variants on one metric (greedy generation); $\UT_5$ subsets of intermediate layers; probe checkpoints & 1332 & \cref{sec:groups,sec:scaffold}\\
9 & top-first and single-coordinate targets ($\UT_4$); T-eq pipeline vs.\ direct on identical pairs; one-word control; E1 block-flat control and generator seeds; chain-source generator seeds & 968 & \cref{sec:groups,sec:scaffold,sec:teq,sec:e1results,sec:mathlib}\\
10 & top-only variant of $\UT_4$, seeds 3--5 & 72 & \cref{sec:groups,sec:scaffold}\\
11 & larger models ($512\times8$, $768\times12$): learning-rate calibration; T-nf for $\Z^6$, $H_3$, $\UT_4$, $\UT_5$; $\UT_4$ output variants & 732 & \cref{sec:groups,sec:scaffold,app:scale}\\
12 & T-nf on the positive monoids of $\Z^4$, $H_3$, $\UT_4$, $\UT_5$ & 288 & \cref{sec:design,app:positive}\\
13 & chain source at $512\times8$ (package-6 comparison, $D=4,5$) & 160 & \cref{app:scale}\\
\bottomrule
\end{tabular}
\caption{All training runs. Packages 1--2 use the early-stopping protocol, packages 3--13
the fixed-step protocol (\cref{sec:protocol}). Pilot runs (\cref{app:pilots}) are not
included.}
\label{tab:runs}
\end{table}
\FloatBarrier

\section{Data generation: complete procedures}
\label{app:generators}

The datasets are built by \texttt{ccl.datasets} from the groups in \texttt{ccl.groups}. A run's command line suffices to
regenerate its training, validation and test sets token by token. All randomness comes from seeded
pseudo-random number generators, and the training script generates its data
at the start of every run. The datasets of every run will also be released as files (\cref{app:datafiles}).

\subsection{Conventions common to all tasks}

\paragraph{Random number generators and seeds.}
Every dataset is drawn with its own generator, created from a fixed integer
seed and used for nothing else: Python's \texttt{random.Random(seed)}
(Mersenne Twister) everywhere except for T-eq examples, which use NumPy's
\texttt{default\_rng(seed)}. The seeds are listed in \cref{tab:seeds}. Here $\rs$ is the
\emph{run seed} (the option \texttt{--seed}, $\rs\in\{0,1,2\}$ in our sweeps, or $\{0,1\}$ where two seeds are used, and $\{3,4,5\}$ in package~10)
and $\sigma$ the \emph{source seed} (\texttt{--src\_seed}, default $0$),
which fixes the macro library of E1 and of the chain source. Validation and
test sets do not depend on $\rs$ or on the training-set size $N$, so all
models of one configuration are selected and scored on the same examples.
Validation and test sets are not deduplicated against the training set;
the \emph{novel} test view is defined in \cref{app:evalsets}.

\begin{table}[!htbp]
\centering\small
\begin{tabular}{lll}
\toprule
Object & Seed & Size \\
\midrule
Macro library (E1, chain source) & $\sigma$ & --- \\
Chain-source renaming pool & $\sigma+7919$ & $n_{\mathrm{sub}}$ permutations\\
Training set & $10000+\rs$ & $N$ (chain source: token budget)\\
Validation set & $55555$ & $1024$\\
Test set & $99999$ & $2048$\\
Fixed-length test set (T-nf) & $77777$ & $2048$\\
T-eq word pools (train / validation / test) & $11$ / $22$ / $33$ & see \cref{app:teq}\\
Novel top-level statements (chain source) & $31337$ & $2048$\\
Mini-batch indices & $\rs$ & $128$ per step\\
Model initialization (PyTorch) & $\rs$ & ---\\
\bottomrule
\end{tabular}
\caption{Seeds of the datasets, mini-batches and initialization. $\rs$: run seed; $\sigma$: source seed.}
\label{tab:seeds}
\end{table}

\paragraph{Sequences, vocabularies and loss masks.}
An example is a pair (token sequence, mask). The sequence starts with
\texttt{<bos>} and ends with \texttt{<eos>}; \texttt{<sep>} separates input
from output. The mask marks the tokens whose prediction enters the loss and
the exact-match criterion (orange in \cref{fig:arch}). The vocabularies,
in the order that fixes the token ids, are:
\begin{itemize}
  \item all tasks begin with \texttt{<pad>}, \texttt{<bos>}, \texttt{<sep>},
  \texttt{<eos>} (ids $0$--$3$);
  \item E2 (one vocabulary shared by all groups): \texttt{x0}, \texttt{X0}, \texttt{x1}, \texttt{X1}, \dots,
  \texttt{x5}, \texttt{X5} (generator $i$ and its inverse), the digits
  \texttt{0}--\texttt{9}, \texttt{-}, \texttt{,}, \texttt{|}, \texttt{/},
  \texttt{e}, then \texttt{g0}, \dots, \texttt{g11}; T-eq appends
  \texttt{yes}, \texttt{no};
  \item E1: \texttt{p0}, \dots, \texttt{p}$(k-1)$ (the primitives);
  \item chain source: \texttt{p0}, \dots, \texttt{p}$(k-1)$, then
  \texttt{L1}, \dots, \texttt{L}$D$ (level tokens).
\end{itemize}
An integer is written in decimal, one token per character, with a separate
\texttt{-} token for the sign: $-12$ is \texttt{- 1 2}.

\paragraph{Mini-batches.}
The training set is fixed before training starts. At each optimization
step, the generator \texttt{random.Random($\rs$)} draws $128$ indices
independently and uniformly, with replacement, from the training sequences (there are $N$ of them, except for the chain source, where $N$ is a token budget), and the
corresponding sequences, padded with \texttt{<pad>} to a common length,
form the batch. There are no epochs and no reshuffling.

\subsection{E1: hierarchical macro corpora}
\label{app:e1}

Parameters: $k$ primitives, depth $D$, $K$ macros on each of the levels
$1,\dots,D-1$, $K_{\mathrm{top}}$ macros on level $D$, definition length
$m$, Zipf exponent $s$, and $n$ top-level macros
per sample. All runs use $k=8$, $m=3$, $K=16$.

\paragraph{Library (hierarchical source).}
With a generator $R$ seeded by $\sigma$:
\begin{enumerate}
  \item Level $0$ is the list of primitives $0,1,\dots,k-1$.
  \item For $\ell=1,\dots,D$, let $n_\ell=K$ for $\ell<D$ and
  $n_D=K_{\mathrm{top}}$, and let $P$ be the list of level-$(\ell-1)$
  symbols (of length $k$ for $\ell=1$ and $n_{\ell-1}$ otherwise). Repeat
  until level $\ell$ has $n_\ell$ macros: draw an $m$-tuple of indices
  $(i_1,\dots,i_m)$, each independently and uniformly from
  $\{0,\dots,|P|-1\}$; if this tuple was drawn before at this level, discard
  it; otherwise append the macro with definition $P[i_1]\cdots P[i_m]$.
  
  \item Store every macro by its unwrapped primitive string. The top-level
  strings, each of length $m^D$, form the \emph{codebook}; the macro of
  rank $r$ ($r=1,\dots,K_{\mathrm{top}}$) is the $r$-th one created.
  \item Check unique decodability of the codebook with the
  Sardinas--Patterson algorithm. If it fails, repeat steps 1--3 with the
  same generator $R$, continuing its stream (at most $1000$ attempts). For
  the hierarchical source the first attempt always succeeds, because distinct
  tuples at every level give distinct codewords and distinct codewords of
  equal length are always uniquely decodable.
\end{enumerate}

\paragraph{Flat control (\texttt{--flat 1}).}
With the same seed $\sigma$, the codebook is $K_{\mathrm{top}}$ strings of
length $m^D$, each of whose symbols is drawn independently and uniformly
from the $k$ primitives; there are no lower levels. If the strings are not
all distinct (equivalently, not uniquely decodable), the whole codebook is
redrawn from the continuing stream.

\paragraph{Block-flat control (\texttt{--flat 2}).}
Level $1$ is built exactly as in the hierarchical source (same stream, so
the same $K$ level-1 macros). Each of the $K_{\mathrm{top}}$ codewords is
then an independent string of $m^{D-1}$ level-1 macros drawn uniformly,
again discarding repeated strings. The codewords share no higher-level macro definitions.

\paragraph{Sampling.}
The weight of the top macro of rank $r$ is $p_r=r^{-s}/Z$ with
$Z=\sum_{r'=1}^{K_{\mathrm{top}}}r'^{-s}$. A sample is built
with the generator of its dataset (\cref{tab:seeds}) by drawing
$n$ ranks independently from $p$ and concatenating their
codewords. The sequence is \texttt{<bos>}, the $nm^D$
primitive tokens, \texttt{<eos>}; every token after \texttt{<bos>} is
masked in (predicted). The exact entropy of a sample is
$nH(p)$ bits.

\paragraph{Configurations.}
The triple $(D,K_{\mathrm{top}},n)$ is
$(2,16,8)$, $(2,256,4)$, $(3,256,4)$ or $(3,1024,4)$ with $s\in\{0.5,1,1.5\}$ (packages 3--4), or
$(4,256,2)$ or $(4,1024,2)$ with $s=1$ (package 4). We compare flat
and hierarchical sources with the same parameters and the same $\sigma$.
Package 9 adds the block-flat control for $D=3,4$ and the source
seeds $\sigma=1,2$ (at $D=3$). Example (the source of \cref{sec:e1results} at $D=3$,
$K_{\mathrm{top}}=256$, run seed $0$, $N=2^{12}$):
\begin{center}\small
\texttt{python -m ccl.train --task macro --D 3 --m 3 --K 16 --K\_top 256
--n\_top 4 --k 8 --zipf 1.0 --flat 0 --n\_train 4096 --steps 20000 --eval\_every 1000 --seed 0
--out run.json}
\end{center}

\subsection{E2: T-nf}
\label{app:tnf}

\paragraph{Words.}
A group with $g$ generators has letters $0,\dots,2g-1$: letter $2i$ is
generator $i$ (token \texttt{x}$i$) and letter $2i+1$ its inverse (token
\texttt{X}$i$). A word is drawn by first drawing its length $n$ uniformly
from $\{1,\dots,L\}$ (or $n=L$ for the fixed-length test set), and then $n$
letters independently and uniformly from $\{0,\dots,2g-1\}$ (from the
even letters $\{0,2,\dots,2g-2\}$ with \texttt{--positive 1}, package~12). Words are
evaluated from left to right, $\bar w=a_1a_2\cdots a_n$, by multiplying the
current element on the right by one generator at a time, starting from the
identity.

\paragraph{Groups and normal forms.}

\begin{itemize}
  \item $\Z^d$ ($d=2,3,4,6$): the generators are the unit vectors $e_1,\dots,e_d$.
  The element is an integer vector $(c_1,\dots,c_d)$, output as
  $c_1$ \texttt{,} $c_2$ \texttt{,} \dots \texttt{,} $c_d$.
  \item $\UT_n(\Z)$ ($n=3,4,5$): the generators are $E_{i,i+1}$, $i=1,\dots,n-1$.
  Multiplying a matrix on the right by $E_{i,i+1}^{\pm1}$ adds $\pm$ column
  $i$ to column $i+1$. The element is the list of its entries above the
  diagonal in row-major order, $(1,2),(1,3),\dots,(1,n),(2,3),\dots,(n-1,n)$,
  output separated by \texttt{,}. For $H_3=\UT_3(\Z)$ this is
  $(x,z,y)$ in the notation of \cref{sec:growth}: the word $xyxy^{-1}y$ has
  output \texttt{2 , 1 , 1}.
  \item $BS(1,2)$: letters $0,1$ are $a^{\pm1}$ and $2,3$ are $t^{\pm1}$. The
  element is the affine map $u\mapsto2^ku+q$, stored as $(k,q)$ with $q$ an
  exact dyadic rational; right multiplication by $a^{\pm1}$ sends $q\mapsto
  q\pm2^k$, by $t^{\pm1}$ sends $k\mapsto k\pm1$. Writing $q=r/2^v$ in lowest
  terms, the output is $k$ \texttt{|} $r$ \texttt{/} $v$.
  \item $\Z_2\wr\Z$: letters $0$ and $1$ both toggle the lamp at the cursor
  ($a=a^{-1}$), and $2,3$ move the cursor by $\pm1$. The element is (set of
  lit positions, cursor $c$), output as $c$ \texttt{|} followed by the lit
  positions in increasing order separated by \texttt{,}.
  \item $F_2$: the element is the freely reduced word, kept by appending
  each letter and canceling it against the last letter when the two are mutually inverse. The output is one token per letter, \texttt{g}$j$ for letter $j$
  ($j=0,\dots,3$), or \texttt{e} for the identity.
\end{itemize}

\paragraph{Sequence.}
The sequence is \texttt{<bos>}, the word, \texttt{<sep>}, [extra input], the target tokens,
\texttt{<eos>}. The target tokens and \texttt{<eos>} are masked in;
everything before them is input. The extra input is empty except for the
hint variants below.

\paragraph{Output variants (\cref{sec:scaffold}).}
For $\UT_n$, let the \emph{weight-$w$ layer} be the entries $(i,i+w)$, in
row-major order, and the \emph{top coordinate} the entry $(1,n)$. A list of
integers is written separated by \texttt{,}; layers are separated by
\texttt{|}. The variants called \emph{top}, \emph{top+hint}, \emph{hint-all},
\emph{ab$\to$top} and \emph{top-first} in \cref{sec:scaffold} are \texttt{center},
\texttt{center\_hint}, \texttt{hint\_all}, \texttt{abfirst} and \texttt{topfirst}.
\begin{itemize}
  \item \texttt{nf}: the normal form above.
  \item \texttt{center}: the top coordinate only.
  \item \texttt{center\_hint}: input extended by the weight-1 layer and
  \texttt{|}; output the top coordinate.
  \item \texttt{hint\_all}: input extended by all coordinates of weight
  $<n-1$ (row-major) and \texttt{|}; output the top coordinate.
  \item \texttt{abfirst}: weight-1 layer \texttt{|} top coordinate.
  \item \texttt{byweight}: layers $1,2,\dots,n-1$ in this order.
  \item \texttt{lay\_}$w_1w_2\cdots$: layers $w_1,w_2,\dots$, each followed
  by \texttt{|}, then the top coordinate (e.g.\ \texttt{lay\_2} is
  w2$\to$top).
  \item \texttt{topfirst}: the top coordinate, then layers $1,\dots,n-2$,
  each preceded by \texttt{|}.
  \item \texttt{coord\_}$ij$: the single entry $(i{+}1,j{+}1)$.
  \item \texttt{center\_sign}, \texttt{center\_parity}: one token,
  \texttt{1} if the top coordinate is positive (respectively odd), else
  \texttt{0}.
  \item \texttt{scratch4} (any group): the normal forms of the prefixes of
  length $\lfloor nq/4\rfloor$, $q=1,2,3$, each followed by \texttt{|}, then
  the normal form of the word.
\end{itemize}

\paragraph{Example command.}
\begin{center}\small
\texttt{python -m ccl.train --task group --group UT4 --L 16 --target nf
--n\_train 32768 --steps 20000 --eval\_every 1000 --seed 0 --out run.json}
\end{center}
Group names: \texttt{Z2}, \texttt{Z3}, \texttt{Z4}, \texttt{Z6},
\texttt{UT3}, \texttt{UT4}, \texttt{UT5}, \texttt{BS12},
\texttt{Lamplighter}, \texttt{F2}.

\subsection{E2: T-eq}
\label{app:teq}

\paragraph{Word pools.}
A pool for $(G,L)$ and seed $\ps$ is built with \texttt{random.Random($\ps$)}.
Words of length exactly $L$ with uniform letters are generated in chunks of
$2^{15}$. For each word we record its element (through its normal form) and
its image in the abelianization $G^{\mathrm{ab}}$:
$\Z^d$: the vector itself;
$\UT_n$: the weight-1 layer;
$F_2$: the exponent sums of the two generators;
$BS(1,2)$: the $t$-exponent $k$;
$\Z_2\wr\Z$: (number of lit lamps mod $2$, cursor).
We keep a running count of \emph{colliding pairs}, unordered pairs of pool
words with the same element, and stop at the end of the first chunk at which
this count reaches the target $T$, or when the pool has $2^{22}$ words. The
training pool has $\ps=11$, $T=2^{18}$; the validation and test pools have
$\ps=22$ and $\ps=33$, $T=2^{13}$.

\paragraph{Examples.}
With \texttt{default\_rng} seeded as in \cref{tab:seeds}, examples
$j=0,1,\dots,N-1$ are drawn as follows. Let $n_g$ be the number of pool
words with element $g$.
\begin{enumerate}
  \item Even $j$ (positive): choose an element $g$ with probability
  proportional to $\binom{n_g}{2}$; choose two different pool entries with element $g$ uniformly; if they are equal as strings, redraw the element and both entries. Label
  \texttt{yes}.
  \item Odd $j$ (negative): give each pool word $w$ the weight $n_{\bar w}-1$.
  Keep the abelianization classes that contain words of positive weight with
  at least two different elements (for abelian $G$, where no such class
  exists, use one class containing all words of positive weight). Choose a
  class with probability proportional to its total weight, then two words
  independently, with replacement, with probability proportional to their
  weight; if they represent the same element, redraw the class and both words. Label \texttt{no}.
  \item Swap the two words with probability $1/2$.
\end{enumerate}
The sequence is \texttt{<bos>} $u$ \texttt{<sep>} $v$ \texttt{<sep>}
label \texttt{<eos>}; only the label and \texttt{<eos>} are masked in. The
one-word control (\cref{sec:teq}) deletes $v$ and its \texttt{<sep>}.

\subsection{Chain source}
\label{app:chain}

Parameters: $k=8$ primitives, depth $D$, $K$ macros per intermediate level,
$K_{\mathrm{top}}=1024$, $b$ slots per definition of which $\nref$ are
references to the level below (default $b=5$, $\nref=2$; thin chains
$b=4$, $\nref=1$), reuse exponent $s_{\mathrm{r}}=1.25$, top-level Zipf
exponent $1$, and renaming pool size $n_{\mathrm{sub}}$ (default $1$).

\paragraph{Library.}
With a generator $R$ seeded by $\sigma$:
\begin{enumerate}
  \item If $n_{\mathrm{sub}}>1$, build the renaming pool with a separate
  generator seeded by $\sigma+7919$: the identity permutation of the $k$
  primitives, then $n_{\mathrm{sub}}-1$ uniformly random permutations
  (shuffles).
  \item For $\ell=1,\dots,D$, with $n_\ell=K$ ($\ell<D$) or
  $K_{\mathrm{top}}$ ($\ell=D$) and $P$ the list of level-$(\ell-1)$
  strings (the $k$ primitives for $\ell=1$), set the reference weights
  $w_r=1$ for $\ell=1$ and $w_r=(r+1)^{-s_{\mathrm{r}}}$, $r=0,\dots,|P|-1$,
  for $\ell\ge2$. Repeat until level $\ell$ has $n_\ell$ macros:
  \begin{enumerate}
    \item choose the $\nref$ reference slots among positions
    $1,\dots,b$ uniformly without replacement;
    \item for each position in order: at a reference slot, draw $r$ with
    probability $w_r/\sum w$ and (if $n_{\mathrm{sub}}>1$) a permutation
    $\pi$ uniformly from the pool, and append the string $P[r]$ with every
    primitive renamed by $\pi$; at any other position append one primitive
    drawn uniformly;
    \item discard the resulting primitive string if it already occurs at
    level $\ell$.
  \end{enumerate}
  \item All level-$\ell$ strings have the same length $U_\ell$, with
  $U_1=b$ and $U_\ell=\nref\, U_{\ell-1}+(b-\nref)$; write $U=U_D$.
  \item Flat regime: continuing with $R$, replace level $D$ by
  $K_{\mathrm{top}}$ distinct uniformly random primitive strings of length
  $U$.
\end{enumerate}
At $\ell=1$ the references point to primitives with uniform weights, so a
level-1 definition is $b$ uniform primitives.

\paragraph{Samples.}
A top-level sample is the string of rank $r$ ($r=1,\dots,K_{\mathrm{top}}$, in order of creation) of level $D$, drawn with
probability $\propto r^{-1}$. A training set with budget $N$ is drawn by
repeating until at least $NU$ primitive tokens have been produced:
\emph{top} and \emph{flat} draw a top-level sample;
\emph{all} draws a level $\ell$ uniformly from $\{1,\dots,D\}$, then a
top-level sample if $\ell=D$ and otherwise a uniformly random level-$\ell$
macro. Validation and test sets consist of $1024$ and $2048$ top-level
samples. The sequence starts with \texttt{<bos>} and \texttt{L}$\ell$, followed by
the primitive tokens and \texttt{<eos>}. The loss mask selects only
positions after the level token.

\paragraph{Novel statements.}
With \texttt{random.Random(31337)}, new top-level strings are generated by
the step 2 procedure for level $D$ (same weights and renaming pool) and
kept if they are neither in the library nor already kept, until $2048$
are collected. The generating-process code length reported in
\cref{tab:chaingen} is the mean of $-\log_2$ of the probability of these
choices: $\log_2\binom{b}{\nref}$ for the slots, $-\log_2(w_r/\sum w)$ per
reference, $\log_2 n_{\mathrm{sub}}$ per renaming and $\log_2k$ per
primitive.

\paragraph{Example command.}
\begin{center}\small
\texttt{python -m ccl.train --task chain --D 4 --K 16 --K\_top 1024 --b 5
--deep 2 --reuse\_s 1.25 --zipf 1.0 --n\_sub 1 --regime all --n\_train 4096
--gen\_test 2048 --steps 20000 --eval\_every 1000 --seed 0 --out run.json}
\end{center}
Here \texttt{--deep} is $\nref$ and \texttt{--reuse\_s} the Zipf exponent of the references.

\subsection{Sweeps and correctness tests}

The command line of every run is stored in its result file, and the
sweeps are generated by the scripts \texttt{gpu\_sweep\_p1.py} to
\texttt{gpu\_sweep\_p4.py} and \texttt{queue\_p4g.py} to
\texttt{queue\_p9.py} of the released code (\cref{tab:runs}); the
commands of package~10 are listed in \texttt{runs/p10a/cmds.txt}, package~11 is generated by \texttt{queue\_c6.py}, package~12 by \texttt{queue\_p12.py} and package~13 by \texttt{queue\_c6chain.py}. Settings not given on a command line take the defaults
used throughout this appendix ($n_{\mathrm{val}}=1024$,
$n_{\mathrm{test}}=2048$, $\sigma=0$, $k=8$, $m=3$, $K=16$).

\paragraph{Correctness tests.}
\begin{itemize}
  \item For every group, inserting a defining relator (a word that represents
  $e$, such as $tat^{-1}a^{-2}$ in $BS(1,2)$), or a conjugate of
  one, at a random position of a random word leaves the normal form
  unchanged.
  \item Ball sizes of $\Z^2$ match the closed form $2r^2+2r+1$.
  \item For T-eq: commutators map to the identity in the abelianization,
  labels are correct, classes are balanced, and every non-abelian negative
  shares the abelianization of its partner.
\end{itemize}
The code, the test suite and the result file of every run are available at
\codeurl.

\subsection{Exported datasets}
\label{app:datafiles}

We plan to deposit the exported files in a public archive with a
persistent identifier. In the meantime, readers can regenerate them with
\texttt{ccl.export\_data}. We used this tool to export the training,
validation and test sets for all $12{,}010$ runs in packages 1--13
(\cref{tab:runs}). The tool calls \texttt{ccl.datasets}, the same module
used by the released training script (see the check below). There
are $322$ data configurations ($142$ T-nf, $50$ T-eq, $44$ E1 and $86$
chain-source), $2.0$\,GB compressed. A data configuration is the set of
arguments that determine the data (\cref{tab:dataargs}); model and optimizer
arguments do not. Each configuration is a directory with a file
\texttt{config.json} and gzipped JSON-lines files:
\begin{itemize}
  \item \texttt{train\_s}$\rs$\texttt{.jsonl.gz}, one per run seed $\rs$, at the
  largest $N$ used with that seed. Because every training set is drawn
  example by example from one seeded stream, the training set of a smaller
  $N$ is the first part of this file: the first $N$ lines for T-nf and E1,
  and for the chain source, where $N$ is a token budget, the number of lines
  that \texttt{config.json} lists for each $N$ used. T-eq has one file per
  $N$.
  \item \texttt{val.jsonl.gz} and \texttt{test.jsonl.gz}, shared by all seeds
  and all $N$; \texttt{test\_fixedL.jsonl.gz} (T-nf, words of length exactly
  $L$); \texttt{test\_gen.jsonl.gz} (chain source, the novel top-level
  statements of \cref{sec:mathlib}).
\end{itemize}
Each line is one example, \texttt{\{"input": \dots, "output": \dots\}}, with
tokens separated by spaces; the model is trained to predict \texttt{output}
after \texttt{input}. For T-nf the input is the word (\texttt{x}$i$ is
generator $i$, \texttt{X}$i$ its inverse) and the output the normal form;
for T-eq the input is \texttt{$u$ <sep> $v$} (only $u$ in the one-word
control) and the output \texttt{yes} or \texttt{no}; for E1 the input is
empty and the output is the sample; for the chain source the input is the
level token, which is not scored. \texttt{config.json} also lists the
vocabulary in token-id order and the runs that used the configuration.

\begin{table}[!htbp]
\centering\small
\begin{tabular}{ll}
\toprule
Task & Arguments that determine the data\\
\midrule
T-nf & group, $L$, output variant (\texttt{--target}), fixed length, positive words (\texttt{--positive})\\
T-eq & group, $L$, train-pool size (\texttt{--pool\_pairs}), one-word control\\
E1 & $D$, $m$, $K$, $K_{\mathrm{top}}$, $k$, $n$, Zipf exponent, flat/hierarchical/block-flat, $\sigma$\\
Chain & $D$, $K$, $K_{\mathrm{top}}$, $k$, $b$, $\nref$, $s_{\mathrm{r}}$, Zipf exponent, $n_{\mathrm{sub}}$, regime, $\sigma$, number of novel statements\\
\bottomrule
\end{tabular}
\caption{Arguments that determine a data configuration. Together with the
run seed $\rs$ and the set sizes they fix every example (\cref{tab:seeds}).}
\label{tab:dataargs}
\end{table}

\paragraph{Check against the runs.}
For each exported run, \texttt{ccl.export\_data} recomputes the statistics recorded in the result
file. It checks the overlap between training and test sets and, for the
chain source, the number of training sequences. These statistics match
exactly for all $12{,}010$ runs of packages 1--13.

\section{Model and training: complete procedures}
\label{app:training}

The model and training follow the released code (\texttt{ccl.model}, \texttt{ccl.train}). One \emph{run}
trains one model for one configuration and one run seed $\rs$, and writes a
result file containing its full command line, the evaluation history and
the selected evaluations. Data are generated as in \cref{app:generators}.

\subsection{Model}
\label{app:model}

\paragraph{Transformer.}
Let $V$ be the vocabulary size, $\dm$ the hidden width, $\nlay$ the number
of layers, and $\nh$ the number of attention heads. By default $(\dm,\nlay,\nh)=
(128,4,4)$, $(256,6,8)$ in the capacity check, and $(512,8,8)$ and $(768,12,12)$ in the scale check (\cref{app:scale}). For an input
$t_1,\dots,t_T$:
\begin{enumerate}
  \item $x_i=E[t_i]+P[i]$, with a learned token embedding $E\in\mathbb
  R^{V\times\dm}$ and a learned absolute position embedding
  $P\in\mathbb R^{T_{\max}\times\dm}$; $T_{\max}$ is one more than the
  length of the longest sequence in the training, validation and test sets
  of the run.
  \item Each of the $\nlay$ layers computes
  \[
    x\leftarrow x+\mathrm{MHA}(\mathrm{LN}_1(x)),\qquad
    x\leftarrow x+W_2\,\mathrm{GELU}(W_1\,\mathrm{LN}_2(x)+b_1)+b_2,
  \]
  with $W_1\in\mathbb R^{4\dm\times\dm}$, $W_2\in\mathbb R^{\dm\times4\dm}$ and the
  exact (erf) GELU activation; $\mathrm{LN}_1$ and $\mathrm{LN}_2$ are layer
  normalizations. MHA is standard multi-head self-attention with $\nh$ heads
  of width $\dm/\nh$ and an output projection. A causal mask lets position $i$
  attend only to positions $1,\dots,i$, and \texttt{<pad>} positions are
  excluded as keys.
  \item A final layer normalization and a linear map $\mathbb R^{\dm}\to\mathbb
  R^V$ without bias give the logits; the output map is not tied to $E$.
\end{enumerate}
All layer normalizations have a learned scale and shift and
$\epsilon=10^{-5}$. There is no dropout.

\paragraph{Initialization.}
With PyTorch seeded by $\rs$, every weight matrix of a linear map
(the feed-forward block $W_1,W_2$, the attention output projection, the final output map) and both embedding
tables are drawn from $\mathcal N(0,0.02^2)$; the biases of the linear maps are set to
$0$. The joint query/key/value projection of the attention keeps PyTorch's
default (Xavier-uniform weights, zero bias). Layer normalizations start at
scale $1$ and shift $0$.

\paragraph{Parameter count.}
Excluding the position table, the model has $0.80$M parameters for $128\times4$,
$4.8$M for $256\times6$, $25.3$M for $512\times8$ and $85.1$M for $768\times12$ (the exact number depends slightly on $V$).

\paragraph{LSTM baseline.}
The baseline has a token embedding of width $256$ (no position embedding), a 2-layer LSTM with
hidden size $256$, a layer normalization and a bias-free linear map to the
logits, with PyTorch's default initialization.

\subsection{Objective and optimization}
\label{app:optim}

\paragraph{Loss.}
For a batch, let $\mathcal T$ be the set of target positions, those marked
by the loss masks of \cref{app:generators}. The loss is the mean over
$\mathcal T$ of $-\ln p_\theta(t_{i+1}\mid t_1,\dots,t_i)$, i.e.\ a mean
over target tokens, not over sequences.

\paragraph{Optimizer and schedule.}
We use AdamW with learning rate $\eta$ ($10^{-3}$ unless stated; $3\times10^{-4}$
and $3\times10^{-3}$ in the protocol calibration; $3\times10^{-4}$ for $768\times12$; $\{10^{-4},3\times10^{-4},10^{-3}\}$ in the learning-rate calibration of package~11), $\beta=(0.9,0.98)$,
$\epsilon=10^{-8}$, and weight decay $0.1$ applied to all parameters
(including embeddings, biases and layer normalizations). Before each update
the gradient is clipped to global norm $1$. At update $t=1,\dots,S$ the
learning rate is
\[
  \eta_t=\eta\cdot\min\Bigl(1,\frac{t}{200}\Bigr)\cdot
  \frac12\Bigl(1+\cos\frac{\pi(t-1)}{S}\Bigr),
\]
a linear warmup over the first $200$ updates multiplied by a cosine decay
over the whole run. Each update uses a batch of $128$ examples drawn as in
\cref{app:generators}.

\paragraph{Number of updates.}
In the \emph{fixed-step protocol} (packages 3--13), $S$ is fixed ($20$k; $40$k in the
protocol calibration) for every $N$, without early stopping.
In the \emph{early-stopping protocol} (packages 1--2), the number of updates is
\[
  S=\min\bigl(S_{\max},\max(S_{\min},\lfloor100N/128\rfloor)\bigr),
\]
i.e.\ 100 epochs clipped to
$[S_{\min},S_{\max}]$, with $S_{\max}=20$k ($40$k in the capacity check)
and $S_{\min}=5$k ($10$k for T-eq), and with early stopping: from update
$S_{\min}$ onward, training stops at an evaluation at which the validation
exact match either has not strictly improved for $p$ consecutive evaluations
($p=5$; $p=10$ for T-eq), or has reached $0.999$. The cosine schedule is
defined with the planned $S$, so an early stop ends it before it has fully decayed.

\subsection{Evaluation during training}
Every $1000$ updates and after the last update, the model is evaluated on
the validation and test sets, and the evaluation used for reporting is
selected on the validation set. \Cref{app:evaluation} specifies how we select checkpoints and aggregate
their results.

\subsection{Settings by package, hardware and determinism}

\begin{table}[!htbp]
\centering\small
\begin{tabular}{llp{0.5\textwidth}}
\toprule
Package & Protocol & Updates and other settings\\
\midrule
1 & early-stopping & $S_{\max}=20$k, $S_{\min}=5$k, $p=5$\\
2 & early-stopping & T-eq: $S_{\max}=20$k, $S_{\min}=10$k, $p=10$; capacity check:
$S_{\max}=40$k, $S_{\min}=5$k, $p=5$\\
3 & fixed-step & calibration: $40$k, $\eta\in\{3\times10^{-4},10^{-3},3\times10^{-3}\}$; other: $20$k\\
4--10, 12 & fixed-step & $20$k\\
11 & fixed-step & $20$k; $\eta=10^{-3}$ ($512\times8$), $3\times10^{-4}$ ($768\times12$); calibration: $\eta\in\{10^{-4},3\times10^{-4},10^{-3}\}$\\
13 & fixed-step & $20$k; $512\times8$, $\eta=10^{-3}$\\
\bottomrule
\end{tabular}
\caption{Training settings that differ between packages; everything else is
as in this appendix. Evaluations every $1000$ updates in all packages.}
\label{tab:protocols}
\end{table}

Packages 1--8, 10 and 12 ran on a single NVIDIA H100 NVL GPU shared by several
concurrent runs, and package~9 ran on three NVIDIA RTX A6000 GPUs. In package~11 the
calibration and $300$ of the $768\times12$ runs ran on the H100 GPU, and the
$512\times8$ runs and the other $60$ $768\times12$ runs (seed $2$ of five
configurations; each per-seed learning curve uses one GPU type) on the A6000 GPUs. In package~13, seed $0$ ran on the H100 GPU and seed $1$ on the A6000 GPUs. The wall-clock times recorded in the result files of the
$12{,}010$ runs sum to about $2{,}410$ hours (about $870$ for packages 1--8,
10 and 12, $240$ for package~9, $1{,}000$ for package~11, $300$ for package~13); since several runs shared a GPU at a time,
the GPU time used is smaller. On GPUs,
float32 matrix products use TF32 (\texttt{torch.set\_float32\_matmul\_precision("high")})
and the loss computation is compiled with
\texttt{torch.compile(mode="reduce-overhead")} in packages 1--8 (except the LSTM runs of package~4), 10 and 12, and in the
calibration and $768\times12$ runs of package~11 on the H100 GPU, and in seed $0$ of package~13; AdamW uses PyTorch's fused
implementation. Data, initialization and batch order are determined by the seeds, but runs are not bitwise reproducible across GPU types or
software versions, because of TF32 arithmetic and nondeterministic GPU
kernels.

\paragraph{Example.}
One of the runs behind \cref{tab:protocol} ($\UT_4$, $L=16$,
fixed-step protocol, $\eta=10^{-3}$, $N=2^{15}$, run seed $0$):
\begin{center}\small
\texttt{python -m ccl.train --task group --group UT4 --L 16 --n\_train 32768
--lr 1e-3 --steps 40000 --eval\_every 1000 --patience 0 --epochs 0
--seed 0 --device cuda --compile reduce-overhead --out run.json}
\end{center}

\section{Evaluation: complete procedures}
\label{app:evaluation}

\begin{sloppypar}\noindent The code is in \texttt{ccl.train} (evaluation during training),
\texttt{ccl.analyze}, \texttt{ccl.analyze\_nstar}, \texttt{ccl.analyze\_p3},
\texttt{ccl.analyze\_p4}, \texttt{ccl.analyze\_p5}, \texttt{ccl.coverage},
\texttt{ccl.analyze\_cov}, \texttt{ccl.analyze\_e1\_cost}, \texttt{ccl.analyze\_e1\_local},
\texttt{ccl.analyze\_p9}, \texttt{ccl.probe\_ut4}, \texttt{check\_eq\_leak.py} and \texttt{make\_figures.py}.
\end{sloppypar}

\subsection{Evaluation sets}
\label{app:evalsets}

All sets are generated as in \cref{app:generators}, with the seeds of
\cref{tab:seeds}, and, except for the novel view, do not depend on the run seed or on $N$.
\begin{itemize}
  \item \emph{Validation} ($1024$ examples): drawn from the training
  distribution (for the chain source, top-level samples only, as for the test set) and used only to select checkpoints and, in the early-stopping protocol, to stop
  early.
  \item \emph{Test} ($2048$ examples): drawn from the training
  distribution. For T-nf this means word lengths uniform in
  $\{1,\dots,L\}$; for T-eq, pairs from the test pool (seed $33$); for E1,
  samples of the source; for the chain source, top-level samples only.
  \item \emph{Fixed-length} (T-nf, $2048$ examples): words of length
  exactly $L$. It contains the longest words and is least affected by
  memorization; it is the default view for $\Nstar$.
  \item \emph{Novel} (T-nf, T-eq): the test examples whose full sequence
  (input and target) does not occur in the training set. For T-nf and
  two-word T-eq the target is determined by the input, so this is the set of
  test examples whose input does not occur in training; in the one-word
  control the same word can occur with either label, so the two sets differ
  (we do not report the novel view for that control). Its size varies with
  $N$ and is recorded.
  \item \emph{Novel statements} (chain source, $2048$): new top-level
  macros, none of which occurs in training (\cref{app:chain}).
\end{itemize}
For every run we also record the fraction of test sequences that occur in the
training set.

\subsection{Metrics}
\label{app:metrics}

We evaluate every example in a set using batches of $512$. Let $\mathcal T(x)$ be the target positions of a
sequence $x$ (\cref{app:generators}).
\begin{itemize}
  \item \emph{NLL} (bits per sequence): $\sum_{i\in\mathcal T(x)}
  -\log_2p_\theta(t_{i+1}\mid t_1,\dots,t_i)$, averaged over the set. The
  NLL per token divides the total by the total number of target positions.
  \item \emph{Excess loss}: the test NLL per sequence minus the exact
  entropy of a sequence, $nH(p)$ for E1 and $H(p)$ for the
  chain source. Its expectation is the Kullback--Leibler divergence $D_{\mathrm{KL}}(\text{source}\,\|\,\text{model})$, so it is non-negative up to sampling noise of the
  finite test set.
  \item \emph{Exact match} (teacher forcing): the fraction of sequences in
  which, at every $i\in\mathcal T(x)$, the most likely token under
  $p_\theta(\cdot\mid t_1,\dots,t_i)$ is $t_{i+1}$. Ties in the arg max are
  resolved by the lowest token id. This equals exact match under greedy
  generation: if every teacher-forced prediction is right, greedy generation
  reproduces the answer token by token; otherwise both fail at the first
  wrong position.
  \item \emph{Per-field exact match} (T-nf, fixed-length set): the output is
  split into fields at the separator tokens (\texttt{,}, and also
  \texttt{|} for the output variants); a field is correct if all its
  tokens are, under teacher forcing. For $\UT_n$ with the \texttt{nf} target
  the fields are the matrix entries in row-major order.
\end{itemize}
For T-eq the exact match is the accuracy of the \texttt{yes}/\texttt{no}
token (together with \texttt{<eos>}).

\subsection{Evaluation schedule and checkpoint selection}
\label{app:selection}

The metrics above are computed on all sets every $1000$ updates and after
the last update. Two evaluations are selected using the validation set alone:
\begin{itemize}
  \item \emph{best}: the evaluation with maximal validation exact match, with ties broken by lower
  validation NLL and then by the earlier evaluation; used for E2.
  \item \emph{best-NLL}: the evaluation with minimal validation NLL; used for E1 and the chain
  source, where the exact match of a whole sample is not a meaningful
  target.
\end{itemize}
We report the test, fixed-length or novel-set metric at the checkpoint
selected on validation data.

\paragraph{Greedy generation.}
For each output variant (\cref{sec:scaffold}), we restore the selected
checkpoint and generate answers greedily for the fixed-length test words.
The decoding budget is the length of the longest gold answer in the
batch plus $4$ tokens. We truncate each output at its first \texttt{<eos>}. The top
coordinate is read from the generated tokens at its place in the output
format of the variant (the last integer for the variants that end with it,
the first for \texttt{topfirst}, entry $(1,n)$ for \texttt{nf}); it counts
as correct only if it equals the gold value as a string. We report its
accuracy on all test words and on those whose top coordinate is nonzero
(the metric in \cref{tab:scaffold,fig:scaffold}).

\paragraph{T-eq through normal forms.}
A T-nf model with the \texttt{nf} target decides the T-eq test pairs (the
same pairs as the direct T-eq models: test pool $\ps=33$, seed $99999$) by
generating the normal form of each word greedily and answering
\texttt{yes} iff the two generated token strings are identical. We report
the accuracy overall and separately on positive and negative pairs.

\paragraph{One-word control.}
A T-eq model is trained and tested with the second word removed
(\cref{app:teq}); accuracy above $0.5$ measures how much the label can be
predicted from one word alone.

\subsection{Aggregation over seeds and training-set sizes}
\label{app:aggregation}

\paragraph{Curves.}
For a configuration (task, group or source, $L$, output variant, model,
protocol) and each grid value of $N$, we collect the selected quantity
over the run seeds. The \emph{seed-mean curve} averages them; the
\emph{median-seed curve} takes their median. \Cref{tab:evalmap} lists the aggregation used for each table and figure.

\paragraph{Sample complexity $\Nstar$.}
$\Nstar$ is the first $N$ on the grid at which the curve reaches $0.9$,
interpolated linearly in $\log N$ between this grid point $N_1$ and the
previous one $N_0$:
\[
  \log\Nstar=\log N_0+\frac{0.9-a_0}{a_1-a_0}\,(\log N_1-\log N_0),
\]
where $a_0<0.9\le a_1$ are the curve values. If the curve never reaches
$0.9$, $\Nstar$ is \emph{censored} and reported as $>N_{\max}$; if it is
already at least $0.9$ at the smallest $N$, it is at the \emph{grid floor}
and reported as $\le N_{\min}$. A curve that crosses $0.9$ and later falls
below it again is assigned its first crossing.

\paragraph{Per-seed spread and $\kappa$.}
The per-seed value $\Nstar_{\rs}$ is computed in the same way from the curve
of seed $\rs$ alone (the runs with run seed $\rs$ at every $N$). The spread is the
standard deviation of $\log_2\Nstar_{\rs}$ over the seeds that reach $0.9$, and
the number of censored seeds is reported. The exponent $\kappa$ is the
least-squares slope of $\log\Nstar$ against $\log L$ over the lengths at
which $\Nstar$ is neither censored nor at the floor (at least three; the
fitted range is stated).

\paragraph{$N_2$ for E1.}
$N_2$ is the $N$ at which the median-seed excess-loss curve falls to $2$
bits per sample, interpolated linearly in $\log N$ and $\log(\text{excess})$
between the two grid points around the crossing.

\paragraph{Plots.}
In \cref{fig:nstar} a point at the grid floor is drawn at $N_{\min}$, and a
censored length is drawn as an open marker at $N_{\max}$ with an upward
arrow. In \cref{fig:e1} excess losses below $0.05$ bits are drawn at
$0.05$ (logarithmic axis). Bands in \cref{fig:scaffold} span the minimum
and maximum over seeds.

\subsection{Baselines and auxiliary analyses}
\label{app:auxiliary}

\paragraph{Finite-length coverage baselines (\cref{tab:coverage}).}
For a group $G$, a length $L$ and a seed $\rs\in\{0,1,2\}$:
\begin{enumerate}
  \item Draw $20000$ test words of length exactly $L$ with uniform letters,
  and an unbounded stream of training words drawn exactly like T-nf
  training words (length uniform in $\{1,\dots,L\}$, uniform letters). For
  $\Z^d$ and $\UT_n$ both come from NumPy's \texttt{default\_rng($\rs$)}
  (test words first); for the other groups the test words come from
  \texttt{random.Random($\rs+77$)} and the stream from
  \texttt{random.Random($\rs+1$)}.
  \item \emph{Joint coverage} at $N$: the fraction of test words whose
  normal form occurs among the normal forms of the first $N$ training
  words; this is the accuracy of an idealized learner that answers correctly exactly when the answer occurs among the training answers.
  \item \emph{Coordinate-wise coverage} at $N$ ($\Z^d$ and $\UT_n$ only):
  the fraction of test words such that, for every coordinate, the test
  value occurs at that coordinate among the first $N$ training words.
  \item Both are recorded at $N=2^0,2^1,\dots,2^{23}$, and the baseline
  $\Nstar$ of each seed is the crossing of $0.9$ as above. We report the
  median over the three seeds, and for joint coverage that never reaches
  $0.9$ its accuracy at $2^{23}$.
\end{enumerate}
The measured column of \cref{tab:coverage} is the T-nf $\Nstar$ of
\cref{tab:p1}.

\paragraph{Local statistics of E1 sources.}
For each source (seeds $\sigma\in\{0,1,2\}$) we concatenate samples, drawn
with \texttt{random.Random(123)}, into one stream of at least $2\times10^6$
tokens (so transitions between samples are included). From the empirical
counts we compute the plug-in unigram entropy $H_1$ and the conditional
entropies $H_{2|1}$ and $H_{3|2}$ of a token given the previous token and
the previous two tokens. Over the codebook we count the distinct length-$m$ prefixes of
the codewords and the distinct aligned length-$m$ blocks.

\paragraph{Linear probes.}
For a saved $\UT_4$ model we draw $6000$ fixed-length words
(\texttt{random.Random(4242)}) in the input format of its output variant,
and take the hidden state after each layer (before the final layer
normalization) at the last input position, the token before the first
target. For each commutator weight $w\in\{1,2,3\}$, a ridge regression
from the hidden state (with a constant feature appended) to the
weight-$w$ coordinates, $\hat\beta=(H^\top H+10^{-2}I)^{-1}H^\top Y$, is
fitted on the first $4000$ words, and $R^2=1-\sum(\hat y-y)^2/\sum(y-\bar
y)^2$, pooled over the coordinates of that weight, is computed on the
remaining $2000$. For each model, we take the highest $R^2$ across layers. We report the
median and range of those values over seeds.

\clearpage
\subsection{Sources of the tables and figures}
\label{app:evalmap}

\begin{table}[!htbp]
\centering\footnotesize
\begin{tabular}{p{0.15\textwidth}p{0.25\textwidth}p{0.27\textwidth}p{0.22\textwidth}}
\toprule
Item & Runs (\cref{tab:runs}) & Quantity & Aggregation\\
\midrule
\cref{tab:e1}, \cref{fig:e1} & E1, packages 3--4 (block-flat curves in \cref{fig:e1}: package 9) & test excess loss, best-NLL; $N_2$ & median of 2 seeds\\
\cref{tab:p1} & T-nf panel, package 1 & fixed-length exact, best; $\Nstar$ & seed mean, 3 seeds\\
\cref{fig:nstar} & T-nf, fixed-step panel (packages 3, 4, 7) & fixed-length exact, best; $\Nstar$ & median of seeds\\
\cref{tab:coverage}, \cref{fig:coverage} & T-nf (package 1); coverage baselines & as above; coverage curves & seed mean, 3 seeds (transformer); median of 3 seeds (coverage)\\
\cref{tab:lstm} & LSTM (package 4) and fixed-step T-nf panel & fixed-length exact, best; $\Nstar$ & median of 2--3 seeds\\
\cref{tab:scaffold}, \cref{fig:scaffold} & output variants, package 8 (top-first: package 9; top-only seeds 3--5: package 10) & greedy-generation top-coordinate accuracy (nonzero top), best & median of 3 seeds (top only for $\UT_4$: 6)\\
\cref{tab:teq} & T-eq, package 2 & test exact match, best; $\Nstar$ & seed mean, 3 seeds\\
\cref{tab:teqpipe}, \cref{fig:teqpipe}; one-word control (\cref{sec:teq}) & T-eq pipeline, direct and one-word, package 9 & test accuracy on identical pairs, best; $\Nstar$ & median of 3 seeds\\
$\UT_4$ single coordinates (\cref{sec:groups}), \cref{fig:coord} & packages 8 and 10 (corner), package 9 (weight-1, weight-2 entries) & fixed-length exact, best; $\Nstar$ & median of 6 (corner) or 3 seeds\\
Block-flat control, generator seeds (\cref{sec:e1results}) & E1, packages 3, 4 and 9 & test excess loss, best-NLL; $N_2$ & median of 2 seeds\\
\cref{tab:chain}, \cref{fig:chain} (left) & chain source, package 4 & test excess loss, best-NLL & median of 2 seeds\\
\cref{tab:chaingen}, \cref{fig:chain} (right) & chain source, package 6 & NLL of novel statements, best-NLL & median of 2 seeds\\
Chain-source generator seeds (\cref{sec:mathlib}) & package 9 & as above & median of 2 seeds\\
\cref{tab:scalechain} & chain source, packages 6 and 13 & NLL of novel statements, best-NLL & median of 2 seeds\\
\cref{tab:positive} & package 12 (groups: as in \cref{tab:scale}) & fixed-length exact, best; $\Nstar$ & median of 3 seeds (2 for the group $\Z^4$ only)\\
\cref{fig:mathlib} & none (Mathlib dependency graph, \cref{sec:mathlib}) & depth, wrapped and unwrapped length & density over the $310{,}116$ written declarations\\
\cref{tab:protocol} & packages 1 and 3 & fixed-length exact, best; $\Nstar$ & median of 3 (early-stopping protocol) or 2 (fixed-step protocol) seeds\\
\cref{tab:cap} & packages 1 and 2 & fixed-length exact, best; $\Nstar$ & median of 3 seeds\\
\cref{tab:scale} & package 11 ($128\times4$: packages 3, 4, 7, 8, 9) & fixed-length exact, best; $\Nstar$; greedy top-coordinate accuracy (nonzero top) & median of 3 seeds ($128\times4$ upper block: seeds 0--2, repeated runs pooled; lower block as in \cref{tab:scaffold})\\
\bottomrule
\end{tabular}
\caption{Which runs and which quantity enter each table and figure.}
\label{tab:evalmap}
\end{table}

\end{document}